\documentclass[10pt,twocolumn,letterpaper]{article}
\usepackage[pagenumbers]{cvpr}
\usepackage{cuted}
\usepackage{caption}
\usepackage{amsmath,amssymb}
\usepackage{booktabs}
\usepackage{colortbl}
\usepackage{graphicx}
\usepackage{needspace}
\usepackage{subcaption}
\usepackage{multirow}
\usepackage{stfloats}
\usepackage{placeins}
\definecolor{preprintblue}{rgb}{0.21,0.49,0.74}
\definecolor{vifblue}{HTML}{376B88}
\usepackage[breaklinks,colorlinks,allcolors=preprintblue]{hyperref}

\newcommand{\vif}{VIF}
\newcommand{\robovif}{RoboVIF}

\newcommand{\suppTableFont}{\normalfont\small}

\usepackage{tikz}

\IfFileExists{dsfont.sty}{%
  \usepackage{dsfont}%
  \newcommand{\ind}{\mathds{1}}%
}{%
  \newcommand{\ind}{%
    \mathord{\text{%
      \begin{tikzpicture}[x=1ex,y=1ex,baseline=0pt,line cap=round,line join=round]
        \draw[line width=0.075ex]
          (0.08,1.18) -- (0.36,1.48) -- (0.58,1.48) -- (0.58,0)
          (0.36,1.48) -- (0.36,0)
          (0.16,0) -- (0.78,0);
      \end{tikzpicture}%
    }}%
  }%
}

\definecolor{vifsr}{HTML}{315A83}
\definecolor{vifpg}{HTML}{9152AA}
\providecommand{\vifsr}[1]{\textcolor{vifsr}{#1}}

\makeatletter
\def\@maketitle{%
   \newpage
   \vspace*{-0.18in}
   \begin{center}
      {\Large \bf \@title \par}
      \vspace*{15pt}{%
        \large
        \lineskip .4em
        \begin{tabular}[t]{c}
          \@author
        \end{tabular}
        \par
      }
      \vspace*{12pt}
   \end{center}
}
\makeatother

\title{\robovif{}: Do Robots Follow What They Are Shown?}

\author{
Yuyang Liu$^{*}$ \qquad Xueguang Lyu$^{*}$ \qquad Yang Gao$^{\dagger}$\\[4pt]
{\normalsize IIIS, Tsinghua University}\\[2pt]
{\tt\small yyliu22@mails.tsinghua.edu.cn \quad \{lyuxg, gaoyangiiis\}@mail.tsinghua.edu.cn}
}

\begin{document}
\maketitle
\begingroup
\renewcommand\thefootnote{}%
\begin{NoHyper}\footnotetext{$^{*}$Equal contribution. \quad $^{\dagger}$Corresponding author.}\end{NoHyper}%
\endgroup

\begin{abstract}
A demonstration can communicate both what to do and how to do it, including spatial and procedural details that are cumbersome to express in words.
We formally study visual instruction following (VIF): inferring the task requirements conveyed by a visual demonstration and fulfilling them in the agent's own environment.
A robot can complete a familiar task without following the demonstration at all.
The real test is whether changing the demonstration changes its behavior as intended---and whether that intent survives a change of scene.
This calls for a benchmark that systematically varies both visual instructions and execution environments.
We therefore introduce RoboVIF, a benchmark designed to put these abilities to the test across diverse robotic manipulation tasks.
RoboVIF covers 22 robotic manipulation families of tasks, with over 10M distinct missions.
By design, we pair each execution environment with multiple distinct visual instructions that specify different missions, so RoboVIF tests whether a policy follows the specified intent rather than relying on environment cues.
RoboVIF also enables the robotics community to separately evaluate generalization to unseen environments and to missions not encountered during training.
With evaluations of representative robot policies, RoboVIF provides the community with a shared testbed for advancing visual instruction following toward more general embodied intelligence.
The project page is available at \href{https://robovif.github.io}{\small\texttt{robovif.github.io}}.

\end{abstract}

\vspace{-4pt}
\section{Introduction}
\label{sec:intro}

A natural way to explain a task is to show it being done~\cite{tomasello1993cultural,csibra2009natural,csibra2011natural,gergely2002rational,schaal1999imitation,billard2008demonstration,ravichandar2020recent}.
A visual demonstration can convey both the desired outcome and a way to achieve it, including details that are cumbersome to express in words.
For a robot, the challenge is to turn this visual explanation into behavior in the environment where it acts.

\begin{figure}[t]
\centering
\captionsetup[subfigure]{position=top,font={small},justification=raggedright,singlelinecheck=false,skip=1pt}
\begin{subfigure}{\columnwidth}
\caption{Video specifies what to do: which targets to touch, and in what order.}
\label{fig:intro-a}
\includegraphics[width=\linewidth]{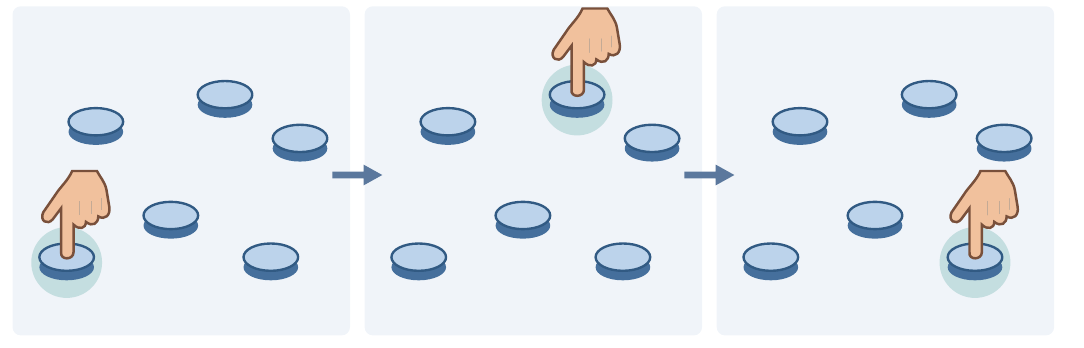}
\end{subfigure}
\par\vspace{0pt}
\begin{subfigure}{\columnwidth}
\caption{Video teaches how to achieve the goal by demonstrating a feasible approach.}
\label{fig:intro-b}
\includegraphics[width=\linewidth]{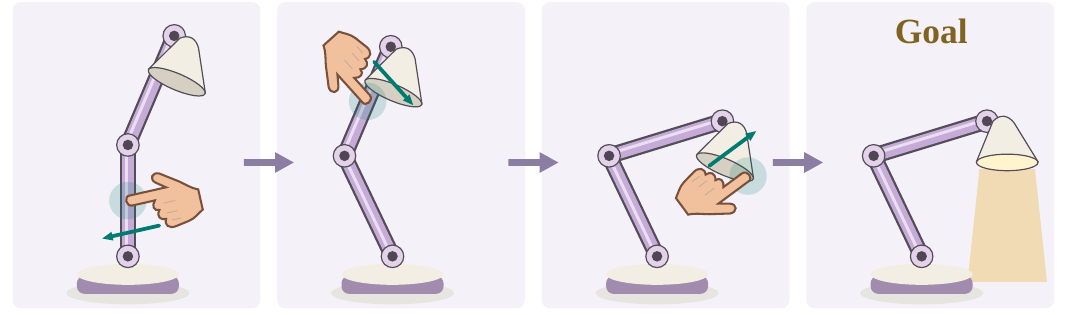}
\end{subfigure}
\par\vspace{0pt}
\begin{subfigure}{\columnwidth}
\caption{Same environment, different instructions, different required behaviors.}
\label{fig:intro-c}
\includegraphics[width=\linewidth]{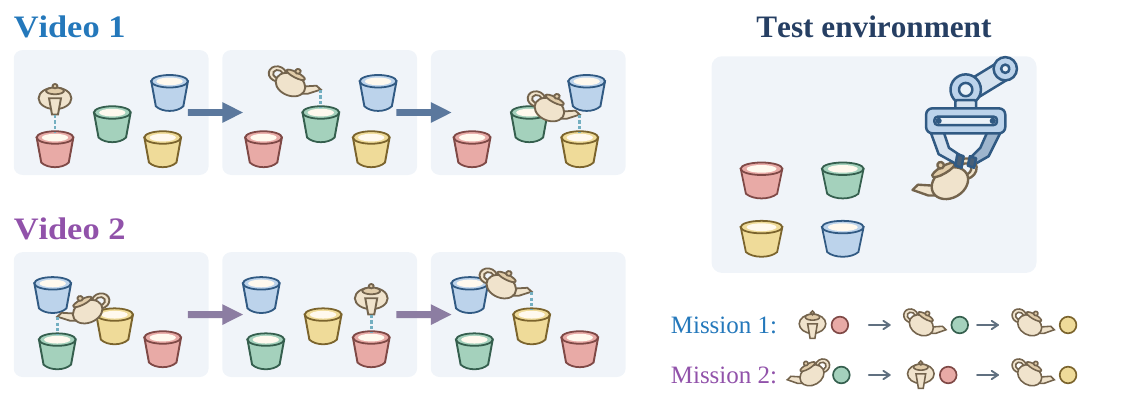}
\end{subfigure}
\captionsetup{skip=4pt}
\caption{Visual instruction following: can a robot infer what a demonstration requires and fulfill it in a new environment?}
\label{fig:intro-overview}
\vspace{-8pt}
\end{figure}

Showing can make a spatial intention precise (Figure~\ref{fig:intro-a}).
Consider the task of pressing identical objects in a particular order, where names fall short of telling the objects apart.
Mathematical or technical languages can specify spatial locations precisely, yet they require predefined references or coordinates.
A short visual demonstration of pressing the desired objects identifies their locations and order directly.

A demonstration can also teach a feasible way to achieve the goal.
Imagine explaining how to reposition a common articulated multi-link lamp (Figure~\ref{fig:intro-b}).
A final image specifies where the lamp should end up; a sequence can additionally show which part to adjust first and how the intermediate configurations lead toward that goal.
Describing the same procedure in language may require naming joints, establishing rotation axes and expressing changes in orientation.

A \emph{visual instruction} communicates task requirements through visual information, such as video demonstrations, goal images, or schematics.
We define \emph{visual instruction following} (VIF) as the ability to interpret and execute the intended task specified by a visual instruction.
Consider a pouring demonstration that specifies which cups to serve, in what order, and from which directions (Figure~\ref{fig:intro-c}). Successfully carrying out the task also requires adapting the pouring actions to the physical interaction, such as controlling the flow as each cup fills and knowing when to stop. If the cups are rearranged, the robot must preserve the instructed order and approach relations while adapting its movements to their new locations.
This illustrates a central challenge of VIF: the robot must distinguish the intended task requirements from incidental details of the instruction and realize them in its own environment. 
Conversely, different visual instructions can specify distinct missions in the same environment, requiring correspondingly different behaviors.
Thus, following a visual instruction is not simply a matter of achieving a familiar goal or reproducing a demonstrated trajectory, but of fulfilling the specific mission it conveys.

Robots already learn from demonstrations~\cite{argall2009survey,ravichandar2020recent}.
One-shot imitation learns new tasks from a single demonstration~\cite{duan2017oneshot,finn2017oneshot,yu2018daml,james2018tecnet,dasari2020tosvi,mandi2021mosaic}, and in-context imitation policies such as ICRT adapt to prompted trajectories without parameter updates~\cite{fu2024icrt,vosylius2024instant,dipalo2024kat,sridhar2025ricl}.
A growing line of work conditions policies directly on video, including human video~\cite{jang2021bcz,jain2024vid2robot,xu2023xskill,kim2025uniskill,zhu2026humanprompt,chen2025vivla}, or turns a single human demonstration into robot behavior through object graphs, motion retargeting, or vision-language planning~\cite{zhu2024orion,li2024okami,papagiannis2025rx,park2026demodiffusion,wang2023demo2code,wang2024seedo}.
Multimodal models can also read a demonstration video as a plan or program~\cite{wake2023gpt4v} or issue commands to a language-conditioned VLA~\cite{team2025gemini15,shi2025hirobot}.
These approaches provide important routes toward following visual instructions.

Our setting is closely related to imitation from observation~\cite{liu2018context,torabi2018bco,torabi2019observation,liu2024ads,liu2026timerewarder}, which learns from video without demonstrator actions or proprioception.
Deciding which requirements a demonstration intends connects to work on goal inference from observed behavior~\cite{ng2000irl,puig2021watchandhelp}.
On the evaluation side, manipulation suites and factorized benchmarks test task performance and generalization~\cite{james2020rlbench,liu2023libero,zhang2024vlabench,xie2024decomposing,pumacay2024colosseum}, RoboReel~\cite{gu2026roboreel}, the Imitator Game~\cite{zhou2026imitator} and H2RBench~\cite{xiao2026h2rbench} extend evaluation to demonstration-conditioned systems, LIBERO-CF~\cite{fang2026libero_cf} and LangGap~\cite{hou2026langgap} test whether changing the instruction changes the task a policy performs, and MUTEX~\cite{mutex2023} compares video, goal images and language over shared tasks.
However, a unified evaluation of whether robots can infer and fulfill both outcome and process requirements conveyed by visual demonstrations, particularly across different missions and environments, remains lacking.

We introduce \robovif{}, a benchmark for visual instruction following in robotic manipulation.
The benchmark spans 22 manipulation families in 12 family groups, each generating many distinct missions that specify what the robot should achieve and, when relevant, how it should proceed.
By pairing the same environment with different video instructions  specifying distinct missions, we test whether a policy follows the demonstrated requirements rather than relying on environmental cues. 
We separately evaluate generalization to unseen environments and to missions not encountered during training.

Our evaluations show that a compact behavior-cloning policy trained on \robovif{} achieves the strongest aggregate performance among the tested methods, while held-out missions remain harder than held-out environments for the methods that learn the benchmark well.
Controlled comparisons reveal how instruction formats matter: videos provide execution cues absent from goal images, and precise language can substantially narrow the gap between ordinary language and video.
Studies of pointing, schematics and a frontier model further distinguish learning an instruction format from transferring to it, and interpreting a mission from executing it.
Together, these results establish \robovif{} as a testbed for studying how robots turn visual instructions into successful behavior.
We publicly release the benchmark code, datasets, and project page at \href{https://robovif.github.io}{\small\texttt{robovif.github.io}}.

\section{\robovif{}}
\label{sec:method}

We first formalize visual instruction following through environments, missions, and instructions, then describe \robovif{}'s construction, evaluation protocol, and the capabilities required to solve it.

\subsection{Environments and Missions}
\label{sec:concept}
\label{sec:tasks}

An \emph{environment} $e$ is a controlled process without reward, $e=(\mathcal{S},\mathcal{A},\mathcal{O},P,O,s_0)$, with states $\mathcal{S}$, actions $\mathcal{A}$, observations $\mathcal{O}$, transition dynamics $P(s_{t+1}\mid s_t,a_t)$, observation function $O:\mathcal{S}\to\mathcal{O}$, and initial state $s_0$.
We index a component by its environment when needed, as in $O_e$ or $s^e_0$.
Executing actions $a_0,\dots,a_{H-1}$ in $e$ produces a \emph{rollout} $\tau=(s_0,a_0,s_1,\dots,a_{H-1},s_H)$ with $s_0=s^e_0$.

A \emph{mission} $m$ is what the robot should achieve, specified by a formula $\varphi_m$ of linear temporal logic over finite traces (LTL$_f$)~\cite{degiacomo2013ltlf}; a rollout \emph{fulfills} $m$ when $\tau\models\varphi_m$.
The atoms of $\varphi_m$ are predicates on the states $s_t$ along the rollout, computed by the family's evaluator.
For a \emph{result mission}, fulfillment depends only on the final state.
By contrast, a \emph{process mission} can also constrain events or their order~\cite{bacchus1996rewarding}.
For example, a process mission requiring $p_1$ followed by $p_2$ and forbidding $w$ has $\varphi_m=\Diamond(p_1\wedge\bigcirc\Diamond p_2)\wedge\Box\neg w$ ($\Diamond$: eventually, $\Box$: always, $\bigcirc$: next).

An environment $e$ \emph{admits} a mission $m$ if there exists a $\tau_e$ realizable in $e$ which fulfills $m$, i.e., $\exists\,\tau_e:\; P_e(\tau_e)>0 \text{ and } \tau_e\models\varphi_m$.
Over sets of missions $\mathcal{M}$ and environments $\mathcal{E}$, the admissible pairs form a relation $$\mathcal{T}\subseteq\mathcal{M}\times\mathcal{E},$$ and each pair $(m,e)\in\mathcal{T}$ is said to be a \emph{task}.
This relation is typically many-to-many: a mission can be fulfilled in many environments, and an environment admits many missions.

\subsection{Instructions and Solutions}
\label{sec:groups}
\label{sec:axes}
In \vif{}, a \emph{policy} $\pi$ receives a \emph{visual instruction} $v$. RoboVIF usually provides a video of a rollout $\tau'$ fulfilling $m$ in an \emph{instruction environment} $e'$, without demonstrator actions or proprioception.
The robot acts in a \emph{test environment} $e$ that admits $m$, choosing $a_t\sim\pi(\cdot\mid v,o_{0:t},a_{0:t-1})$, and succeeds when its rollout fulfills $m$.

Following the instruction therefore requires transferring the mission rather than reproducing the demonstration: the same mission $m$ can be fulfilled in different environments through substantially different rollouts.
For $(m,e),(m,e')\in\mathcal{T}$, both rollouts need only satisfy
$$
\tau\models\varphi_m\quad\text{and}\quad\tau'\models\varphi_m,
$$
without matching the demonstrated states or actions.
Conversely, an environment can admit multiple missions,
$$
\mathcal{M}(e)=\{m\in\mathcal{M}:(m,e)\in\mathcal{T}\},
$$
so $e$ alone does not determine the intended mission; the instruction must distinguish $m$ from the alternatives in $\mathcal{M}(e)$.

Each task defines a decision problem $\mathcal{P}_{m,e}=(e,\varphi_m)$: the environment $e$ with reward $\ind[\tau\models\varphi_m]$ at the end of the rollout.
For a process mission this reward depends on the history, which would make $\mathcal{P}_{m,e}$ a non-Markovian reward decision process (NMRDP)~\cite{bacchus1996rewarding}; \robovif{} instead records that history in the scene (e.g., toys stay lit after a press), so the state and the instruction make the problem Markovian~\cite{brafman2018ltlf,icarte2018rewardmachines}, apart from camera occlusion.
We do so because memory is better tested by a dedicated benchmark than together with visual instruction following.
The relation $\mathcal{T}$ is thus a problem factory: drawing a pair yields one problem, and problems that share an environment differ only in their reward, so the policy must learn from the instruction which one it faces; an optimal policy $\pi^\star$ maximizes $\mathbb{E}_{(m,e)\sim\mathcal{T}}\Pr_\pi(\tau\models\varphi_m)$.

Under this formulation, a \emph{counterfactual test case} consists of a fixed environment $e$ and \emph{sibling missions} $m_1,\ldots,m_K\in\mathcal{M}(e)$ that are mutually exclusive: no rollout realizable in $e$ fulfills two of them, i.e., $$\nexists\,\tau_e:\;P_e(\tau_e)>0,\ \tau_e\models\varphi_{m_i},\ \tau_e\models\varphi_{m_j},\ i\neq j.$$
A policy $\pi$ can be evaluated on this case by executing it in $e$ conditioned on each instruction $v_k$ to obtain rollouts $\tau_k$.
Its success rate is $\frac{1}{K}\sum_{k=1}^{K}\ind[\tau_k\models\varphi_{m_k}]$.
A perfect score thus requires following all instructions correctly in the shared environment.

Generalization can likewise be evaluated along the two components of $(m,e)\in\mathcal{T}$.
We therefore define two testing paradigms.
The \emph{held-out environment} test evaluates whether a policy can fulfill missions $m$ seen during training in environments $e$ withheld from training.
The \emph{held-out mission} test evaluates whether it can follow instructions specifying missions $m$ absent from both training trajectories and their instructions.

\begin{figure*}[!tp]
\centering
\vspace{-8pt}
\includegraphics[width=\textwidth,height=0.96302\textheight,keepaspectratio]{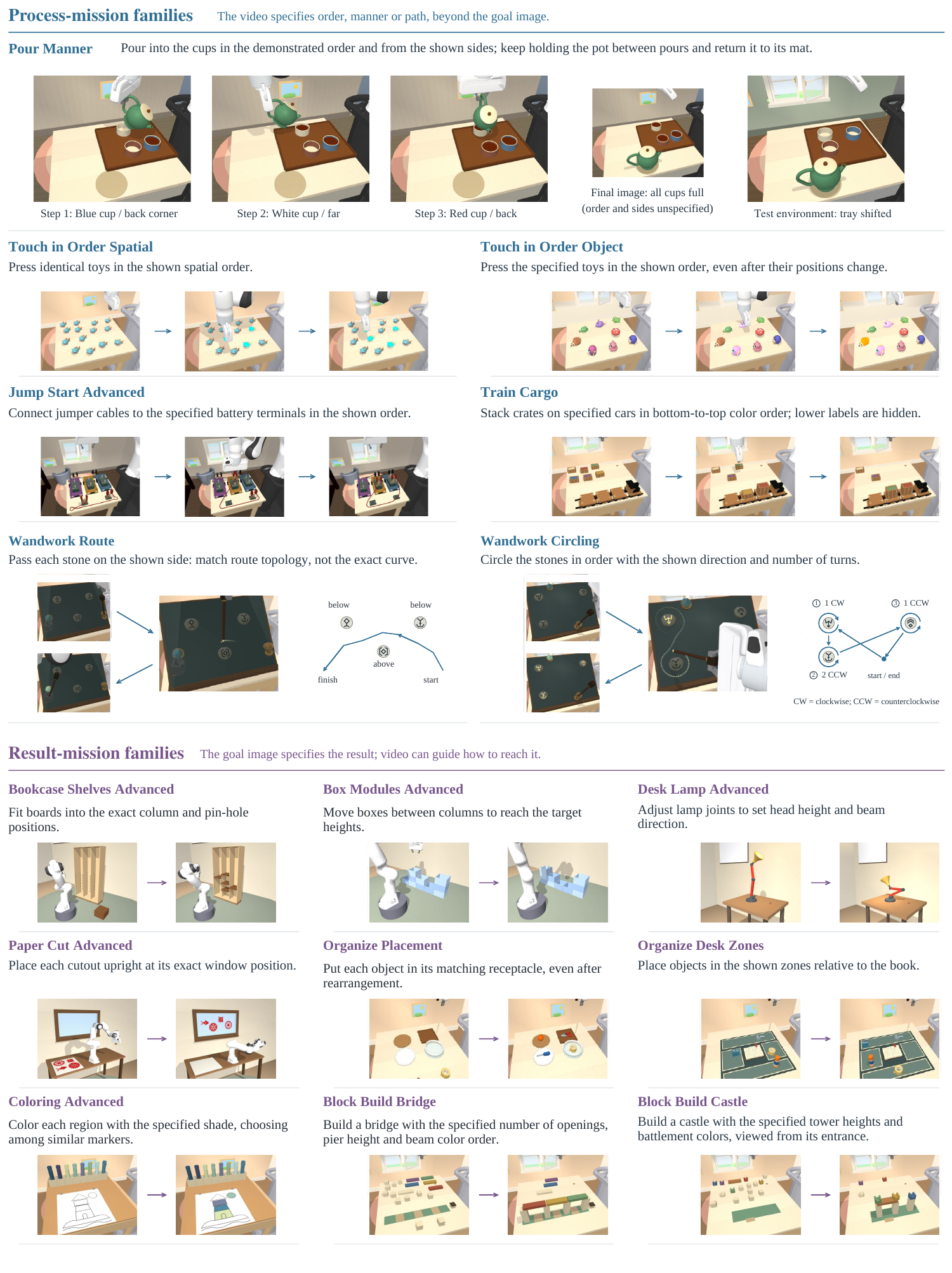}
\vspace{-12pt}
\caption{\robovif{}'s 22 families. For paired basic/advanced families, only the advanced variant is shown: task mechanics are shared, while complexity varies (e.g., object count or degrees of freedom).}
\label{fig:method-overview}
\label{fig:method-protocol}
\end{figure*}

\subsection{The \robovif{} Benchmark}
\label{sec:benchmark}
\label{sec:splits}

\robovif{} instantiates \vif{} in simulated robotic manipulation.
The benchmark comprises 22 families (Figure~\ref{fig:method-overview}), each with its own environment generator, mission set, and evaluator.
17 discrete families give over 10M distinct missions, and more from the continuous families.
A scripted \emph{oracle} with privileged state records the training data and checks admissibility: a test case is published only if the oracle fulfills each of its $K$ sibling missions and none of its rollouts fulfills a sibling.
Every published test case is oracle-solvable.
Appendix~\ref{app:tasks} provides a task guide covering missions, instructions, environment transfer, and examples from each split.
Accompanying videos will show demonstrations and robot executions.

Each family has around 1{,}800 training episodes, covering up to 3 tasks in each of 600 training environments.
About half include injected perturbations and oracle recoveries.
Validation data are provided as well.

We publish held-out-environment and held-out-mission test splits for all 22 families.
For each family, the test split contains 50 counterfactual cases, where each counterfactual case uses one shared test environment $e$ and $K=3$ sibling missions randomly sampled from $\mathcal M (e)$.
For continuous targets, sibling success regions do not overlap, and held-out goals lie outside every training goal's success region.

\paragraph{Instruction formats.}\label{sec:side}
Users may choose one or more modalities from RoboVIF's \emph{instruction packet} as policy input (Figure~\ref{fig:instruction-format-examples}).

\noindent\begin{minipage}{\columnwidth}
\centering
\begingroup
\setlength{\fboxsep}{2pt}
\setlength{\fboxrule}{0.35pt}
\begin{minipage}[t]{0.28\linewidth}
\vspace{0pt}\centering\normalfont\scriptsize
\strut\par\vspace{1pt}
\includegraphics[width=\linewidth]{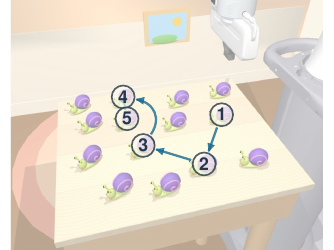}
\end{minipage}\hfill
\begin{minipage}[t]{0.69\linewidth}
\vspace{0pt}\normalfont\scriptsize
Ordinary language\par\vspace{1pt}
\fcolorbox{black!15}{black!2}{\begin{minipage}{\dimexpr\linewidth-2\fboxsep-2\fboxrule\relax}
\fontsize{6}{6.6}\selectfont\ttfamily\raggedright
All the toys look the same. From the robot's side, press the one just to the right of the toy in the front-left corner, then the toy diagonally behind it on the left, then the one behind it to the right, then the one just in front of the toy in the back-right corner, then the next one to its left, in that order. Do not touch any other toy.
\end{minipage}}
\end{minipage}
\par\vspace{2pt}
\begin{minipage}[t]{0.28\linewidth}
\vspace{0pt}\vspace*{-2pt}\centering\normalfont\scriptsize
Schematic\par\vspace{1pt}
\includegraphics[width=\linewidth]{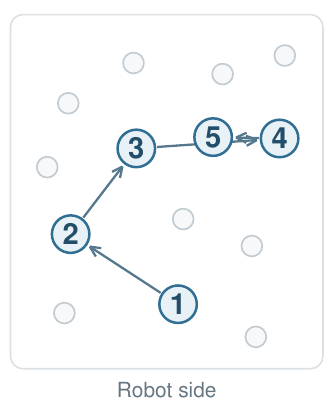}
\end{minipage}\hfill
\begin{minipage}[t]{0.69\linewidth}
\vspace{0pt}\normalfont\scriptsize
Technical language\par\vspace{1pt}
\fcolorbox{black!15}{black!2}{\begin{minipage}{\dimexpr\linewidth-2\fboxsep-2\fboxrule\relax}
\fontsize{6}{6.6}\selectfont\ttfamily\raggedright
Press the toys at these table (x, y) positions in metres, in this order: (-0.136, -0.016), then (-0.044, 0.120), then (0.060, 0.040), then (0.075, -0.145), then (0.079, -0.056). Do not touch any other toy. The origin is the table centre; +x points away from the robot and +y to the robot's left.
\end{minipage}}
\end{minipage}
\endgroup
\captionof{figure}{Instruction formats for the same mission. Each \emph{instruction packet} pairs a video with ordinary language describing objects, actions and spatial relations, and technical language specifying coordinates, distances or angles. Selected families also provide goal images for result missions or schematics for process missions. Here, language and a schematic specify target locations and action order without showing the robot executing the mission.}
\label{fig:instruction-format-examples}
\end{minipage}

\providecommand{\vifprov}[1]{\textcolor{black!42}{#1}}
\definecolor{vifsr}{HTML}{315A83}
\definecolor{vifpg}{HTML}{9152AA}
\providecommand{\vifsr}{}\renewcommand{\vifsr}[1]{\textcolor{vifsr}{#1}}
\providecommand{\vifprog}{}\renewcommand{\vifprog}[1]{{\scriptsize\textcolor{vifpg}{#1}}}
\providecommand{\vifuline}{}\renewcommand{\vifuline}[1]{\begingroup\setbox0\hbox{#1}\tikz[overlay,baseline=0pt]\draw[vifsr,line width=1.2pt,line cap=round](0.6pt,-2.8pt)--(\the\wd0-0.6pt,-2.8pt);\box0\endgroup}
\ifx\vifpadw\undefined\newlength{\vifpadw}\newlength{\vifpadp}\fi
\providecommand{\vifpad}{}\renewcommand{\vifpad}[2]{\settowidth{\vifpadw}{#1}\settowidth{\vifpadp}{\vifpgn{(00.0)}}\addtolength{\vifpadw}{-\vifpadp}\addtolength{\vifpadw}{-1pt}\ifdim\vifpadw>0pt\makebox[\vifpadw][r]{#2}\else#2\fi}
\providecommand{\vifsrn}{}\renewcommand{\vifsrn}[1]{{\footnotesize\textcolor{vifsr}{#1}}}
\providecommand{\vifpgn}{}\renewcommand{\vifpgn}[1]{{\fontsize{6pt}{7pt}\selectfont\textcolor{vifpg}{#1}}}
\providecommand{\vifprogp}[1]{{\scriptsize\textcolor{black!35}{#1}}}
\providecommand{\vifna}{\textcolor{black!25}{--}}
\providecommand{\vifpp}{\textcolor{black!45}{\textdagger}}
\providecommand{\vifunsc}[1]{\,\textcolor{black!55}{\tiny(+#1)}}
\ifx\vifbox\undefined\newsavebox{\vifbox}\fi
\ifx\vifboxb\undefined\newsavebox{\vifboxb}\fi

\begin{table*}[b]
\centering\small
\setlength{\tabcolsep}{1.3pt}
\sbox{\vifbox}{\begin{tabular}{lr@{\hspace{1pt}}rr@{\hspace{1pt}}rr@{\hspace{1pt}}rr@{\hspace{1pt}}rr@{\hspace{1pt}}rr@{\hspace{1pt}}rr@{\hspace{1pt}}r@{\hspace{3pt}}r@{\hspace{1pt}}rr@{\hspace{1pt}}rr@{\hspace{1pt}}rr@{\hspace{1pt}}rr@{\hspace{1pt}}rr@{\hspace{1pt}}rr@{\hspace{1pt}}r@{\hspace{3pt}}r@{\hspace{1pt}}rr@{\hspace{1pt}}r}
 & \multicolumn{14}{c}{held-out environment} & \multicolumn{14}{c}{held-out mission} & \multicolumn{4}{c}{zero-shot} \\
\cmidrule(lr){2-15}\cmidrule(lr){16-29}\cmidrule(lr){30-33}
 & \multicolumn{4}{c}{BC-Aux} & \multicolumn{4}{c}{X-VLA} & \multicolumn{4}{c}{$\pi_{0.5}$} & \multicolumn{2}{c}{ICRT} & \multicolumn{4}{c}{BC-Aux} & \multicolumn{4}{c}{X-VLA} & \multicolumn{4}{c}{$\pi_{0.5}$} & \multicolumn{2}{c}{ICRT} & \multicolumn{4}{c}{VLM agent} \\\cmidrule(lr){2-5}\cmidrule(lr){6-9}\cmidrule(lr){10-13}\cmidrule(lr){14-15}\cmidrule(lr){16-19}\cmidrule(lr){20-23}\cmidrule(lr){24-27}\cmidrule(lr){28-29}\cmidrule(lr){30-33}
Families & \multicolumn{2}{c}{video} & \multicolumn{2}{c}{lang.} & \multicolumn{2}{c}{video} & \multicolumn{2}{c}{lang.} & \multicolumn{2}{c}{video} & \multicolumn{2}{c}{lang.} & \multicolumn{2}{c}{video} & \multicolumn{2}{c}{video} & \multicolumn{2}{c}{lang.} & \multicolumn{2}{c}{video} & \multicolumn{2}{c}{lang.} & \multicolumn{2}{c}{video} & \multicolumn{2}{c}{lang.} & \multicolumn{2}{c}{video} & \multicolumn{2}{c}{video} & \multicolumn{2}{c}{lang.} \\
\midrule
{\footnotesize Bookcase Shelves Basic} & \vifsrn{92.7} & \vifpgn{(93.5)} & \vifsrn{98.7} & \vifpgn{(99.0)} & \vifsrn{56.0} & \vifpgn{(74.3)} & \vifsrn{57.3} & \vifpgn{(72.9)} & \vifsrn{0.0} & \vifpgn{\phantom{0}(3.9)} & \vifsrn{0.0} & \vifpgn{\phantom{0}(0.0)} & \vifsrn{1.3} & \vifpgn{(8.3)} & \vifsrn{93.8} & \vifpgn{(94.8)} & \vifsrn{96.0} & \vifpgn{(97.4)} & \vifsrn{80.7} & \vifpgn{(92.7)} & \vifsrn{66.7} & \vifpgn{(80.6)} & \vifsrn{10.0} & \vifpgn{(23.3)} & \vifsrn{0.0} & \vifpgn{\phantom{0}(0.6)} & \vifsrn{0.0} & \vifpgn{(11.8)} & \vifsrn{70.0} & \vifpgn{(80.0)} & \vifsrn{70.0} & \vifpgn{(80.0)} \\
{\footnotesize Bookcase Shelves Advanced} & \vifsrn{98.2} & \vifpgn{(99.2)} & \vifsrn{80.7} & \vifpgn{(91.5)} & \vifsrn{0.7} & \vifpgn{(24.5)} & \vifsrn{0.0} & \vifpgn{(20.9)} & \vifsrn{0.0} & \vifpgn{\phantom{0}(0.0)} & \vifsrn{0.0} & \vifpgn{\phantom{0}(0.0)} & \vifsrn{0.0} & \vifpgn{(1.8)} & \vifsrn{98.0} & \vifpgn{(99.2)} & \vifsrn{83.3} & \vifpgn{(92.7)} & \vifsrn{0.0} & \vifpgn{(29.8)} & \vifsrn{0.0} & \vifpgn{(19.8)} & \vifsrn{0.0} & \vifpgn{\phantom{0}(0.2)} & \vifsrn{0.0} & \vifpgn{\phantom{0}(0.0)} & \vifsrn{0.0} & \vifpgn{(1.6)} & \vifsrn{50.0} & \vifpgn{(69.5)} & \vifsrn{70.0} & \vifpgn{(86.2)} \\
{\footnotesize Box Modules Basic} & \vifsrn{87.8} & \vifpgn{(91.9)} & \vifsrn{82.2} & \vifpgn{(87.7)} & \vifsrn{100.0} & \vifpgn{(100.0)} & \vifsrn{100.0} & \vifpgn{(100.0)} & \vifsrn{61.7} & \vifpgn{(71.9)} & \vifsrn{3.3} & \vifpgn{(17.8)} & \vifsrn{67.3} & \vifpgn{(78.1)} & \vifsrn{30.7} & \vifpgn{(49.9)} & \vifsrn{20.9} & \vifpgn{(39.4)} & \vifsrn{30.7} & \vifpgn{(47.8)} & \vifsrn{0.0} & \vifpgn{(24.9)} & \vifsrn{25.0} & \vifpgn{(41.2)} & \vifsrn{0.0} & \vifpgn{\phantom{0}(5.0)} & \vifsrn{34.0} & \vifpgn{(53.8)} & \vifsrn{50.0} & \vifpgn{(61.7)} & \vifsrn{60.0} & \vifpgn{(66.7)} \\
{\footnotesize Box Modules Advanced} & \vifsrn{53.8} & \vifpgn{(66.7)} & \vifsrn{64.4} & \vifpgn{(77.6)} & \vifsrn{40.0} & \vifpgn{(69.6)} & \vifsrn{74.0} & \vifpgn{(80.3)} & \vifsrn{6.7} & \vifpgn{(26.4)} & \vifsrn{0.0} & \vifpgn{\phantom{0}(4.7)} & \vifsrn{0.0} & \vifpgn{(0.0)} & \vifsrn{44.4} & \vifpgn{(63.9)} & \vifsrn{53.1} & \vifpgn{(71.9)} & \vifsrn{30.7} & \vifpgn{(63.4)} & \vifsrn{54.0} & \vifpgn{(67.1)} & \vifsrn{3.3} & \vifpgn{(22.1)} & \vifsrn{1.7} & \vifpgn{\phantom{0}(9.2)} & \vifsrn{0.0} & \vifpgn{(0.0)} & \vifsrn{40.0} & \vifpgn{(59.2)} & \vifsrn{50.0} & \vifpgn{(57.5)} \\
{\footnotesize Desk Lamp Basic} & \vifsrn{57.3} & \vifpgn{(60.4)} & \vifsrn{32.4} & \vifpgn{(37.0)} & \vifsrn{84.7} & \vifpgn{(87.7)} & \vifsrn{80.7} & \vifpgn{(84.8)} & \vifsrn{50.0} & \vifpgn{(52.8)} & \vifsrn{10.0} & \vifpgn{(14.2)} & \vifsrn{88.7} & \vifpgn{(90.1)} & \vifsrn{36.7} & \vifpgn{(51.7)} & \vifsrn{3.8} & \vifpgn{(25.2)} & \vifsrn{27.7} & \vifpgn{(51.7)} & \vifsrn{0.0} & \vifpgn{(5.9)} & \vifsrn{11.1} & \vifpgn{(29.9)} & \vifsrn{0.0} & \vifpgn{\phantom{0}(2.4)} & \vifsrn{46.1} & \vifpgn{(57.3)} & \vifsrn{30.0} & \vifpgn{(29.0)} & \vifsrn{0.0} & \vifpgn{(7.1)} \\
{\footnotesize Desk Lamp Advanced} & \vifsrn{17.3} & \vifpgn{(32.0)} & \vifsrn{5.8} & \vifpgn{(20.8)} & \vifsrn{6.3} & \vifpgn{(19.3)} & \vifsrn{3.6} & \vifpgn{(10.2)} & \vifsrn{8.3} & \vifpgn{(12.1)} & \vifsrn{0.0} & \vifpgn{\phantom{0}(2.9)} & \vifsrn{0.0} & \vifpgn{(10.7)} & \vifsrn{1.1} & \vifpgn{(17.3)} & \vifsrn{0.7} & \vifpgn{(14.3)} & \vifsrn{0.0} & \vifpgn{(10.7)} & \vifsrn{0.0} & \vifpgn{(7.2)} & \vifsrn{3.3} & \vifpgn{(13.3)} & \vifsrn{0.0} & \vifpgn{\phantom{0}(1.8)} & \vifsrn{0.0} & \vifpgn{(16.1)} & \vifsrn{10.0} & \vifpgn{(21.7)} & \vifsrn{0.0} & \vifpgn{(9.9)} \\
{\footnotesize Paper Cut Basic} & \vifsrn{85.1} & \vifpgn{(95.1)} & \vifsrn{68.7} & \vifpgn{(88.9)} & \vifsrn{55.3} & \vifpgn{(92.0)} & \vifsrn{7.3} & \vifpgn{(66.5)} & \vifsrn{0.0} & \vifpgn{\phantom{0}(0.8)} & \vifsrn{0.0} & \vifpgn{\phantom{0}(0.0)} & \vifsrn{71.3} & \vifpgn{(92.3)} & \vifsrn{71.3} & \vifpgn{(92.8)} & \vifsrn{3.6} & \vifpgn{(54.6)} & \vifsrn{47.2} & \vifpgn{(91.1)} & \vifsrn{4.7} & \vifpgn{(50.3)} & \vifsrn{0.0} & \vifpgn{\phantom{0}(0.1)} & \vifsrn{0.0} & \vifpgn{\phantom{0}(1.9)} & \vifsrn{63.9} & \vifpgn{(90.7)} & \vifsrn{0.0} & \vifpgn{(6.0)} & \vifsrn{0.0} & \vifpgn{(5.1)} \\
{\footnotesize Paper Cut Advanced} & \vifsrn{81.6} & \vifpgn{(95.7)} & \vifsrn{74.4} & \vifpgn{(93.9)} & \vifsrn{0.0} & \vifpgn{(5.0)} & \vifsrn{0.0} & \vifpgn{(5.7)} & \vifsrn{0.0} & \vifpgn{\phantom{0}(0.5)} & \vifsrn{0.0} & \vifpgn{\phantom{0}(1.5)} & \vifsrn{0.0} & \vifpgn{(2.0)} & \vifsrn{32.4} & \vifpgn{(89.2)} & \vifsrn{0.9} & \vifpgn{(59.9)} & \vifsrn{0.0} & \vifpgn{(4.5)} & \vifsrn{0.0} & \vifpgn{(3.6)} & \vifsrn{0.0} & \vifpgn{\phantom{0}(0.6)} & \vifsrn{0.0} & \vifpgn{\phantom{0}(1.0)} & \vifsrn{0.0} & \vifpgn{(2.6)} & \vifsrn{0.0} & \vifpgn{(3.4)} & \vifsrn{0.0} & \vifpgn{(19.3)} \\
{\footnotesize Touch in Order Object} & \vifsrn{65.3} & \vifpgn{(82.4)} & \vifsrn{100.0} & \vifpgn{(100.0)} & \vifsrn{2.0} & \vifpgn{(5.5)} & \vifsrn{100.0} & \vifpgn{(100.0)} & \vifsrn{85.3} & \vifpgn{(91.2)} & \vifsrn{96.7} & \vifpgn{(98.3)} & \vifsrn{0.0} & \vifpgn{(4.8)} & \vifsrn{46.0} & \vifpgn{(66.1)} & \vifsrn{14.0} & \vifpgn{(41.9)} & \vifsrn{0.0} & \vifpgn{(5.8)} & \vifsrn{19.3} & \vifpgn{(43.3)} & \vifsrn{80.0} & \vifpgn{(88.6)} & \vifsrn{58.3} & \vifpgn{(70.3)} & \vifsrn{0.7} & \vifpgn{(5.0)} & \vifsrn{50.0} & \vifpgn{(59.2)} & \vifsrn{40.0} & \vifpgn{(51.8)} \\
{\footnotesize Touch in Order Spatial} & \vifsrn{66.0} & \vifpgn{(78.3)} & \vifsrn{25.2} & \vifpgn{(42.6)} & \vifsrn{94.6} & \vifpgn{(96.8)} & \vifsrn{5.4} & \vifpgn{(20.9)} & \vifsrn{65.0} & \vifpgn{(78.2)} & \vifsrn{0.0} & \vifpgn{\phantom{0}(4.3)} & \vifsrn{100.0} & \vifpgn{(100.0)} & \vifsrn{54.0} & \vifpgn{(70.4)} & \vifsrn{14.7} & \vifpgn{(32.2)} & \vifsrn{88.7} & \vifpgn{(93.2)} & \vifsrn{0.7} & \vifpgn{(13.6)} & \vifsrn{51.7} & \vifpgn{(69.9)} & \vifsrn{0.0} & \vifpgn{\phantom{0}(5.2)} & \vifsrn{96.7} & \vifpgn{(97.9)} & \vifsrn{50.0} & \vifpgn{(55.6)} & \vifsrn{10.0} & \vifpgn{(17.5)} \\
{\footnotesize Jump Start Basic} & \vifsrn{97.0} & \vifpgn{(97.8)} & \vifsrn{100.0} & \vifpgn{(100.0)} & \vifsrn{100.0} & \vifpgn{(100.0)} & \vifsrn{99.0} & \vifpgn{(99.8)} & \vifsrn{3.9} & \vifpgn{(34.8)} & \vifsrn{0.0} & \vifpgn{(23.5)} & \vifsrn{50.0} & \vifpgn{(63.9)} & \vifsrn{99.0} & \vifpgn{(99.4)} & \vifsrn{50.0} & \vifpgn{(50.0)} & \vifsrn{100.0} & \vifpgn{(100.0)} & \vifsrn{51.0} & \vifpgn{(51.0)} & \vifsrn{13.3} & \vifpgn{(48.1)} & \vifsrn{0.0} & \vifpgn{(11.2)} & \vifsrn{69.0} & \vifpgn{(81.6)} & \vifsrn{0.0} & \vifpgn{(19.0)} & \vifsrn{0.0} & \vifpgn{(14.7)} \\
{\footnotesize Jump Start Advanced} & \vifsrn{96.7} & \vifpgn{(98.2)} & \vifsrn{97.3} & \vifpgn{(97.4)} & \vifsrn{98.7} & \vifpgn{(99.7)} & \vifsrn{94.7} & \vifpgn{(96.6)} & \vifsrn{0.0} & \vifpgn{(10.6)} & \vifsrn{0.0} & \vifpgn{(14.1)} & \vifsrn{91.3} & \vifpgn{(93.9)} & \vifsrn{100.0} & \vifpgn{(100.0)} & \vifsrn{10.0} & \vifpgn{(14.5)} & \vifsrn{100.0} & \vifpgn{(100.0)} & \vifsrn{13.3} & \vifpgn{(15.6)} & \vifsrn{48.3} & \vifpgn{(73.3)} & \vifsrn{0.0} & \vifpgn{\phantom{0}(4.4)} & \vifsrn{100.0} & \vifpgn{(100.0)} & \vifsrn{0.0} & \vifpgn{(10.4)} & \vifsrn{0.0} & \vifpgn{(8.9)} \\
{\footnotesize Organize Placement} & \vifsrn{40.7} & \vifpgn{(76.3)} & \vifsrn{63.3} & \vifpgn{(84.2)} & \vifsrn{2.7} & \vifpgn{(24.7)} & \vifsrn{2.7} & \vifpgn{(23.3)} & \vifsrn{0.0} & \vifpgn{\phantom{0}(3.3)} & \vifsrn{0.0} & \vifpgn{\phantom{0}(0.0)} & \vifsrn{0.0} & \vifpgn{(0.0)} & \vifsrn{4.8} & \vifpgn{(37.5)} & \vifsrn{2.0} & \vifpgn{(37.7)} & \vifsrn{0.7} & \vifpgn{(19.2)} & \vifsrn{2.7} & \vifpgn{(22.0)} & \vifsrn{0.0} & \vifpgn{\phantom{0}(4.1)} & \vifsrn{0.0} & \vifpgn{\phantom{0}(0.0)} & \vifsrn{0.0} & \vifpgn{(0.0)} & \vifsrn{40.0} & \vifpgn{(67.5)} & \vifsrn{30.0} & \vifpgn{(70.0)} \\
{\footnotesize Organize Desk Zones} & \vifsrn{3.4} & \vifpgn{(13.3)} & \vifsrn{1.3} & \vifpgn{(10.6)} & \vifsrn{1.4} & \vifpgn{(15.2)} & \vifsrn{0.7} & \vifpgn{(13.9)} & \vifsrn{0.0} & \vifpgn{\phantom{0}(0.0)} & \vifsrn{0.0} & \vifpgn{\phantom{0}(0.0)} & \vifsrn{0.0} & \vifpgn{(0.0)} & \vifsrn{0.7} & \vifpgn{(12.2)} & \vifsrn{0.0} & \vifpgn{(5.8)} & \vifsrn{0.0} & \vifpgn{(13.9)} & \vifsrn{0.7} & \vifpgn{(9.4)} & \vifsrn{0.0} & \vifpgn{\phantom{0}(1.3)} & \vifsrn{0.0} & \vifpgn{\phantom{0}(0.0)} & \vifsrn{0.0} & \vifpgn{(0.0)} & \vifsrn{40.0} & \vifpgn{(79.2)} & \vifsrn{50.0} & \vifpgn{(55.0)} \\
{\footnotesize Wandwork Circling} & \vifsrn{24.1} & \vifpgn{(58.7)} & \vifsrn{0.7} & \vifpgn{(9.7)} & \vifsrn{0.0} & \vifpgn{(6.7)} & \vifsrn{0.7} & \vifpgn{(9.8)} & \vifsrn{0.0} & \vifpgn{\phantom{0}(0.0)} & \vifsrn{0.0} & \vifpgn{\phantom{0}(0.0)} & \vifsrn{0.0} & \vifpgn{(0.0)} & \vifsrn{3.4} & \vifpgn{(30.0)} & \vifsrn{0.0} & \vifpgn{(5.4)} & \vifsrn{0.0} & \vifpgn{(6.7)} & \vifsrn{0.0} & \vifpgn{(7.3)} & \vifsrn{0.0} & \vifpgn{\phantom{0}(0.0)} & \vifsrn{0.0} & \vifpgn{\phantom{0}(0.4)} & \vifsrn{0.0} & \vifpgn{(0.0)} & \vifsrn{0.0} & \vifpgn{(2.5)} & \vifsrn{0.0} & \vifpgn{(4.0)} \\
{\footnotesize Wandwork Route} & \vifsrn{75.3} & \vifpgn{(81.2)} & \vifsrn{100.0} & \vifpgn{(100.0)} & \vifsrn{31.9} & \vifpgn{(49.8)} & \vifsrn{17.3} & \vifpgn{(30.5)} & \vifsrn{42.4} & \vifpgn{(50.1)} & \vifsrn{16.7} & \vifpgn{(26.8)} & \vifsrn{33.6} & \vifpgn{(43.9)} & \vifsrn{59.7} & \vifpgn{(66.0)} & \vifsrn{46.7} & \vifpgn{(57.6)} & \vifsrn{27.4} & \vifpgn{(41.9)} & \vifsrn{12.0} & \vifpgn{(24.7)} & \vifsrn{43.3} & \vifpgn{(48.9)} & \vifsrn{11.7} & \vifpgn{(22.6)} & \vifsrn{37.5} & \vifpgn{(43.4)} & \vifsrn{0.0} & \vifpgn{(3.3)} & \vifsrn{30.0} & \vifpgn{(55.8)} \\
{\footnotesize Train Cargo} & \vifsrn{62.7} & \vifpgn{(69.5)} & \vifsrn{80.7} & \vifpgn{(84.8)} & \vifsrn{0.0} & \vifpgn{(1.8)} & \vifsrn{77.3} & \vifpgn{(82.8)} & \vifsrn{0.0} & \vifpgn{\phantom{0}(0.0)} & \vifsrn{0.0} & \vifpgn{\phantom{0}(0.0)} & \vifsrn{0.0} & \vifpgn{(0.0)} & \vifsrn{55.3} & \vifpgn{(62.7)} & \vifsrn{72.7} & \vifpgn{(79.2)} & \vifsrn{0.0} & \vifpgn{(1.1)} & \vifsrn{81.3} & \vifpgn{(86.9)} & \vifsrn{0.0} & \vifpgn{\phantom{0}(0.0)} & \vifsrn{0.0} & \vifpgn{\phantom{0}(0.0)} & \vifsrn{0.0} & \vifpgn{(0.0)} & \vifsrn{40.0} & \vifpgn{(46.0)} & \vifsrn{50.0} & \vifpgn{(66.0)} \\
{\footnotesize Pour Manner} & \vifsrn{0.7} & \vifpgn{(0.9)} & \vifsrn{11.3} & \vifpgn{(36.1)} & \vifsrn{0.0} & \vifpgn{(1.7)} & \vifsrn{0.0} & \vifpgn{(2.2)} & \vifsrn{0.0} & \vifpgn{\phantom{0}(0.0)} & \vifsrn{0.0} & \vifpgn{\phantom{0}(0.0)} & \vifsrn{0.0} & \vifpgn{(0.5)} & \vifsrn{0.0} & \vifpgn{(0.3)} & \vifsrn{15.3} & \vifpgn{(39.5)} & \vifsrn{0.0} & \vifpgn{(1.8)} & \vifsrn{0.0} & \vifpgn{(1.9)} & \vifsrn{0.0} & \vifpgn{\phantom{0}(0.0)} & \vifsrn{0.0} & \vifpgn{\phantom{0}(0.0)} & \vifsrn{0.0} & \vifpgn{(0.6)} & \vifsrn{0.0} & \vifpgn{(0.0)} & \vifsrn{0.0} & \vifpgn{(0.0)} \\
{\footnotesize Coloring Basic} & \vifsrn{8.7} & \vifpgn{(12.8)} & \vifsrn{4.7} & \vifpgn{(9.0)} & \vifsrn{2.0} & \vifpgn{(3.4)} & \vifsrn{0.0} & \vifpgn{(1.0)} & \vifsrn{0.0} & \vifpgn{\phantom{0}(0.4)} & \vifsrn{0.0} & \vifpgn{\phantom{0}(1.2)} & \vifsrn{0.0} & \vifpgn{(0.0)} & \vifsrn{4.0} & \vifpgn{(9.7)} & \vifsrn{5.3} & \vifpgn{(8.7)} & \vifsrn{0.0} & \vifpgn{(1.7)} & \vifsrn{0.0} & \vifpgn{(0.7)} & \vifsrn{0.0} & \vifpgn{\phantom{0}(1.2)} & \vifsrn{0.0} & \vifpgn{\phantom{0}(0.8)} & \vifsrn{0.0} & \vifpgn{(0.0)} & \vifsrn{30.0} & \vifpgn{(40.0)} & \vifsrn{30.0} & \vifpgn{(45.0)} \\
{\footnotesize Coloring Advanced} & \vifsrn{0.0} & \vifpgn{(3.1)} & \vifsrn{0.0} & \vifpgn{(5.7)} & \vifsrn{0.0} & \vifpgn{(2.3)} & \vifsrn{0.0} & \vifpgn{(1.7)} & \vifsrn{0.0} & \vifpgn{\phantom{0}(0.5)} & \vifsrn{0.0} & \vifpgn{\phantom{0}(1.7)} & \vifsrn{0.0} & \vifpgn{(0.0)} & \vifsrn{0.0} & \vifpgn{(2.0)} & \vifsrn{0.0} & \vifpgn{(3.8)} & \vifsrn{0.0} & \vifpgn{(1.2)} & \vifsrn{0.0} & \vifpgn{(2.0)} & \vifsrn{0.0} & \vifpgn{\phantom{0}(0.5)} & \vifsrn{0.0} & \vifpgn{\phantom{0}(1.2)} & \vifsrn{0.0} & \vifpgn{(0.0)} & \vifsrn{10.0} & \vifpgn{(30.0)} & \vifsrn{0.0} & \vifpgn{(7.5)} \\
{\footnotesize Block Build Bridge} & \vifsrn{2.7} & \vifpgn{(23.4)} & \vifsrn{0.0} & \vifpgn{(24.3)} & \vifsrn{0.0} & \vifpgn{(24.7)} & \vifsrn{0.0} & \vifpgn{(29.4)} & \vifsrn{0.0} & \vifpgn{\phantom{0}(0.4)} & \vifsrn{0.0} & \vifpgn{\phantom{0}(0.0)} & \vifsrn{0.0} & \vifpgn{(6.4)} & \vifsrn{0.0} & \vifpgn{(23.1)} & \vifsrn{0.0} & \vifpgn{(19.6)} & \vifsrn{0.0} & \vifpgn{(26.1)} & \vifsrn{0.0} & \vifpgn{(28.1)} & \vifsrn{0.0} & \vifpgn{\phantom{0}(0.1)} & \vifsrn{0.0} & \vifpgn{\phantom{0}(0.2)} & \vifsrn{0.0} & \vifpgn{(7.9)} & \vifsrn{0.0} & \vifpgn{(26.5)} & \vifsrn{0.0} & \vifpgn{(18.7)} \\
{\footnotesize Block Build Castle} & \vifsrn{0.0} & \vifpgn{(13.6)} & \vifsrn{0.0} & \vifpgn{(19.2)} & \vifsrn{0.0} & \vifpgn{(18.5)} & \vifsrn{0.7} & \vifpgn{(31.3)} & \vifsrn{0.0} & \vifpgn{\phantom{0}(0.9)} & \vifsrn{0.0} & \vifpgn{\phantom{0}(0.5)} & \vifsrn{0.0} & \vifpgn{(2.3)} & \vifsrn{0.0} & \vifpgn{(9.9)} & \vifsrn{0.0} & \vifpgn{(15.0)} & \vifsrn{0.0} & \vifpgn{(14.2)} & \vifsrn{0.0} & \vifpgn{(20.2)} & \vifsrn{0.0} & \vifpgn{\phantom{0}(0.4)} & \vifsrn{0.0} & \vifpgn{\phantom{0}(0.2)} & \vifsrn{0.0} & \vifpgn{(2.1)} & \vifsrn{0.0} & \vifpgn{(15.0)} & \vifsrn{0.0} & \vifpgn{(5.5)} \\
\midrule
{\footnotesize Mean} & \vifsrn{49.2} & \vifpgn{(58.9)} & \vifsrn{49.3} & \vifpgn{(60.0)} & \vifsrn{28.2} & \vifpgn{(38.6)} & \vifsrn{33.3} & \vifpgn{(44.6)} & \vifsrn{13.5} & \vifpgn{(18.3)} & \vifsrn{5.3} & \vifpgn{(8.8)} & \vifpad{ICRT}{\vifsrn{21.0}} & \vifpgn{(25.0)} & \vifsrn{37.1} & \vifpgn{(50.5)} & \vifsrn{24.2} & \vifpgn{(41.0)} & \vifsrn{22.2} & \vifpgn{(34.2)} & \vifsrn{16.2} & \vifpgn{(28.1)} & \vifsrn{12.1} & \vifpgn{(19.5)} & \vifsrn{3.0} & \vifpgn{(5.8)} & \vifpad{ICRT}{\vifsrn{18.7}} & \vifpgn{(23.9)} & \vifsrn{22.9} & \vifpgn{(34.6)} & \vifsrn{22.5} & \vifpgn{(34.1)} \\
\end{tabular}}\ifdim\wd\vifbox>\textwidth\resizebox{\textwidth}{!}{\usebox{\vifbox}}\else\usebox{\vifbox}\fi
\caption{\vifsr{Success rate} (\%), with \textcolor{vifpg}{mean progress} (\%) in parentheses, on held-out environments (trained missions, new environments) and held-out missions; lang.: ordinary-language instruction. VLM agent: 10 test cases per family; other methods: up to 50 test cases (150 rollouts) per family and split. Mean: average over the 12 family groups, each first averaged over its families.}
\label{tab:results-main}\label{tab:results-video}\label{tab:results-svla-modality}\label{tab:results-pi05}
\end{table*}

\subsection{What Solving \robovif{} Needs}
\label{sec:desiderata}

VIF should enable a robot to take on an unfamiliar mission from a single demonstration, without retraining or carefully worded commands.
The requested goal, relations, or procedure may not have appeared during training, so the robot must use the demonstration to determine what to do and how to proceed.
This requires four core abilities:
\begin{enumerate}
\item \textbf{Observe.} Recover what happens in the demonstration, from fine-grained interactions and their effects on object states to the order and dependencies of events across the full procedure.
\item \textbf{Understand.} Infer which aspects of the demonstration define the mission: the outcomes, relations, and procedural constraints that must be preserved, and the incidental details that may change when carrying it out in a new environment. For example, a target order may be essential even when the exact reaching trajectory is not.
\item \textbf{Act competently.} Ground those requirements in the robot's own environment, identifying the relevant objects or locations and adapting its actions accurately. This requires feasible motions and feedback control as contacts and object states change.
\item \textbf{Act efficiently.} Process the instruction and generate actions with sufficiently low latency for timely responses and, ideally, real-time execution.
\end{enumerate}

We next benchmark representative robot policies on \robovif{} to examine how well current approaches meet these requirements.

\Needspace{10\baselineskip}
\section{Benchmarking}
\label{sec:experiments}

We evaluate how reliably robot policies fulfill instructed missions on \robovif{} and how well they generalize beyond their training tasks.
We compare several approaches on held-out environments and held-out missions (\S\ref{sec:axes}).
We also compare video and ordinary-language instructions to examine how instruction format affects performance.

\subsection{Methods}
\label{sec:methods}

We test several representative methods including behavior cloning (BC), VLA and agentic methods. 
\par\noindent\phantomsection\textbf{BC-Aux.}
BC-Aux is a small behavior-cloning policy that we propose as a reference for what a policy trained only on \robovif{} data can reach.
It is a six-layer transformer on top of frozen DINOv2~\cite{oquab2024dinov2} for image features and frozen CLIP~\cite{radford2021clip} for text features.
We use 16 frames from the instruction video as the visual instruction input, and the observation input includes the last 8 observation frames.
During training, only the transformer, its (two-layer) MLP output heads and its input modules are trained, with less than 0.02B trainable parameters.
Besides imitating actions, it is trained with auxiliary losses that were defined by a large language model \texttt{gpt-6-astra}~\cite{astra2026,astra2026card} for each family from the published dataset.
They are simple classification targets over the mission's key moments, such as presses, grasps and releases, or coarse directional prediction related to the task.
These losses apply only during training.
Details are given in Appendix~\ref{app:benchmarking-details}.

\paragraph{Other methods.}
X-VLA~\cite{zheng2025xvla} is a pretrained 0.9B-parameter vision-language-action model that we fine-tune fully.
Its video version receives 16 frames of the instruction video as extra camera views together with the fixed sentence ``Do the task shown in the video instruction''; its language version receives the ordinary-language instruction.
$\pi_{0.5}$~\cite{intelligence2025pi05} is a popular 3B-parameter VLA model and is fine-tuned from its base checkpoint; frames of the instruction video enter as extra images.
ICRT~\cite{fu2024icrt} is an in-context imitation policy whose prompt is a demonstration trajectory. The video prompt here also holds 16 instruction frames; however, unlike in its original setting, the prompt does not include the demonstrator's robot states and actions. It is initialized from DROID pretraining (the CrossMAE-RTX vision encoder and ICRT's DROID weights) and fine-tuned in full.
Finally, the \emph{VLM agent} is the uni-robot-agent harness~\cite{yuan2026democratizing} driving Qwen3.8-Flash, the hosted model built on the Qwen3.8-Next architecture~\cite{qiu2026qwen38next}.
It acts through tool calls such as end-effector moves, grasp and release.
It is not designed to be trainable and is not trained on \robovif{}.

\subsection{Experiments and Results}
\label{sec:exp-modality}
\label{sec:exp-understand}
\providecommand{\vifprov}[1]{\textcolor{black!42}{#1}}
\definecolor{vifsr}{HTML}{315A83}
\definecolor{vifpg}{HTML}{9152AA}
\providecommand{\vifsr}{}\renewcommand{\vifsr}[1]{\textcolor{vifsr}{#1}}
\providecommand{\vifprog}{}\renewcommand{\vifprog}[1]{{\scriptsize\textcolor{vifpg}{#1}}}
\providecommand{\vifuline}{}\renewcommand{\vifuline}[1]{\begingroup\setbox0\hbox{#1}\tikz[overlay,baseline=0pt]\draw[vifsr,line width=1.2pt,line cap=round](0.6pt,-2.8pt)--(\the\wd0-0.6pt,-2.8pt);\box0\endgroup}
\ifx\vifpadw\undefined\newlength{\vifpadw}\newlength{\vifpadp}\fi
\providecommand{\vifpad}{}\renewcommand{\vifpad}[2]{\settowidth{\vifpadw}{#1}\settowidth{\vifpadp}{\vifpgn{(00.0)}}\addtolength{\vifpadw}{-\vifpadp}\addtolength{\vifpadw}{-1pt}\ifdim\vifpadw>0pt\makebox[\vifpadw][r]{#2}\else#2\fi}
\providecommand{\vifsrn}{}\renewcommand{\vifsrn}[1]{{\footnotesize\textcolor{vifsr}{#1}}}
\providecommand{\vifpgn}{}\renewcommand{\vifpgn}[1]{{\fontsize{6pt}{7pt}\selectfont\textcolor{vifpg}{#1}}}
\providecommand{\vifprogp}[1]{{\scriptsize\textcolor{black!35}{#1}}}
\providecommand{\vifna}{\textcolor{black!25}{--}}
\providecommand{\vifpp}{\textcolor{black!45}{\textdagger}}
\providecommand{\vifunsc}[1]{\,\textcolor{black!55}{\tiny(+#1)}}
\ifx\vifbox\undefined\newsavebox{\vifbox}\fi
\ifx\vifboxb\undefined\newsavebox{\vifboxb}\fi

\begin{table}[t]
\centering\footnotesize
\setlength{\tabcolsep}{2.2pt}
\sbox{\vifbox}{\begin{tabular}{lr@{\hspace{1pt}}rr@{\hspace{1pt}}rr@{\hspace{1pt}}rr@{\hspace{1pt}}rr@{\hspace{1pt}}rr@{\hspace{1pt}}rr@{\hspace{1pt}}r}
 & \multicolumn{4}{c}{BC-Aux} & \multicolumn{4}{c}{X-VLA} & \multicolumn{4}{c}{$\pi_{0.5}$} & \multicolumn{2}{c}{ICRT} \\\cmidrule(lr){2-5}\cmidrule(lr){6-9}\cmidrule(lr){10-13}\cmidrule(lr){14-15}
Families & \multicolumn{2}{c}{video} & \multicolumn{2}{c}{lang.} & \multicolumn{2}{c}{video} & \multicolumn{2}{c}{lang.} & \multicolumn{2}{c}{video} & \multicolumn{2}{c}{lang.} & \multicolumn{2}{c}{video} \\
\midrule
{\footnotesize Organize Placement} & \vifsrn{35.6} & \vifpgn{(70.1)} & \vifsrn{60.0} & \vifpgn{(84.2)} & \vifsrn{4.8} & \vifpgn{(22.4)} & \vifsrn{6.0} & \vifpgn{(26.3)} & \vifsrn{0.0} & \vifpgn{\phantom{0}(4.2)} & \vifsrn{0.0} & \vifpgn{\phantom{0}(0.0)} & \vifsrn{0.0} & \vifpgn{(0.0)} \\
{\footnotesize Organize Desk Zones} & \vifsrn{3.3} & \vifpgn{(14.1)} & \vifsrn{0.0} & \vifpgn{(7.2)} & \vifsrn{1.3} & \vifpgn{(16.3)} & \vifsrn{4.0} & \vifpgn{(15.6)} & \vifsrn{0.0} & \vifpgn{\phantom{0}(0.0)} & \vifsrn{0.0} & \vifpgn{\phantom{0}(0.0)} & \vifsrn{0.0} & \vifpgn{(0.0)} \\
{\footnotesize Wandwork Circling} & \vifsrn{7.6} & \vifpgn{(41.5)} & \vifsrn{0.0} & \vifpgn{(6.8)} & \vifsrn{0.0} & \vifpgn{(7.2)} & \vifsrn{0.0} & \vifpgn{(6.3)} & \vifsrn{0.0} & \vifpgn{\phantom{0}(0.0)} & \vifsrn{0.0} & \vifpgn{\phantom{0}(0.0)} & \vifsrn{0.0} & \vifpgn{(0.0)} \\
{\footnotesize Wandwork Route} & \vifsrn{43.4} & \vifpgn{(58.0)} & \vifsrn{70.0} & \vifpgn{(78.2)} & \vifsrn{15.5} & \vifpgn{(33.5)} & \vifsrn{10.7} & \vifpgn{(29.4)} & \vifsrn{22.8} & \vifpgn{(36.0)} & \vifsrn{18.3} & \vifpgn{(31.1)} & \vifsrn{25.9} & \vifpgn{(39.8)} \\
{\footnotesize Train Cargo} & \vifsrn{64.0} & \vifpgn{(70.4)} & \vifsrn{80.7} & \vifpgn{(84.9)} & \vifsrn{0.0} & \vifpgn{(0.3)} & \vifsrn{76.7} & \vifpgn{(83.8)} & \vifsrn{0.0} & \vifpgn{\phantom{0}(0.0)} & \vifsrn{0.0} & \vifpgn{\phantom{0}(0.0)} & \vifsrn{0.0} & \vifpgn{(0.0)} \\
{\footnotesize Pour Manner} & \vifsrn{0.0} & \vifpgn{(0.7)} & \vifsrn{12.7} & \vifpgn{(38.5)} & \vifsrn{0.0} & \vifpgn{(1.5)} & \vifsrn{0.0} & \vifpgn{(1.6)} & \vifsrn{0.0} & \vifpgn{\phantom{0}(0.0)} & \vifsrn{0.0} & \vifpgn{\phantom{0}(0.0)} & \vifsrn{0.0} & \vifpgn{(0.5)} \\
{\footnotesize Coloring Basic} & \vifsrn{0.0} & \vifpgn{(6.7)} & \vifsrn{0.0} & \vifpgn{(7.7)} & \vifsrn{0.7} & \vifpgn{(2.7)} & \vifsrn{0.0} & \vifpgn{(1.0)} & \vifsrn{0.0} & \vifpgn{\phantom{0}(0.0)} & \vifsrn{0.0} & \vifpgn{\phantom{0}(0.4)} & \vifsrn{0.0} & \vifpgn{(0.0)} \\
{\footnotesize Coloring Advanced} & \vifsrn{0.0} & \vifpgn{(2.8)} & \vifsrn{0.0} & \vifpgn{(4.7)} & \vifsrn{0.0} & \vifpgn{(2.2)} & \vifsrn{0.0} & \vifpgn{(3.3)} & \vifsrn{0.0} & \vifpgn{\phantom{0}(0.4)} & \vifsrn{0.0} & \vifpgn{\phantom{0}(0.8)} & \vifsrn{0.0} & \vifpgn{(0.0)} \\
{\footnotesize Block Build Castle} & \vifsrn{0.0} & \vifpgn{(7.6)} & \vifsrn{0.0} & \vifpgn{(8.9)} & \vifsrn{0.0} & \vifpgn{(14.0)} & \vifsrn{0.0} & \vifpgn{(15.9)} & \vifsrn{0.0} & \vifpgn{\phantom{0}(0.4)} & \vifsrn{0.0} & \vifpgn{\phantom{0}(0.1)} & \vifsrn{0.0} & \vifpgn{(0.8)} \\
\midrule
{\footnotesize Mean} & \vifsrn{18.2} & \vifpgn{(29.2)} & \vifsrn{26.4} & \vifpgn{(37.8)} & \vifsrn{1.9} & \vifpgn{(9.7)} & \vifsrn{14.5} & \vifpgn{(23.7)} & \vifsrn{1.9} & \vifpgn{(3.5)} & \vifsrn{1.5} & \vifpgn{(2.7)} & \vifpad{ICRT}{\vifsrn{2.2}} & \vifpgn{(3.5)} \\
\end{tabular}}\ifdim\wd\vifbox>\columnwidth\resizebox{\columnwidth}{!}{\usebox{\vifbox}}\else\usebox{\vifbox}\fi
\caption{\vifsr{Success rate} (\%), with \textcolor{vifpg}{mean progress} (\%) in parentheses, on unseen combinations of familiar mission components. Mean: average over family groups, each first averaged over its families.}
\label{tab:results-uc}
\vspace{-14pt}
\end{table}

Each learned method trains one model per family on that family's training split (\S\ref{sec:benchmark}) and is scored at the last saved checkpoint (Table~\ref{tab:results-main}).
Each model receives the mission in one format, the instruction video or the ordinary-language instruction.

All methods are tested on the standard counterfactual test set including held-out environments (HE) and held-out missions (HM), except for the VLM agent, which is evaluated only on held-out missions because it is a zero-shot method.
To further analyze generalization to held-out missions, we evaluate an additional \emph{unseen-combination} (UC) condition in nine families (Table~\ref{tab:results-uc}) in which missions are new combinations of subtasks seen in training.

Besides success rate, the share of rollouts with $\tau\models\varphi_m$, we also report \emph{progress}.
For a discrete mission, $\varphi_m$ requires $n_m$ steps, such as a correct press or a correctly placed piece, and forbids wrong events; a rollout that completes $c$ of these steps with $w$ wrong or physically invalid events has progress $c/(n_m+w)$, so progress reaches 100 only when $\tau\models\varphi_m$.
For a continuous mission, progress is the evaluator's proximity score to the goal configuration.

\begin{figure}[!htb]
\centering
\includegraphics[width=\columnwidth]{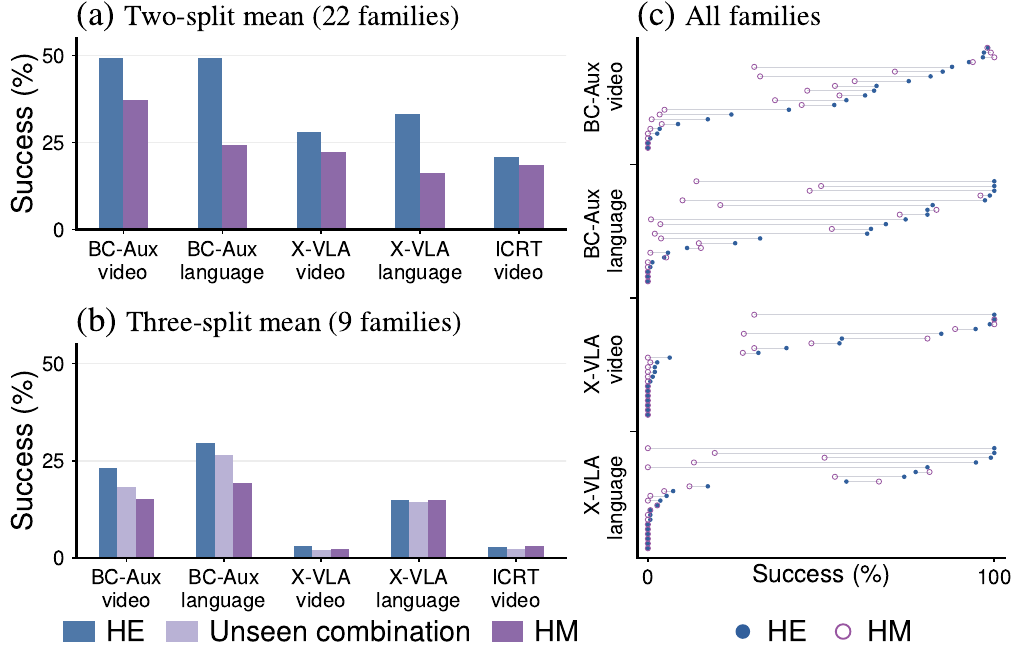}
\vspace{-18pt}
\caption{Benchmark success patterns: (a) means over all 22 families and (b) over the nine with unseen combinations, averaged first within each family group and then across groups; (c) all 22 families for BC-Aux and X-VLA with video and language instructions.}
\label{fig:benchmark-summary}
\end{figure}

We observe the following in Tables~\ref{tab:results-main} and~\ref{tab:results-uc}:
\begin{itemize}

\item \textbf{Overall performance.}
BC-Aux has the highest aggregate success, showing learnability despite limited representation capacity.
X-VLA and $\pi_{0.5}$, popular VLA solutions, perform well on some families with some formats but are weaker overall.
ICRT, initialized from DROID pretraining, reaches a mean success of 21.0 on HE: it does well on Touch in Order Spatial, Jump Start, and the basic levels of Box Modules, Desk Lamp and Paper Cut, but stays near zero on Organize, Train Cargo, Pour Manner, Coloring and Touch in Order Object.
\item \textbf{Held-out missions are harder than held-out environments.}
How much harder depends on the family (Figure~\ref{fig:benchmark-summary}c): BC-Aux with video stays above 90 on both splits in Bookcase Shelves and Jump Start but falls from 87.8 to 30.7 in Box Modules Basic.
Every held-out mission contains a part that no training mission has.
For BC-Aux, recombining trained subtasks is already hard: on the nine families with unseen combinations, its mean success is 18.2 with video and 26.4 with language (Table~\ref{tab:results-uc}).
\begin{figure}[!htb]
\centering
\includegraphics[width=\columnwidth]{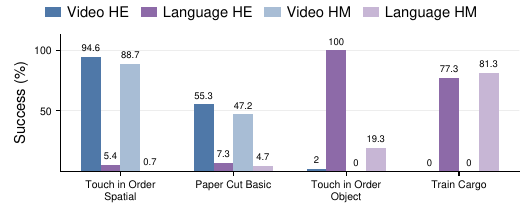}
\vspace{-18pt}
\caption{X-VLA success (\%) with video and with language instructions on four families (HE and HM).}
\label{fig:benchmark-modality}
\end{figure}

\item \textbf{Video conveys spatial requirements more directly.}
Video outperforms language on Touch in Order Spatial and Paper Cut Basic (Figure~\ref{fig:benchmark-modality}).
Video makes spatial targets explicit; in Paper Cut, ordinary descriptions also lack the precision required by the evaluator.
\item \textbf{Can policies read video as well as language?}
On Touch in Order Object and Train Cargo, language directly names the targets and their order, requiring little inference about what to do.
Yet X-VLA is far less successful with video than with language (Figure~\ref{fig:benchmark-modality}).
BC-Aux can follow videos on both tasks, but shows a clear language advantage on the more demanding Pour Manner.
These gaps highlight the observation and understanding challenges in \S\ref{sec:desiderata}.
\item \textbf{Progress reveals partial competence on challenging tasks beyond strict success.}
For instance, Block Build, which requires stacking up to 15 blocks correctly and precisely, often retains measurable progress even when exact success is rare. The progress score thus separates partial execution from complete failure.
\item \textbf{The agentic method exhibits zero-shot ability on pick-and-place-style families.}
The zero-shot VLM agent is strong on pick-and-place missions such as Box Modules, Train Cargo and Organize Desk Zones.
Its performance is less consistent on tasks requiring precise routing, tool use or long assembly.
\end{itemize}

\section{Exploring Further Questions with \robovif{}}
\label{sec:findings}

\subsection{Alternative Forms of Task Instructions}
\label{sec:findings-format}

\par
\begin{figure}[h]
\centering
\includegraphics[width=\columnwidth]{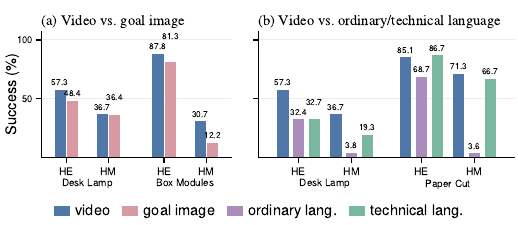}
\caption{For BC-Aux, (a) goal images specify the outcome but omit how to reach it; they fall clearly behind video on Box Modules held-out missions and Desk Lamp held-out environments. (b) Technical language substantially narrows the gap between ordinary language and video, especially on held-out missions.}
\label{fig:instruction-formats}
\end{figure}

\noindent\phantomsection\textbf{Goal images and technical language.}\label{sec:findings-goal-image}\label{sec:findings-technical}
We compare BC-Aux with video, goal images, and ordinary or technical language instructions in Figure~\ref{fig:instruction-formats}. 

\par
\begin{figure}[t]
\centering
\captionsetup[subfigure]{position=top,font={scriptsize},justification=raggedright,singlelinecheck=false,skip=3pt}
\begin{tabular}{@{}p{.58\columnwidth}@{\hspace{.0372\columnwidth}}p{.3828\columnwidth}@{}}
\begin{subfigure}[t]{\linewidth}
\vspace{0pt}
\caption{The robot installs the shelf boards.}
\label{fig:bookcase-instruction-robot}
\end{subfigure}
&
\begin{subfigure}[t]{\linewidth}
\vspace{0pt}
\setcounter{subfigure}{2}
\caption{Pressing triggers glow.}
\label{fig:touch-pointer-conditions}
\end{subfigure}\\[-2pt]
\includegraphics[width=.32\linewidth]{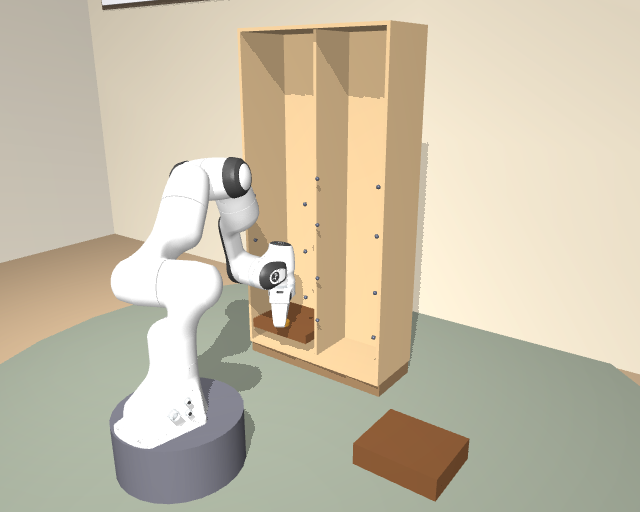}\hfill
\includegraphics[width=.32\linewidth]{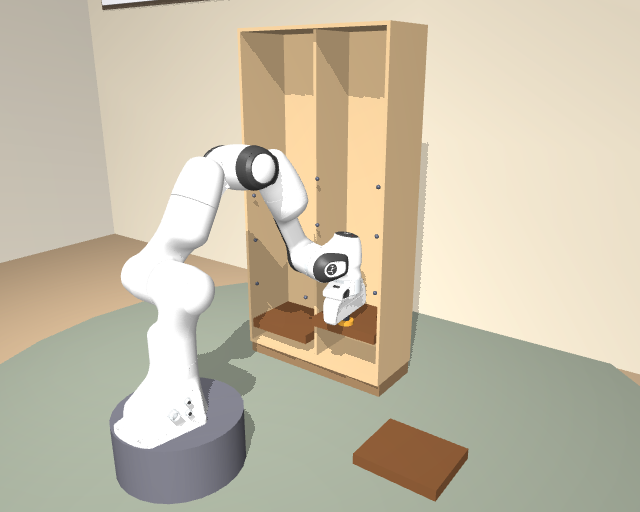}\hfill
\includegraphics[width=.32\linewidth]{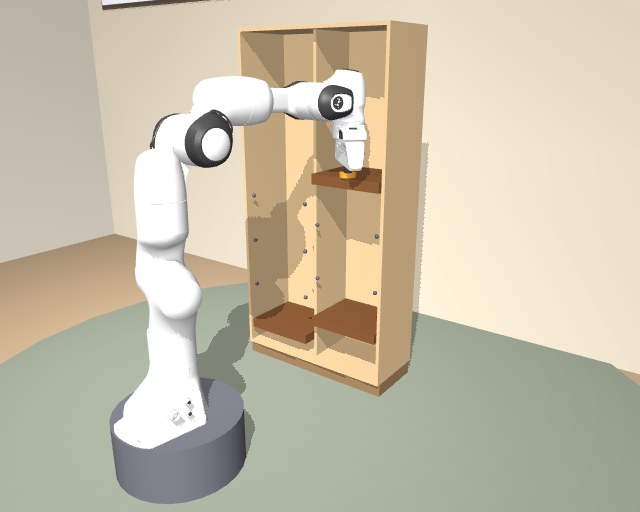}
&
\includegraphics[width=.1856\columnwidth,height=.14848\columnwidth,trim=0 29 0 29,clip]{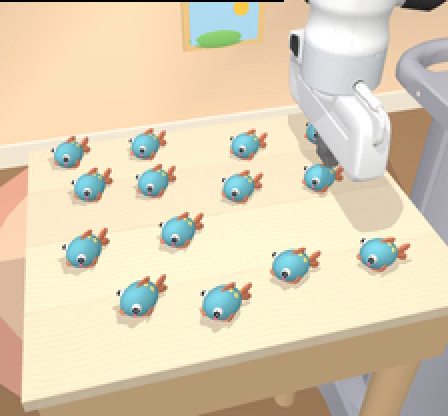}\hfill
\includegraphics[width=.1856\columnwidth,height=.14848\columnwidth,trim=0 29 0 29,clip]{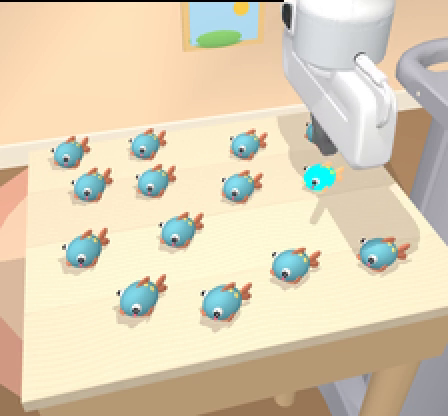}\\[3pt]
\begin{subfigure}[t]{\linewidth}
\vspace{0pt}
\setcounter{subfigure}{1}
\caption{The stick points to the slots without installing any boards.}
\label{fig:bookcase-instruction-pointer}
\end{subfigure}
&
\begin{subfigure}[t]{\linewidth}
\vspace{0pt}
\setcounter{subfigure}{3}
\caption{Pointing produces no glow.}
\label{fig:touch-finger-pointing}
\end{subfigure}\\[-2pt]
\includegraphics[width=.32\linewidth]{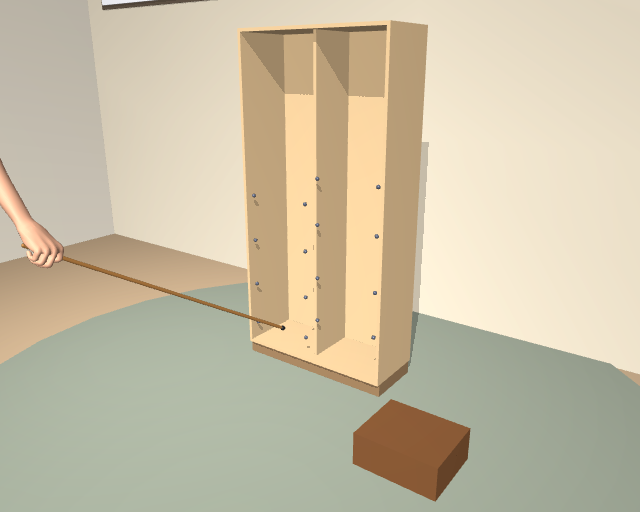}\hfill
\includegraphics[width=.32\linewidth]{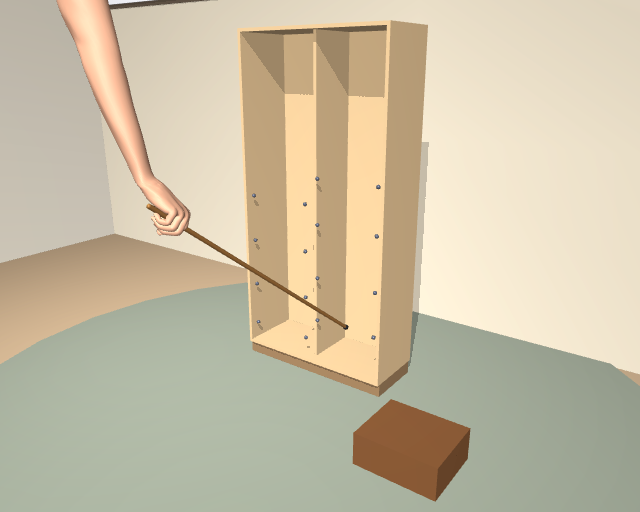}\hfill
\includegraphics[width=.32\linewidth]{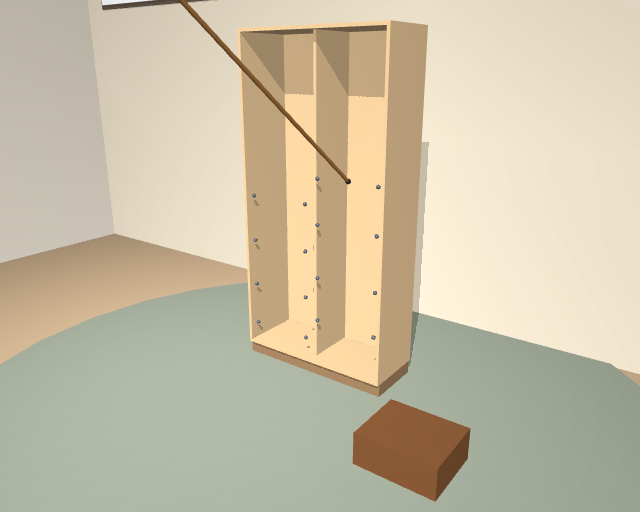}
&
\includegraphics[width=.1856\columnwidth,height=.14848\columnwidth,trim=0 29 0 29,clip]{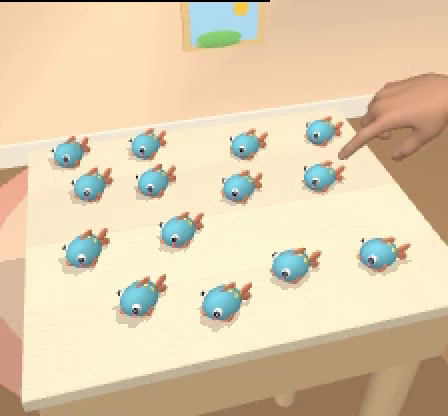}\hfill
\includegraphics[width=.1856\columnwidth,height=.14848\columnwidth,trim=0 29 0 29,clip]{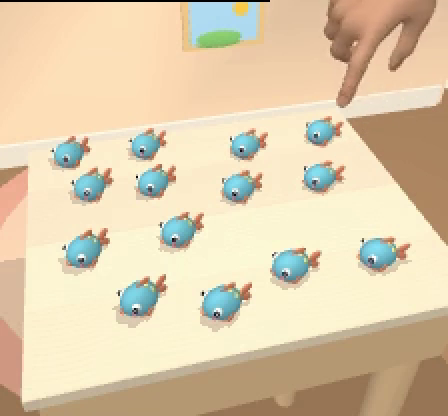}
\end{tabular}
\setcounter{subfigure}{4}
\caption{Robot and pointer instructions (a, b: Bookcase Shelves; c, d: Touch in Order Spatial).}
\label{fig:bookcase-instruction-forms}
\end{figure}

\noindent\phantomsection\textbf{Pointer instructions.}\label{sec:findings-presentation}\label{sec:findings-hand}
Our instruction packet also includes pointing videos that indicate targets without executing the task (Figure~\ref{fig:bookcase-instruction-forms}).
BC-Aux learns to follow these instructions on Bookcase Shelves, but policies trained on robot videos transfer poorly to pointing (Table~\ref{tab:instruction-diagnostics}).

To better understand this transfer gap, we retain the robot's motion but remove the glow produced by pressing toys in Touch in Order Spatial instruction videos.
BC-Aux is largely unaffected, whereas X-VLA degrades sharply.
This contrast suggests that BC-Aux relies more on the robot's actions, while X-VLA relies on their visible effects to read the instruction.

\begin{table}[t]
\centering\fontsize{6.843pt}{8.554pt}\selectfont
\setlength{\tabcolsep}{2.5pt}
\newcommand{\instructiongrouprule}{%
  \noalign{\vskip1.2pt}%
  \arrayrulecolor{black!45}\cline{2-5}\arrayrulecolor{black}%
  \noalign{\vskip1.2pt}%
}
\begin{tabular*}{\columnwidth}{@{\extracolsep{\fill}}lllrr@{}}
\toprule
Policy & Training inst. & Test inst. & HE & HM\\
\midrule
\multicolumn{5}{@{}l}{\textit{Bookcase Shelves Basic: pointer instructions}}\\
\multirow{3}{*}{BC-Aux} & \multirow{2}{*}{Robot} & Robot & 92.7 & 93.8\\
 & & Pointer & 0.0 & 1.3\\
\instructiongrouprule
 & Pointer & Pointer & 86.7 & 79.3\\
\midrule
\multicolumn{5}{@{}l}{\textit{Touch in Order Spatial: no glow in the instruction video}}\\
\multirow{3}{*}{BC-Aux} & \multirow{3}{*}{Robot} & Robot & 66.0 & 54.0\\
 & & Robot (no glow) & 64.6 & 50.7\\
 & & Finger pointing & 0.0 & 0.0\\
\instructiongrouprule
\multirow{3}{*}{X-VLA} & \multirow{3}{*}{Robot} & Robot & 94.6 & 88.7\\
 & & Robot (no glow) & 3.4 & 0.0\\
 & & Finger pointing & 0.0 & 0.0\\
\midrule
\multicolumn{5}{@{}l}{\textit{Touch in Order Spatial: single-format and joint training}}\\
\multirow{6}{*}{BC-Aux} & Robot & Robot & 66.0 & 54.0\\
\instructiongrouprule
 & Schematic & Schematic & 87.1 & 67.3\\
\instructiongrouprule
 & \multirow{4}{*}{Joint} & Robot & 38.1 & 23.3\\
 & & Schematic & 55.8 & 34.0\\
 & & Ordinary lang. & 18.4 & 5.3\\
 & & Technical lang. & 51.7 & 34.0\\
\bottomrule
\end{tabular*}
\caption{Success (\%) with alternative instructions. Robot (no glow): toy glow removed from the instruction video only. Training inst. and Test inst. name the instruction format; Robot is the robot video.}
\label{tab:instruction-diagnostics}
\end{table}

\paragraph{Schematic and combining instructions.}\label{sec:findings-schematic}
For Touch in Order Spatial, schematic instructions show the toys from above, with numbers and arrows specifying which toys to press and in what order (Figure~\ref{fig:instruction-format-examples}).
BC-Aux learns to follow these drawings when trained on them, but a video-trained model does not follow them without retraining.
We jointly train one policy on video, schematics, ordinary language, and technical language, sampling one format uniformly for each training example.
The resulting policy succeeds with all four instruction formats on both held-out environments and held-out missions, although ordinary language stays well below the other three (Table~\ref{tab:instruction-diagnostics}).

\subsection{A Frontier Model through a General Robot Interface}
\label{sec:findings-astra}
We examine target reading and robot execution with \texttt{gpt-6-astra}~\cite{astra2026,astra2026card} under several interfaces. Both the direct closed-loop and open-loop settings use the benchmark's video-instruction modality.

\paragraph{Direct closed-loop.}
On Touch in Order, Coloring, and Desk Lamp, \texttt{gpt-6-astra} selects actions from ongoing visual feedback, with inference calls averaging 11\,s, yet no rollout succeeds.
The best Touch in Order progress is two out of three targets completed, even given $4$ times the published time horizon allowance and about 26,100\,s (over 7 hours) of inference.

\paragraph{Open-loop execution.}
\texttt{gpt-6-astra} first generates a complete policy that executes without further model calls (\emph{Direct}). We then use execution feedback from the released training split to refine the generation prompt (\emph{Standalone}) or develop a reusable controller for predicted targets (\emph{Shared}), and freeze the recipes for testing. Both developed recipes improve Touch in Order success over Direct, and Shared also improves progress on Coloring (Table~\ref{tab:findings-astra}).

\paragraph{VLM-agent integration.}
We replace Qwen with \texttt{gpt-6-astra} in the same VLM-agent framework~\cite{yuan2026democratizing}. Language outperforms video on Touch in Order, but neither modality succeeds on Coloring Advanced (Table~\ref{tab:findings-astra}).

\begin{table}[h]
\vspace{6pt}
\centering\fontsize{6.843pt}{8.554pt}\selectfont
\setlength{\tabcolsep}{0.5pt}
\newcommand{\tFourCell}[2]{\textcolor{vifsr}{#1}\,\textcolor{vifpg}{\fontsize{6pt}{7pt}\selectfont(#2)}}
\begin{tabular*}{\columnwidth}{@{\extracolsep{\fill}}lcccccc@{}}
 & Target reading & \multicolumn{3}{c}{Open-loop execution} & \multicolumn{2}{c}{VLM-agent}\\
\cmidrule(lr){3-5}\cmidrule(lr){6-7}
Family & (0--100) & Direct & Standalone & Shared & Lang. & Video\\
\midrule
Touch in Order Object & 96.7 & \tFourCell{0.0}{12.3} & \tFourCell{83.3}{90.7} & \tFourCell{96.7}{98.0} & \textcolor{vifsr}{70.0} & \textcolor{vifsr}{0.0}\\
Touch in Order Spatial & 96.7 & \tFourCell{6.7}{17.4} & \tFourCell{53.3}{73.5} & \tFourCell{83.3}{92.9} & \textcolor{vifsr}{30.0} & \textcolor{vifsr}{10.0}\\
Coloring Basic & 90.0 & \tFourCell{0.0}{0.0} & \tFourCell{0.0}{0.0} & \tFourCell{40.0}{65.0} & \textcolor{vifsr}{10.0} & \textcolor{vifsr}{10.0}\\
Coloring Advanced & 80.0 & \tFourCell{0.0}{0.0} & \tFourCell{0.0}{0.0} & \tFourCell{0.0}{42.5} & \textcolor{vifsr}{0.0} & \textcolor{vifsr}{0.0}\\
Desk Lamp Basic & 98.9 & \tFourCell{0.0}{0.7} & \tFourCell{0.0}{0.6} & \tFourCell{0.0}{0.7} & \textcolor{vifsr}{0.0} & \textcolor{vifsr}{20.0}\\
Desk Lamp Advanced & 98.8 & \tFourCell{0.0}{13.4} & \tFourCell{0.0}{10.8} & \tFourCell{0.0}{10.4} & \textcolor{vifsr}{10.0} & \textcolor{vifsr}{20.0}\\
\end{tabular*}
\caption{\texttt{gpt-6-astra}: reading accuracy (Touch/Coloring) or matching score (Lamp), on a 0--100 scale; execution \textcolor{vifsr}{success rate} (\textcolor{vifpg}{mean progress}) in \%. Open-loop: 15 HE + 15 HM instructions per task, video input. VLM-agent: 5 HE + 5 HM per task and modality.}
\label{tab:findings-astra}
\end{table}

\subsection{Extending Visual Instructions with Language}
\label{sec:findings-multimodal}

\begin{figure}[t]
\centering
\includegraphics[width=\columnwidth]{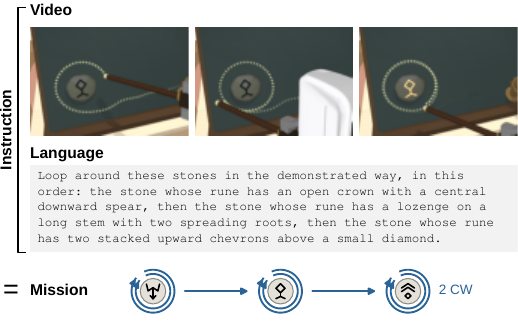}
\caption{One Wandwork Circling instruction and the mission it defines: the video gives the motion (two clockwise loops around a stone), and the sentence names the stones and their order.}
\label{fig:findings-visual-language}
\end{figure}

RoboVIF also supports missions specified jointly by video and language.
For instance, in Wandwork Circling, the video can specify how to move (the loop direction and count) while language identifies stones by their rune shapes and specifies their order.
Figure~\ref{fig:findings-visual-language} shows one such instruction: the video gives the required motion to complete a subtask and the sentence names the subtasks to complete and their order.
Two videos paired with two sentences define four missions to build a counterfactual test case.

A BC-Aux policy given full video-language instructions achieves a success rate (mean progress) of \vifsr{64.0}~\textcolor{vifpg}{(87.5)} on HE and \vifsr{32.5}~\textcolor{vifpg}{(77.7)} on unseen combinations.
HM stays near zero, \vifsr{1.0}~\textcolor{vifpg}{(23.8)}, because it requires grounding rune descriptions never seen in training.
Separately trained single-channel policies with the same recipe achieve \vifsr{29.0}~\textcolor{vifpg}{(56.7)} on HE with language only, and \vifsr{0.0}~\textcolor{vifpg}{(3.8)} with video only; neither channel alone identifies the mission.

\section{Conclusion and Limitations}
\label{sec:discussion}

Showing is one of the most natural ways to tell someone what to do.
A robot that follows visual instructions could take on a new mission from one demonstration, without retraining or carefully worded commands.
\robovif{} makes this ability measurable: each environment admits several missions, so reliable success across them requires following the instruction.
As expected, the strongest current policies fulfill trained missions in new environments more reliably than they fulfill new missions, and reading a mission correctly does not yet mean carrying it out.
This calls for methods that watch a whole demonstration, infer its intent, and act on it competently and in real time (\S\ref{sec:desiderata}).
We hope \robovif{} serves the community as a preliminary testbed for this ideal.

\par\noindent\phantomsection\textbf{Limitations.}
\robovif{} is simulated, with relaxed physics that simplifies certain tasks to accommodate current robotics systems' abilities.
The video instructions come from scripted oracles.

{
    \small
    \bibliographystyle{ieeenat_fullname}
    \bibliography{main_v2}
}

\clearpage
\onecolumn
\appendix
\renewcommand{\thetable}{S\arabic{table}}
\renewcommand{\thefigure}{S\arabic{figure}}
\setcounter{table}{0}
\setcounter{figure}{0}
\captionsetup{hypcap=false}
\captionsetup[table]{font=small}
\setcounter{tocdepth}{2}
\makeatletter
\renewcommand*\l@subsection{\@dottedtocline{2}{1.5em}{3em}}
\makeatother

\begin{center}
  {\Large\bfseries Appendix}
\end{center}
\vspace{0.5em}

\section{Task Guide}
\label{app:tasks}
\label{sec:families}
We present the 22 tasks in \robovif{}, with examples of their instructions, task requirements, environment transfer and generalization tests. Figure~\ref{fig:guide-basic-examples} compares the Basic and Advanced versions. The detailed task descriptions and examples below use Advanced wherever both versions are available.

\begin{center}
\begin{minipage}{\linewidth}
\newcommand{\basicExamplePair}[4]{%
  \begin{minipage}[t]{0.485\linewidth}
  \centering
  \textbf{#1}\par\smallskip
  \includegraphics[width=\linewidth]{fig/task_guide/basic_examples_#2.jpg}\par
  \smallskip
  \begin{minipage}[t]{0.495\linewidth}\centering\small
    \textbf{Basic}\par #3
  \end{minipage}\hfill
  \begin{minipage}[t]{0.495\linewidth}\centering\small
    \textbf{Advanced}\par #4
  \end{minipage}
  \end{minipage}%
}
\noindent
\basicExamplePair{Jump Start}{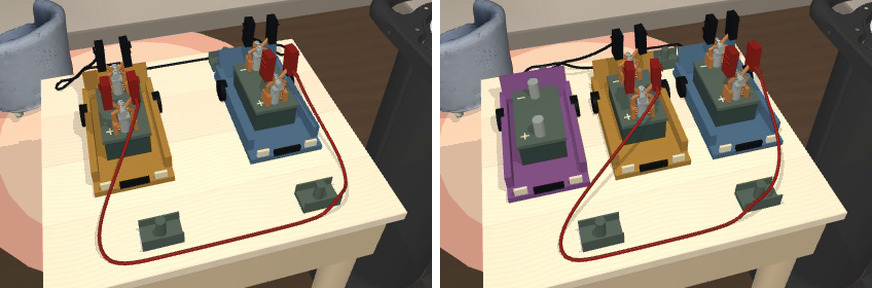}{2 cars}{3 cars, one unused}\hfill
\basicExamplePair{Coloring}{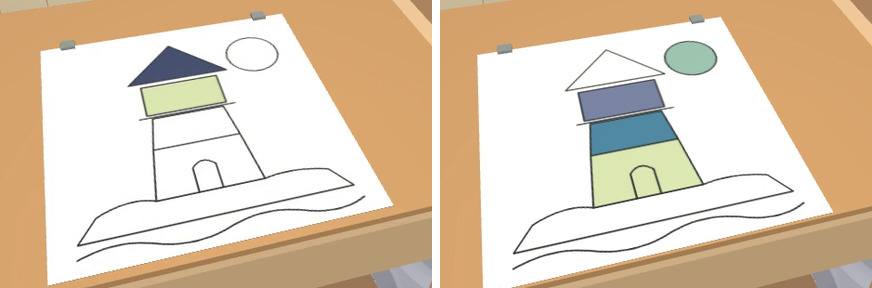}{1--2 target regions}{4 target regions}\par\medskip
\noindent
\basicExamplePair{Bookcase Shelves}{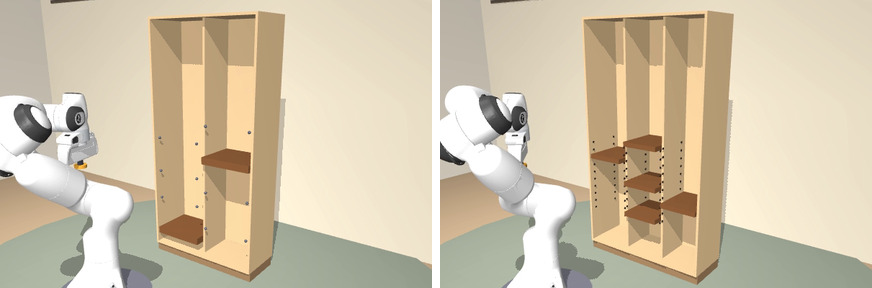}{2--3 boards in 2 columns}{4--5 boards in 3 columns}\hfill
\basicExamplePair{Box Modules}{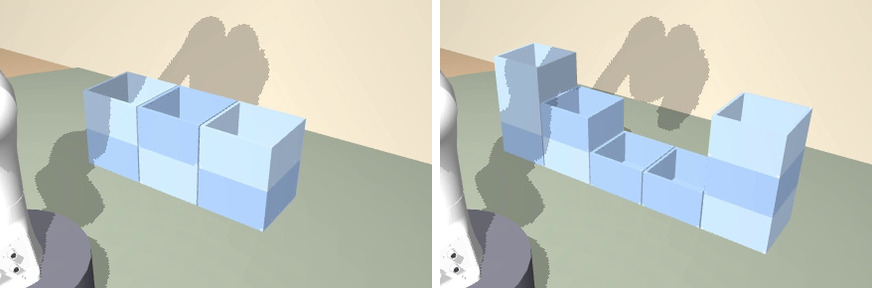}{6 boxes in 3 columns}{10 boxes in 5 columns}\par\medskip
\noindent
\basicExamplePair{Desk Lamp}{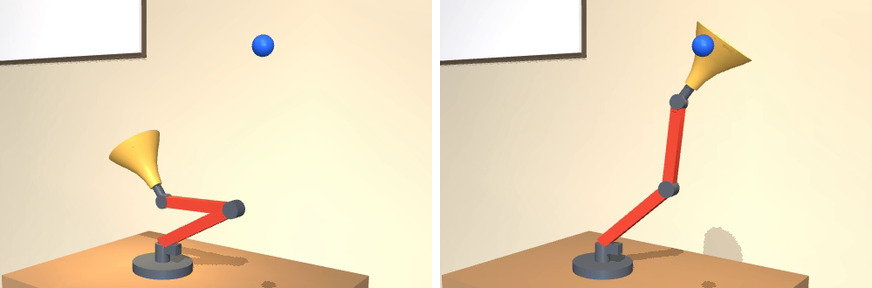}{3 planar joints}{5 joints with yaw and side tilt}\hfill
\basicExamplePair{Paper Cut}{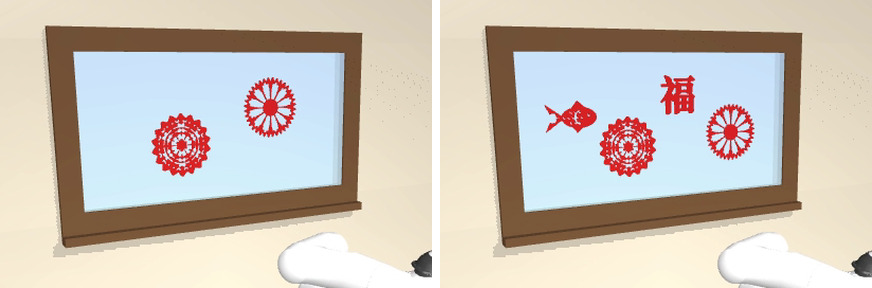}{2 doilies}{2 doilies, fish and \textit{fu}}\par
\captionof{figure}{Final frames from benchmark instruction videos for the six Basic--Advanced task pairs.}
\label{fig:guide-basic-examples}
\end{minipage}
\end{center}

\clearpage
\newcommand{\TaskGuideLanguageBox}[1]{%
  \par\vspace{2pt}\begingroup
  \setlength{\fboxsep}{5pt}%
  \setlength{\fboxrule}{0.4pt}%
  \noindent\fcolorbox{vifblue!50}{vifblue!3}{%
    \begin{minipage}{\dimexpr\linewidth-2\fboxsep-2\fboxrule\relax}
      \small\sffamily\raggedright\frenchspacing
      \setlength{\baselineskip}{10.5pt}
      #1\par
    \end{minipage}%
  }\par\endgroup\vspace{2pt}
}
\newcommand{\TaskGuidePrompt}[2]{%
  \textbf{#1}\enspace
  #2%
}

\subsection{Touch in Order Object}\label{app:touch}
\subsubsection{Task and Instructions}
The robot presses three to five targets among four to eight distinct toys, in the demonstrated order. Pressed toys remain lit after springing back.

\noindent\textbf{Success condition.}
The recorded presses must exactly match the requested toy sequence, with no missing, repeated or extra touches. Pressing the right set of toys in a different order does not suffice.

\begin{center}\begin{minipage}{\linewidth}\includegraphics[width=\linewidth]{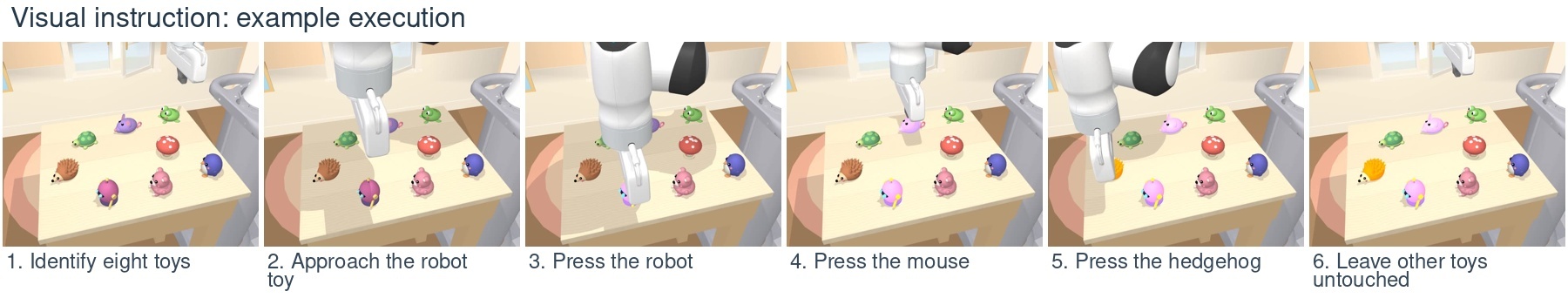}
\TaskGuideLanguageBox{%
  \TaskGuidePrompt{Ordinary-language instruction.}{
    Touch the magenta robot, then the purple mouse, then the brown hedgehog, in exactly that order. Do not touch any other toy.
  }%
}
\captionof{figure}{The video and sentence specify the same toy identities and touch order.}\label{fig:guide-touch-object}\end{minipage}\end{center}

\subsubsection{Environment Transfer}
Toy identities stay fixed while their positions change. The robot must recognize the demonstrated toys and press them at their new locations.

\begin{center}\begin{minipage}{\linewidth}\centering
\includegraphics[width=0.82\linewidth]{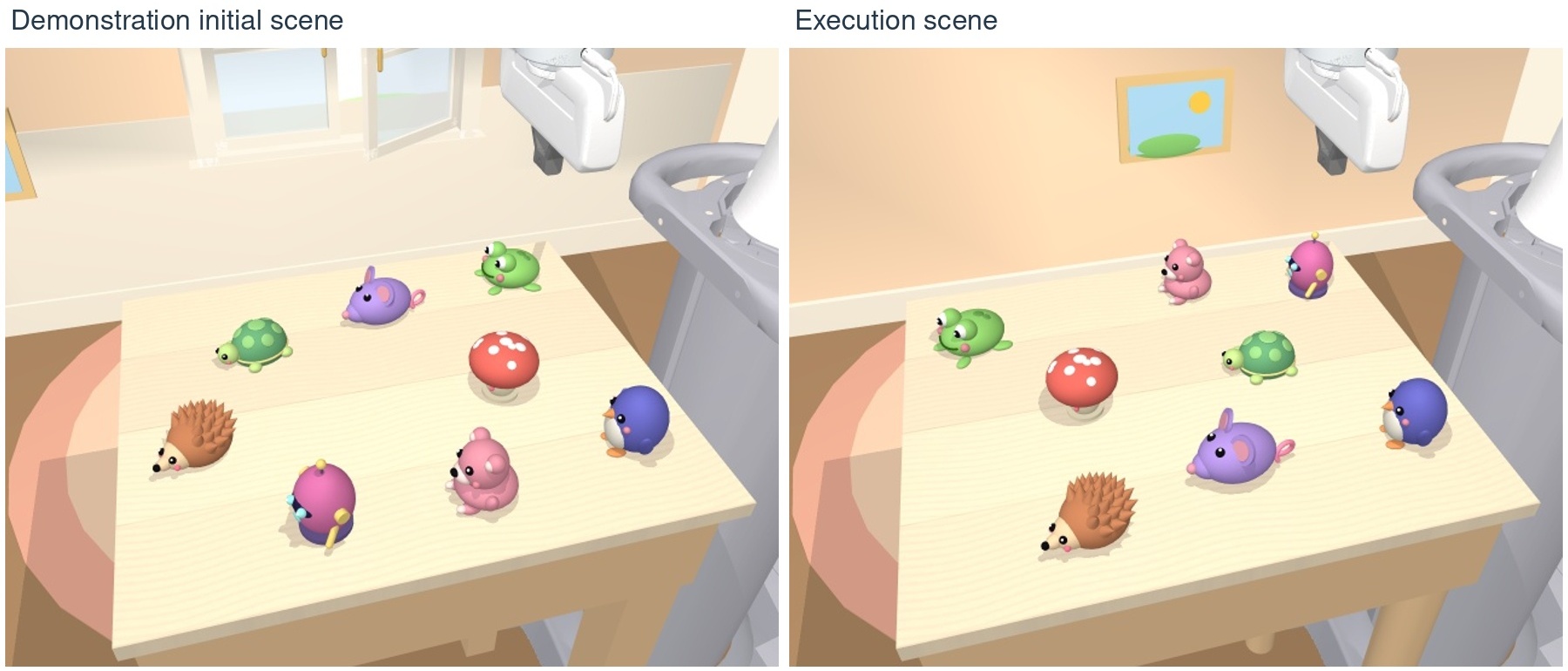}
\captionof{figure}{Initial state of the instruction environment (left) and test environment (right).}\label{fig:transfer-touch-object}
\end{minipage}\end{center}

\clearpage
\subsubsection{Generalization}
Held-out environments rearrange familiar toys while preserving the requested order. Held-out missions introduce toy kinds absent from training, including bee, hen, fish and snail. The examples contrast the familiar frog $\rightarrow$ ladybug $\rightarrow$ duck sequence with duck $\rightarrow$ mouse $\rightarrow$ snail, whose final target is new.

\begin{center}\includegraphics[width=\textwidth]{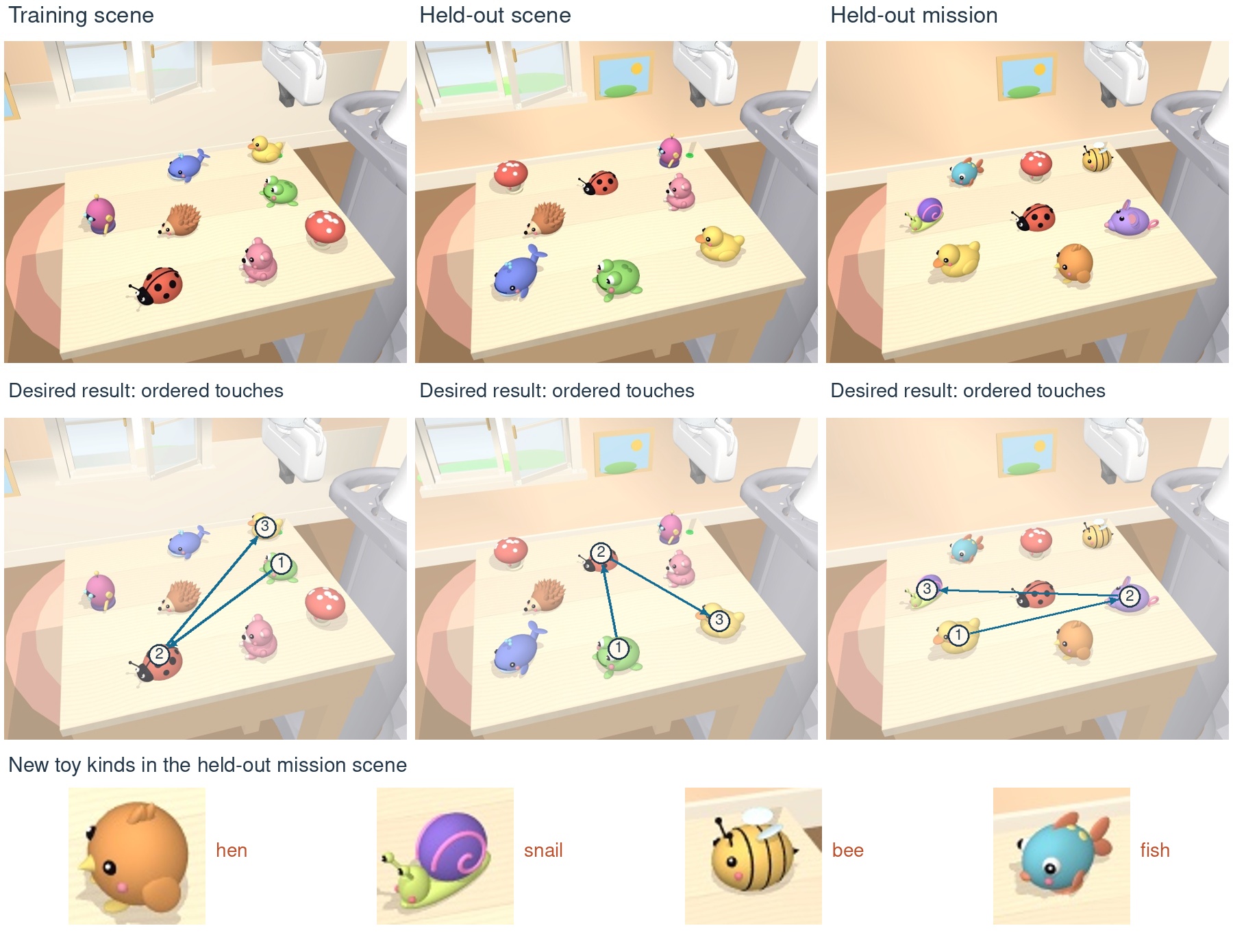}
\captionof{figure}{Initial states (top), required touch sequences (middle), and close-ups of toy kinds absent from training (bottom).}\label{fig:splits-touch-object}\end{center}

\clearpage
\subsection{Touch in Order Spatial}\label{app:touch-spatial}
\subsubsection{Task and Instructions}
The robot presses three to five positions in order among eight to fifteen identical toys. Targets are identified by position, and pressed toys remain lit. Ordinary language identifies targets by their positions relative to other toys; technical language gives their table coordinates in the required press order.

\noindent\textbf{Success condition.}
The robot must press exactly the requested positions in order, without pressing any additional toy.

\begin{center}\begin{minipage}{\linewidth}\includegraphics[width=\linewidth]{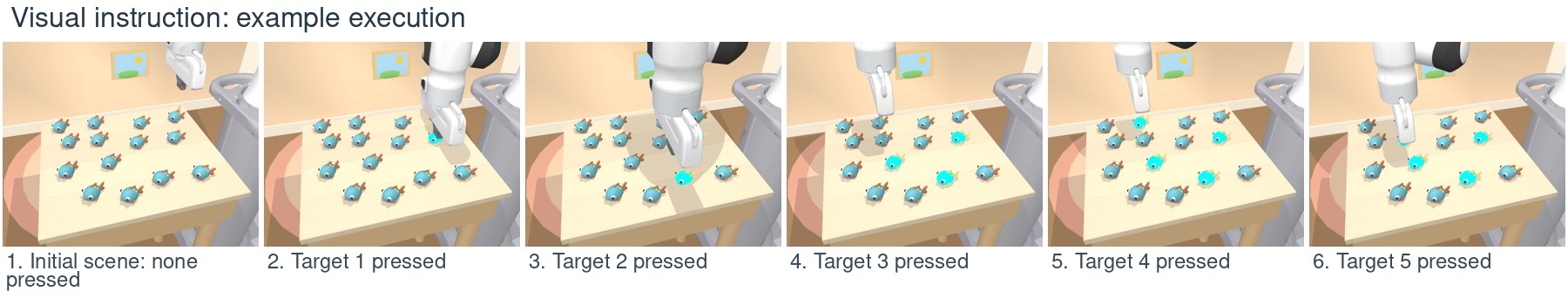}
\TaskGuideLanguageBox{%
  \TaskGuidePrompt{Ordinary-language instruction.}{
    All the toys look the same. From the robot\textquotesingle{}s side, press the one just to the right of the toy in the front-left corner, then the toy diagonally behind it on the left, then the one behind it to the right, then the one just in front of the toy in the back-right corner, then the next one to its left, in that order. Do not touch any other toy.
  }\par\vspace{3pt}
  \TaskGuidePrompt{Technical-language instruction.}{
    Press the toys at these table (x, y) positions in metres, in this order: (-0.136, -0.016), then (-0.044, 0.120), then (0.060, 0.040), then (0.075, -0.145), then (0.079, -0.056). Do not touch any other toy. The origin is the table centre; +x points away from the robot and +y to the robot\textquotesingle{}s left.
  }%
}
\captionof{figure}{Both sentences and the video specify the same press order. The technical coordinates locate the toys in the test environment.}\label{fig:guide-touch-spatial}\end{minipage}\end{center}

\subsubsection{Environment Transfer}
Toy appearance changes while the arrangement is preserved up to 4 mm of per-toy jitter. Correspondence therefore follows position: a fish in the instruction can match a snail in the test environment.

\begin{center}\includegraphics[width=0.78\textwidth]{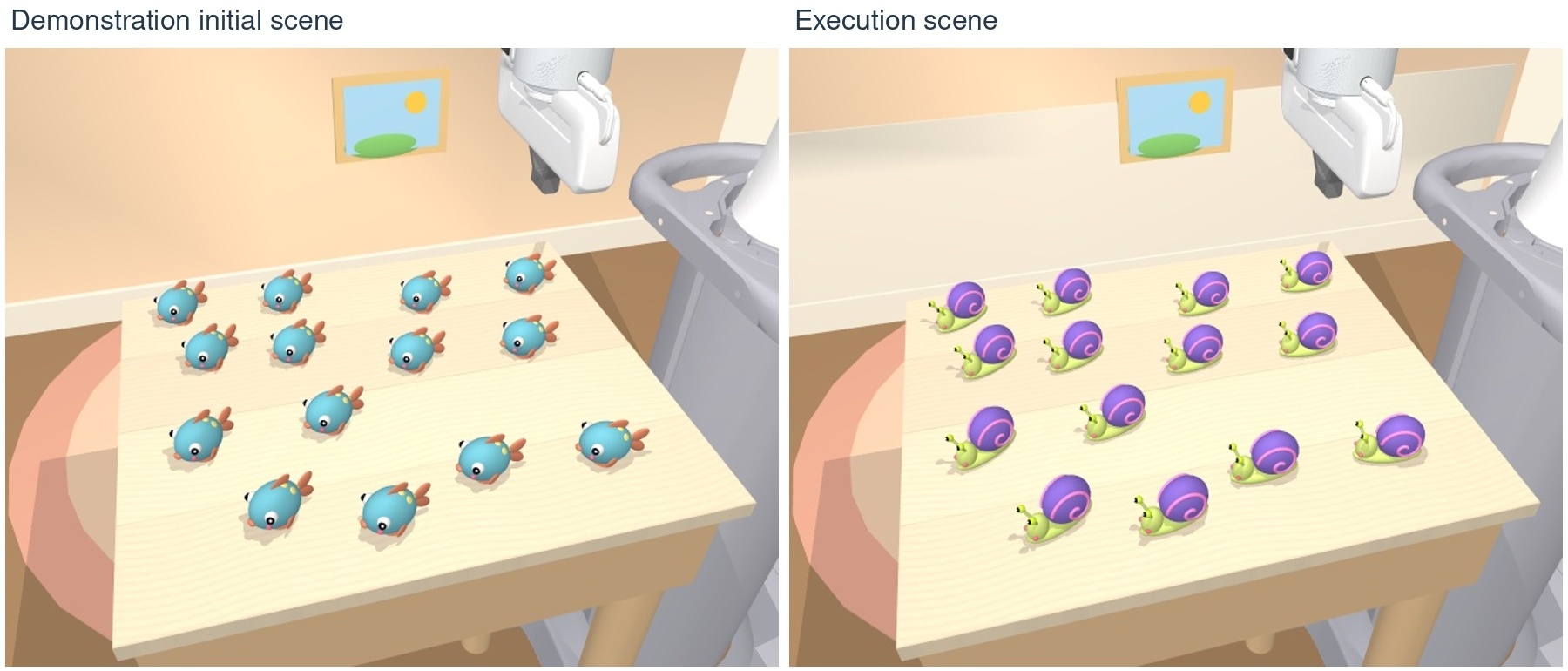}
\captionof{figure}{Initial state of the instruction environment (left) and test environment (right).}\label{fig:transfer-touch-spatial}\end{center}

\clearpage
\subsubsection{Generalization}
Held-out environments preserve the ordered target positions while changing distractors. For mission holdouts, the table is divided into nine regions, and eight of the 72 directed transitions between distinct regions are reserved. Training and held-out-environment orders contain none. A held-out mission contains at least one, such as Z7-to-Z4 in the example. The reverse transition, Z4-to-Z7, is a separate pair.

\begin{center}\includegraphics[width=\textwidth]{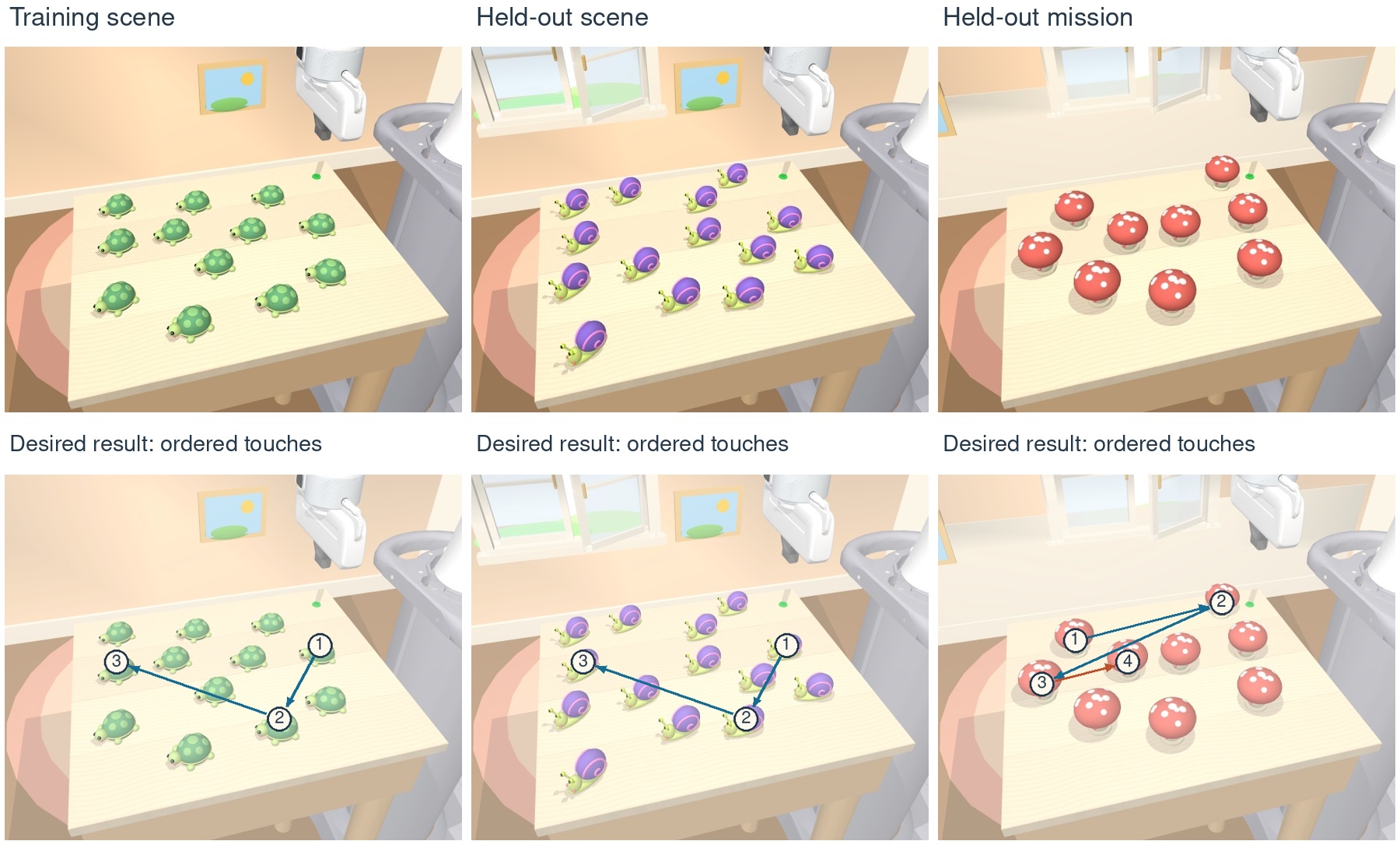}
\captionof{figure}{Initial states (top) and required spatial sequences (bottom). Orange arrows mark reserved region transitions.}\label{fig:splits-touch-spatial}\end{center}

\begin{center}\includegraphics[width=\textwidth]{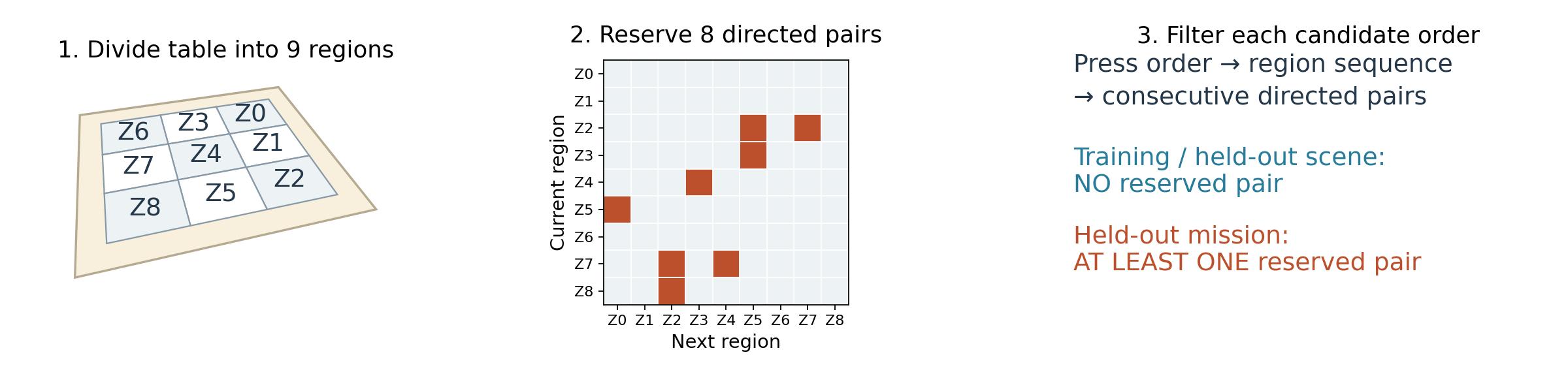}
\captionof{figure}{Eight directed region transitions are reserved for held-out missions and excluded from training orders.}\label{fig:touch-spatial-sampling}\end{center}

\clearpage
\subsection{Organize Placement}\label{app:organize}
\subsubsection{Task and Instructions}
The robot places four everyday objects into their demonstrated receptacles and releases them. Placement order is unrestricted.

\noindent\textbf{Success condition.}
Every object must lie wholly within its assigned receptacle, supported, released and at rest. The final assignments matter, not the order of placement.

\begin{center}\begin{minipage}{\linewidth}\includegraphics[width=\linewidth]{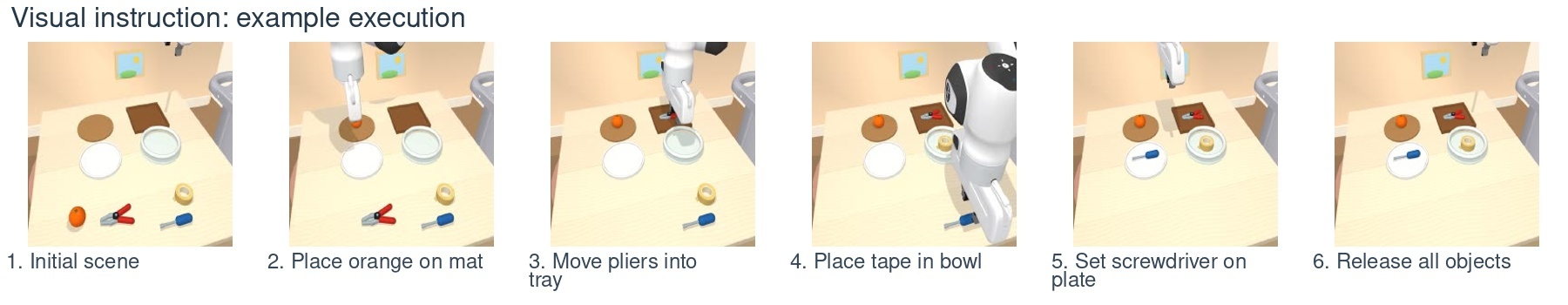}
\TaskGuideLanguageBox{%
  \TaskGuidePrompt{Ordinary-language instruction.}{
    Put the orange on the cork mat, put the pliers in the wooden tray, put the screwdriver on the white plate, put the tape in the shallow bowl.
  }%
}
\captionof{figure}{The video illustrates one placement order for the four object--receptacle assignments.}\label{fig:guide-organize-copy}\end{minipage}\end{center}

\subsubsection{Environment Transfer}
Objects and receptacles are rearranged. Their identities determine the assignment: an object shown in a bowl must still go into that bowl after it moves.

\begin{center}\includegraphics[width=0.92\textwidth]{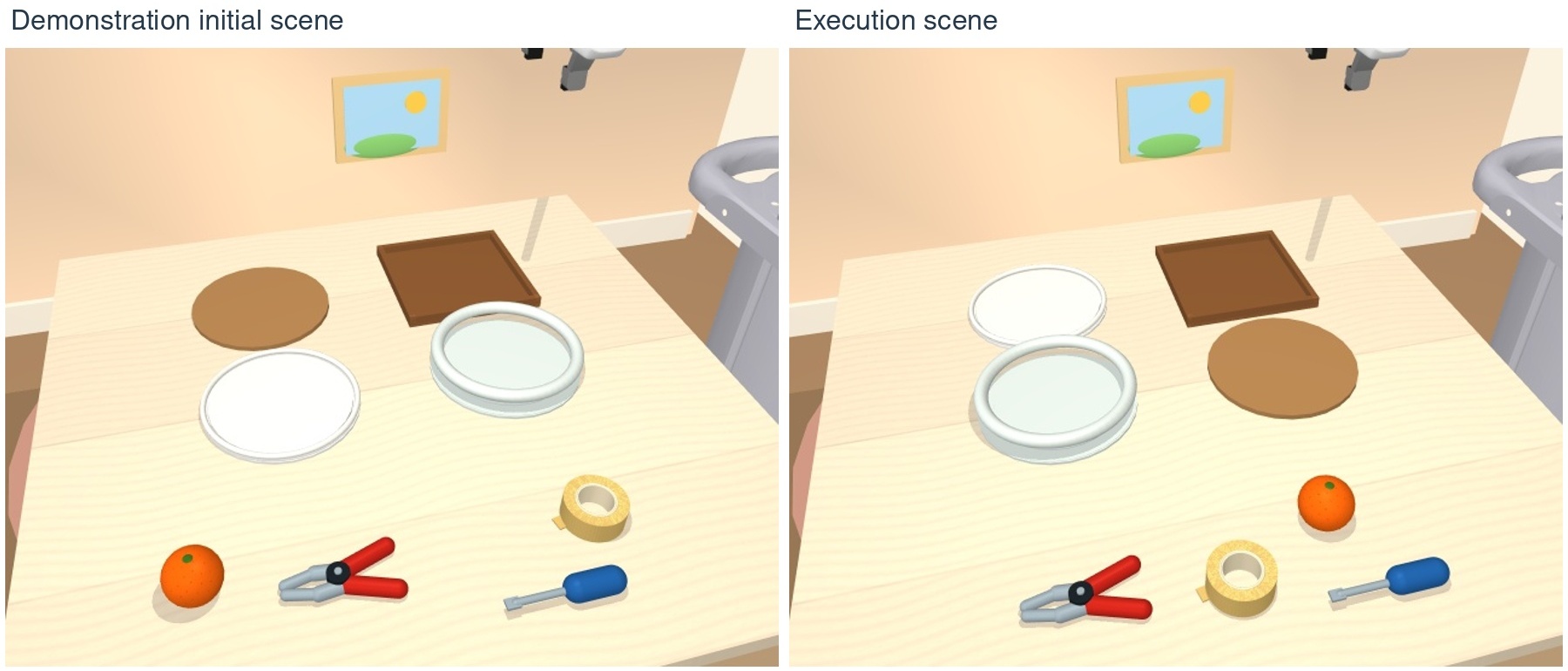}
\captionof{figure}{Initial state of the instruction environment (left) and test environment (right).}\label{fig:transfer-organize-copy}\end{center}

\clearpage
\subsubsection{Generalization}
Held-out environments preserve the four assignments. Held-out missions use reserved object kinds (pear, banana, hammer, strawberry and grapes) or receptacles (fabric placemat and cutting board); the published mission pool always includes a new receptacle. The example assigns a banana to a fabric placemat and a teapot to a cutting board.

\begin{center}\includegraphics[width=\textwidth]{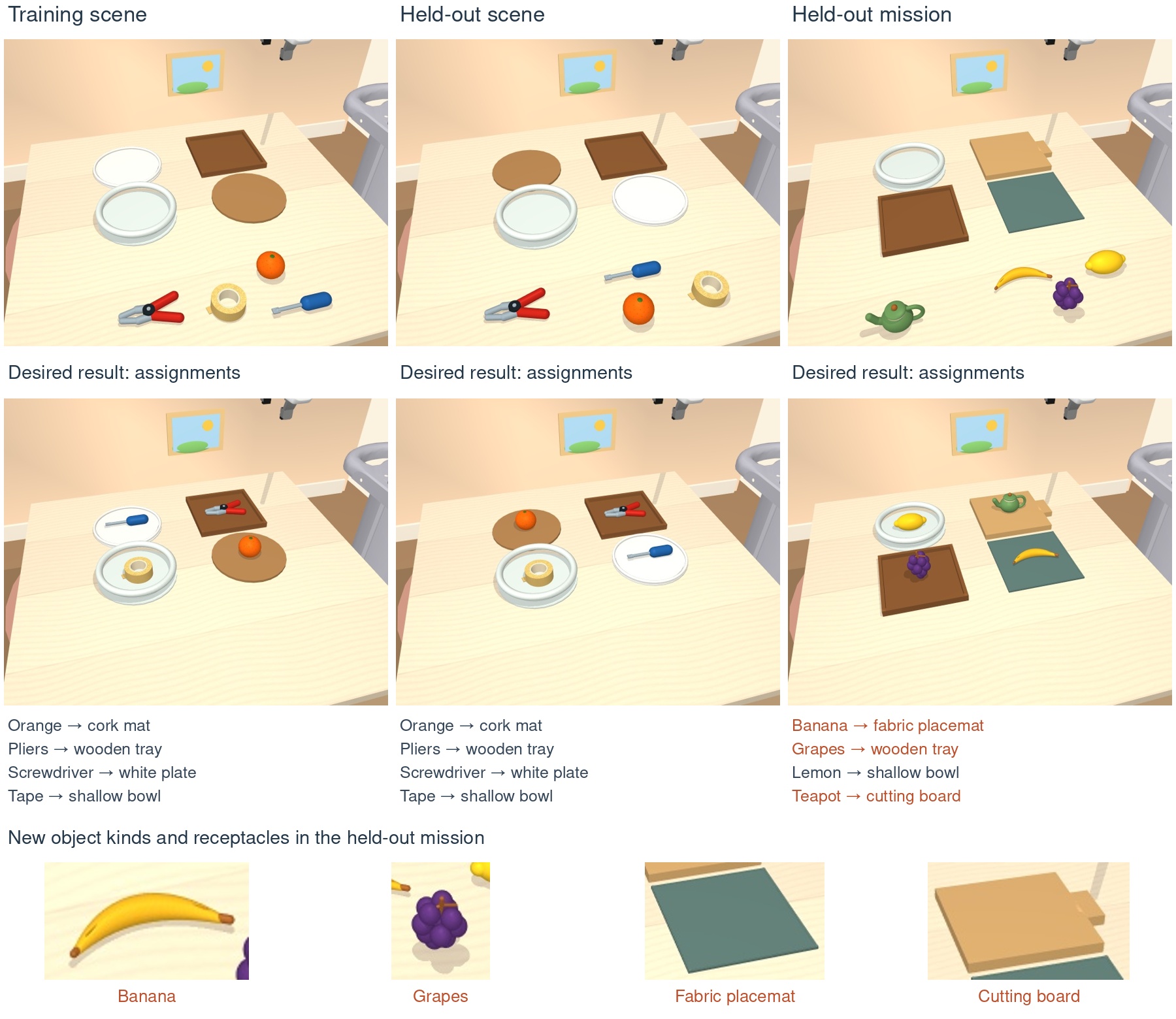}
\captionof{figure}{Initial states (top), desired arrangements (middle), and new objects and receptacles (bottom). Orange labels mark held-out elements.}\label{fig:splits-organize-copy}\end{center}

\clearpage
\subsection{Organize Desk Zones}\label{app:organize-desk}
\subsubsection{Task and Instructions}
Four objects must be placed behind, in front of, left of or right of an open book, with at most two objects per region. Left and right are defined from the reader's viewpoint.

\noindent\textbf{Success condition.}
All four objects must lie wholly inside their assigned book-relative regions, without overlapping the book or one another, and be released and at rest. Placement order is unrestricted.

\begin{center}\begin{minipage}{\linewidth}\includegraphics[width=\linewidth]{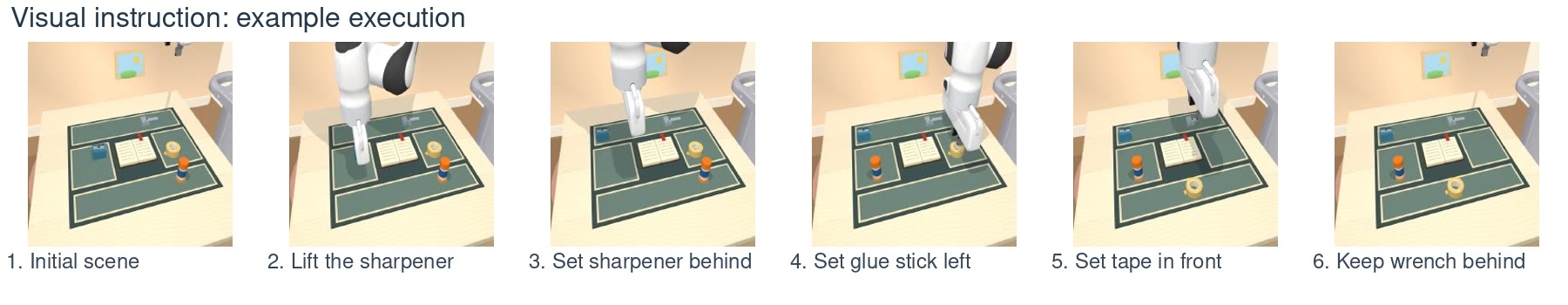}
\TaskGuideLanguageBox{%
  \TaskGuidePrompt{Ordinary-language instruction.}{
    Put the glue stick in the zone left of the book, put the sharpener in the zone behind the book, put the tape in the zone in front of the book, put the wrench in the zone behind the book.
  }%
}
\captionof{figure}{The wrench already lies behind the book; the other three objects are moved to their assigned regions.}\label{fig:guide-organize-desk}\end{minipage}\end{center}

\subsubsection{Environment Transfer}
The book, mat and initial object positions can move between environments. The requested book-relative assignments remain fixed.

\begin{center}\includegraphics[width=0.92\textwidth]{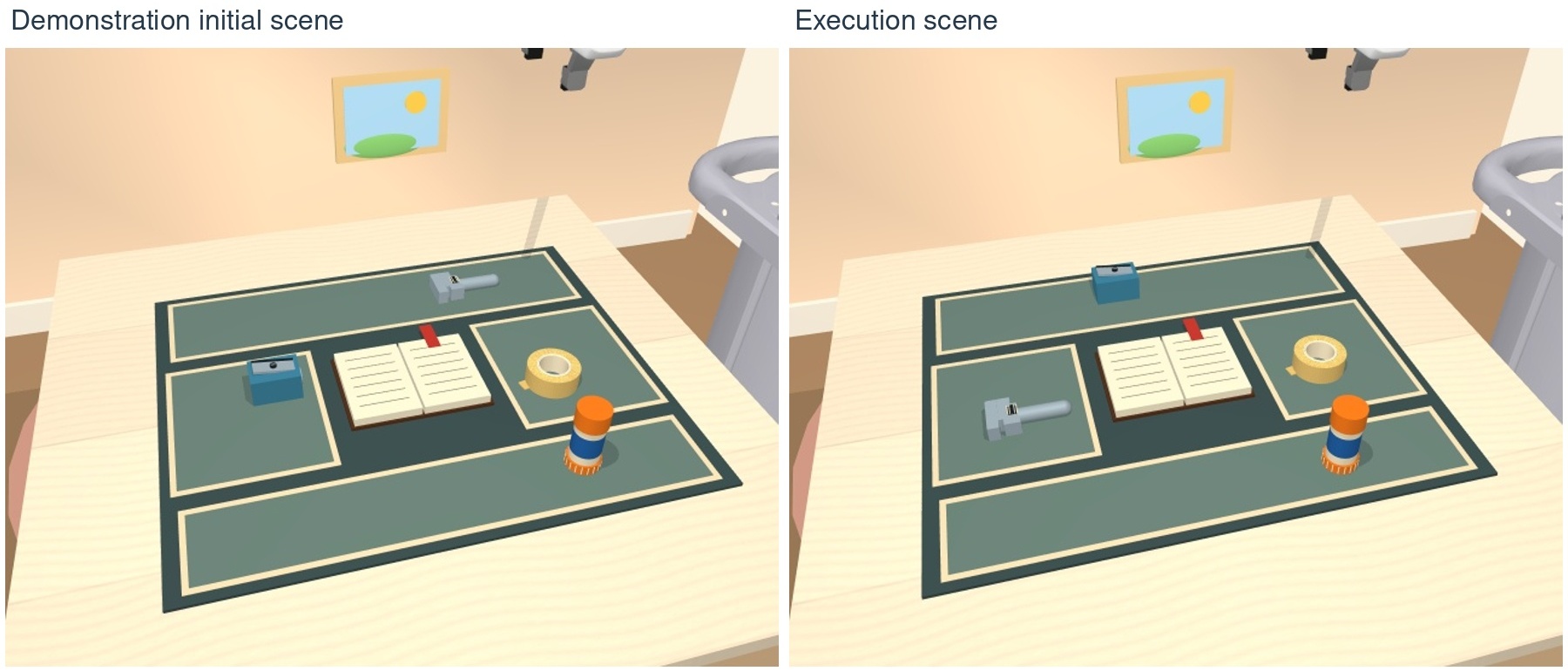}
\captionof{figure}{Initial state of the instruction environment (left) and test environment (right).}\label{fig:transfer-organize-desk}\end{center}

\clearpage
\subsubsection{Generalization}
Held-out environments change the layout while preserving the assignments. Held-out missions contain one of five reserved object--region pairs: marker behind, glue stick behind, tape left, sharpener right or paintbrush in front. The example places the glue stick behind the book: both the object and region are familiar, but their pairing is new.

\begin{center}\includegraphics[width=\textwidth]{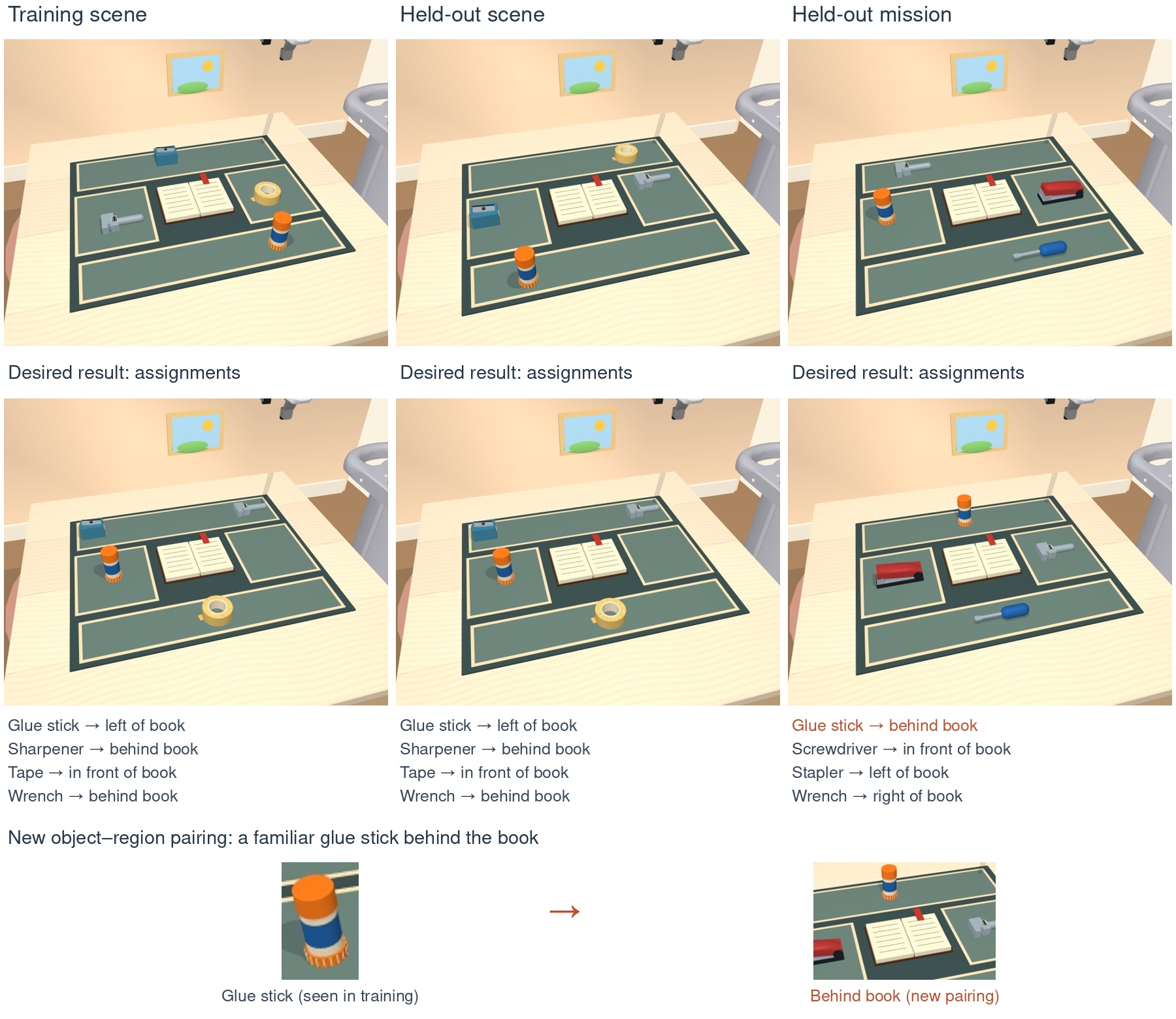}
\captionof{figure}{Initial states (top), desired arrangements (middle), and the reserved glue-stick--behind pairing (bottom, orange).}\label{fig:splits-organize-desk}\end{center}

\clearpage
\subsection{Train Cargo}\label{app:cargo}
\subsubsection{Task and Instructions}
The robot stacks wooden crates on designated train cars in a specified bottom-to-top color order, leaving unused crates in place. Only crate tops carry color labels, so each added crate hides the label below.

\noindent\textbf{Success condition.}
Each named crate must be supported on the correct car at the correct stack level, with the requested bottom-to-top color order and lower labels covered. All crates must be released and settled; unused crates must remain at their starting positions.

\begin{center}\begin{minipage}{\linewidth}\includegraphics[width=\linewidth]{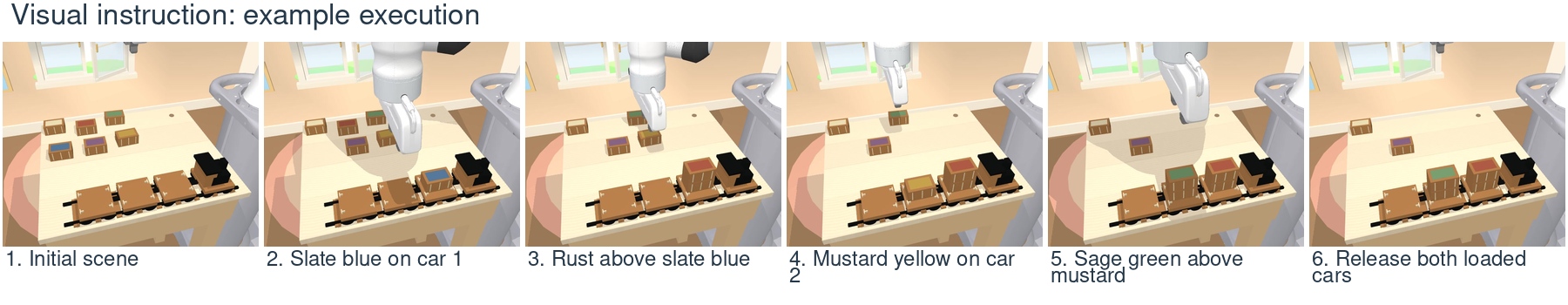}
\TaskGuideLanguageBox{%
  \TaskGuidePrompt{Ordinary-language instruction.}{
    On the first car behind the locomotive, put the crate with the slate blue label, then the crate with the rust label from bottom to top; on the second car behind the locomotive, put the crate with the mustard yellow label, then the crate with the sage green label from bottom to top; leave the other crates where they started.
  }%
}
\captionof{figure}{The video and sentence specify the held-out loading mission shown here and below: the same train cars, crate colors and bottom-to-top stack orders.}\label{fig:guide-cargo}\end{minipage}\end{center}

\subsubsection{Environment Transfer}
Cars are identified by their order behind the locomotive. The train and loose crates move, but the requested car assignments and stack orders remain the same.

\begin{center}\includegraphics[width=0.92\textwidth]{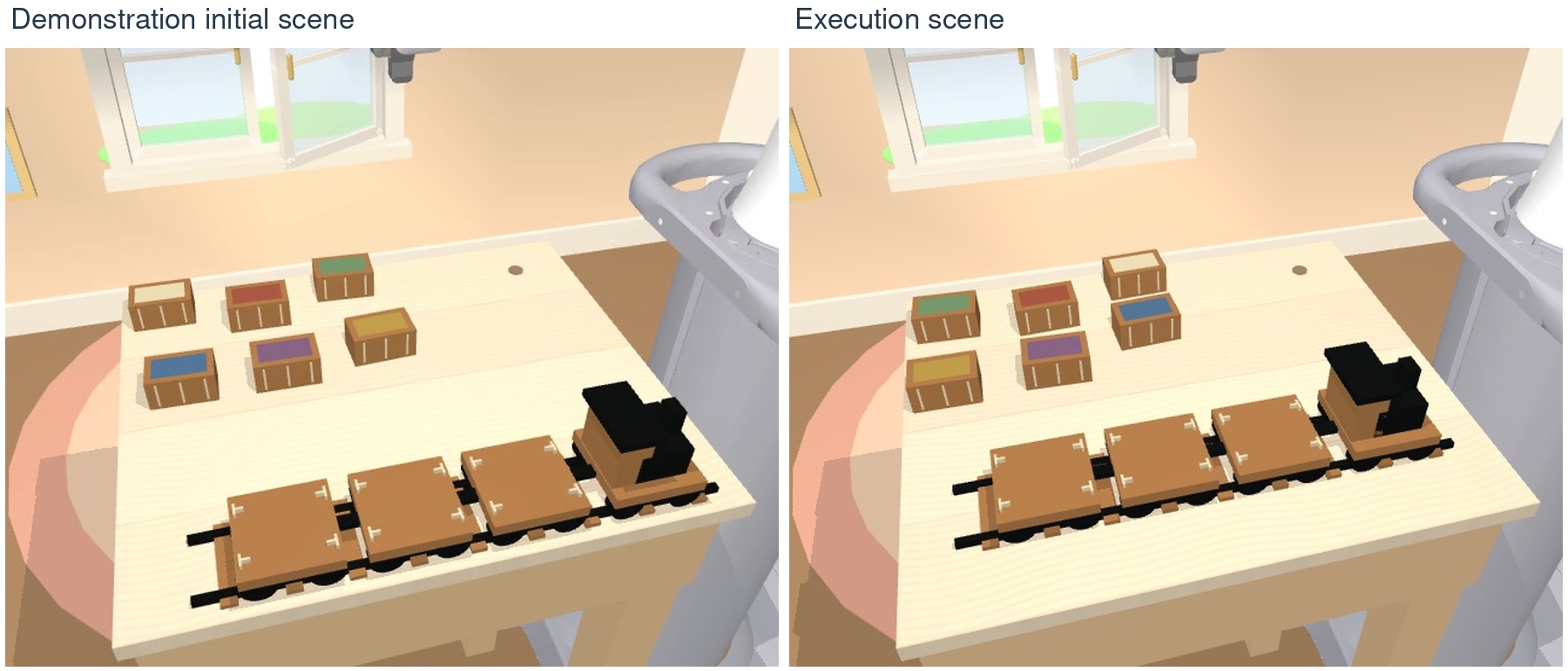}
\captionof{figure}{Instruction environment (left) and test environment (right). Cars are counted from the locomotive.}\label{fig:transfer-cargo}\end{center}

\clearpage
\subsubsection{Generalization}
Held-out environments change train and supply positions. Held-out missions contain a reserved directed pair of stacked colors. In the example, sage green directly above mustard yellow is reserved; rust above slate blue is not. The five reserved pairs shown below are excluded from both final and temporary training stacks.

\begin{center}\includegraphics[width=\textwidth]{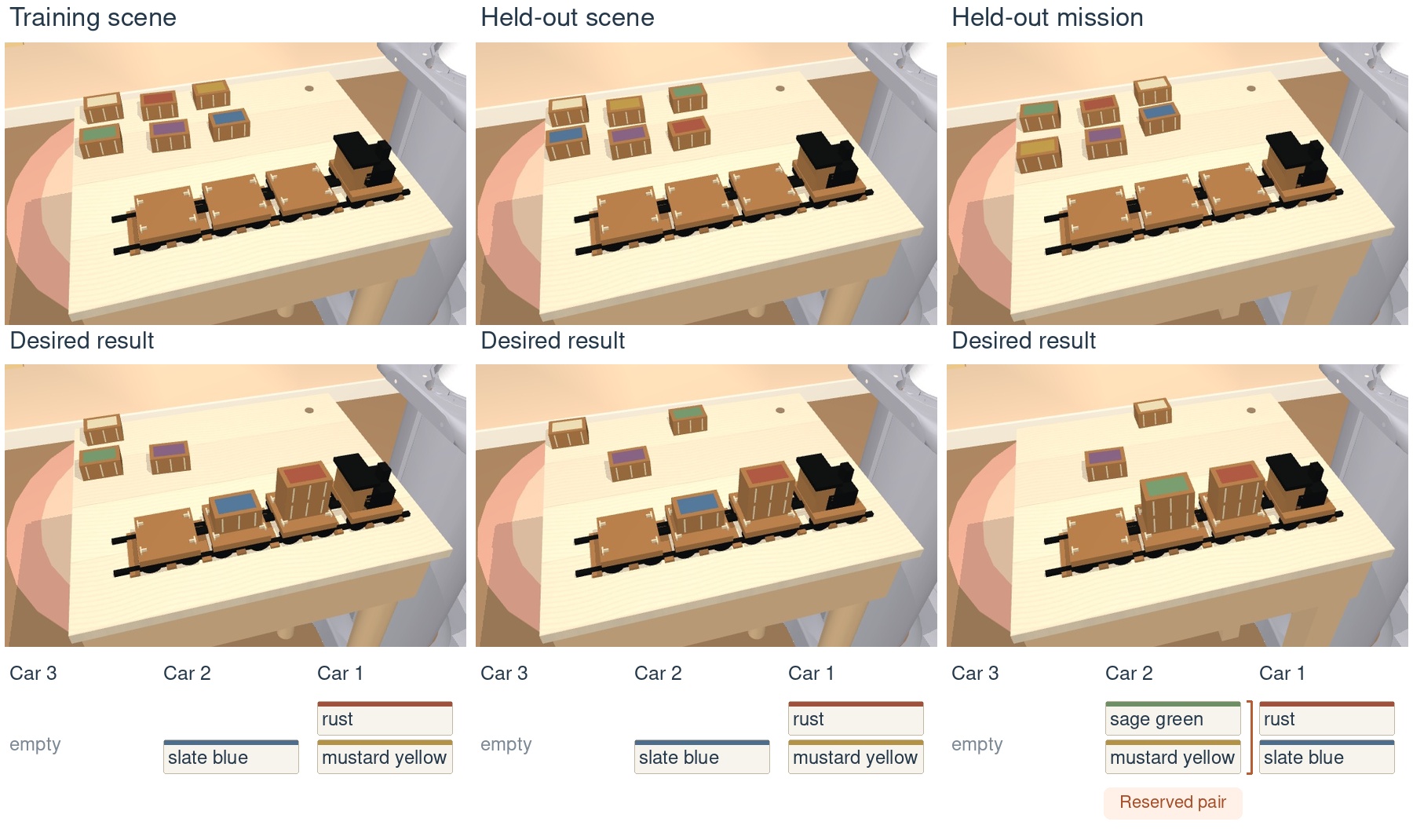}
\captionof{figure}{Initial states and desired stacks. Diagrams expose hidden labels; cars run 3, 2, 1 toward the locomotive. Orange marks the reserved pair.}\label{fig:splits-cargo}\end{center}

\begin{center}\includegraphics[width=\textwidth]{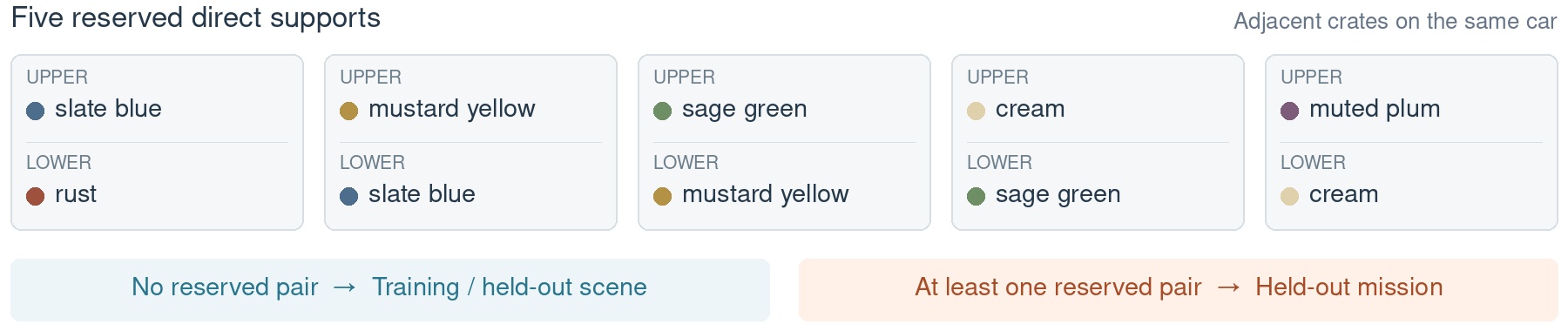}
\captionof{figure}{Held-out mission allocation. Compare adjacent crates on each car with these directed supports; reversing a pair does not match.}\label{fig:cargo-sampling}\end{center}

\clearpage
\subsection{Block Build Bridge}\label{app:blocks}
\subsubsection{Task and Instructions}
The robot builds a bridge with a specified number of openings, a common pier height and an ordered sequence of beam colors. Each beam must be supported at both ends.

\noindent\textbf{Success condition.}
The finished bridge must have the requested openings, pier height and beam-color order. Beams must be supported at both ends and all pieces released and settled; unused pieces must remain upright and separate outside the build area.

\begin{center}\begin{minipage}{\linewidth}\includegraphics[width=\linewidth]{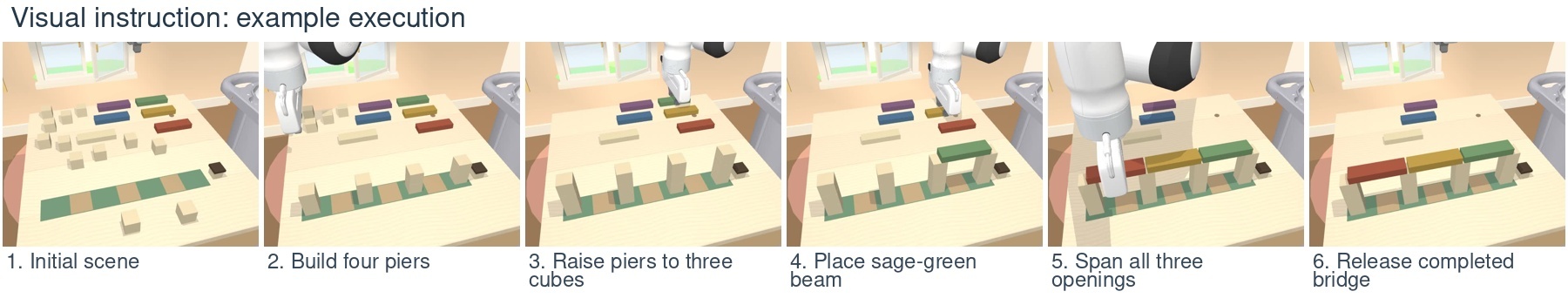}
\TaskGuideLanguageBox{%
  \TaskGuidePrompt{Ordinary-language instruction.}{
    Starting at the little house, build a bridge with 3 openings, 3 cubes in every pier, and the sage green, mustard yellow, rust beams in that order.
  }%
}
\captionof{figure}{Building three openings with three-cube piers and sage-green, mustard-yellow and rust beams, read away from the house.}\label{fig:guide-bridge}\end{minipage}\end{center}

\subsubsection{Environment Transfer}
The house marks the end from which beam colors are read. The construction area and loose pieces move, while this reading direction and the requested structure stay fixed.

\begin{center}\includegraphics[width=0.92\textwidth]{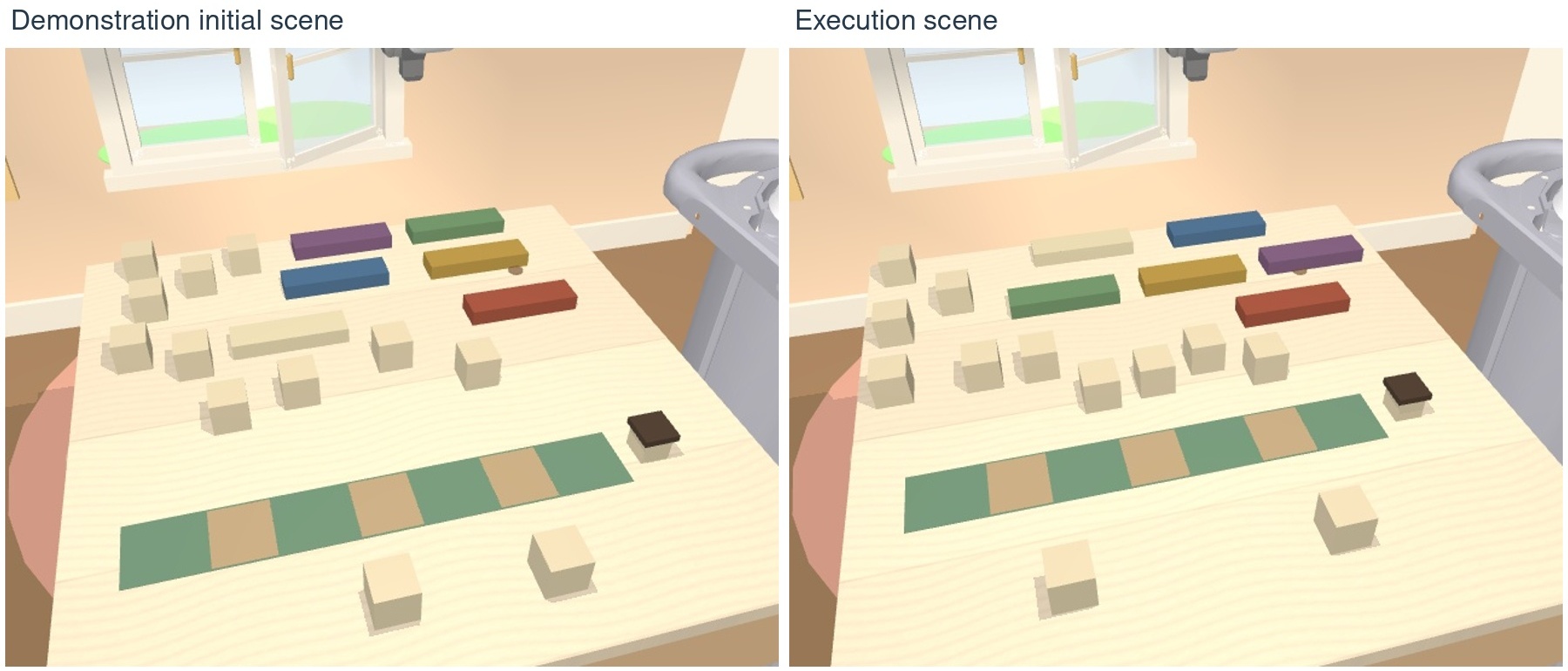}
\captionof{figure}{Instruction environment (left) and test environment (right). The house fixes the reading direction as the supply and construction area move.}\label{fig:transfer-bridge}\end{center}

\clearpage
\subsubsection{Generalization}
Held-out environments preserve the bridge design. Held-out missions contain one of five reserved directed pairs of adjacent beam colors. The example changes slate blue followed by rust to rust followed by slate blue; the reversed pair makes it held out. The rule applies to beams in a supported bridge, not to loose pieces in the supply.

\begin{center}\includegraphics[width=\textwidth]{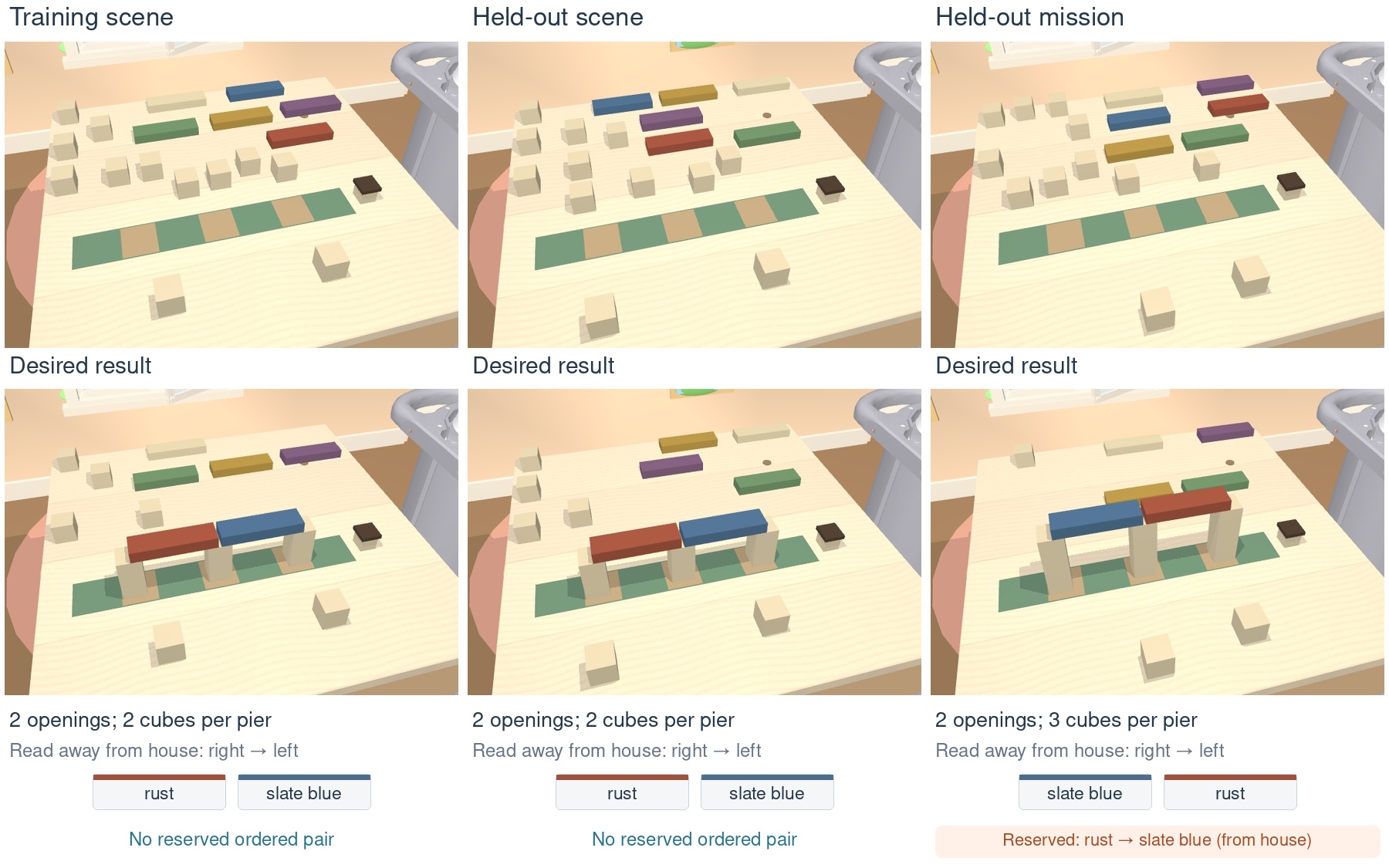}
\captionof{figure}{Initial states and desired bridges. Color chips follow the image layout; the house determines reading direction. Orange marks the reserved pair.}\label{fig:splits-bridge}\end{center}

\begin{center}\includegraphics[width=\textwidth]{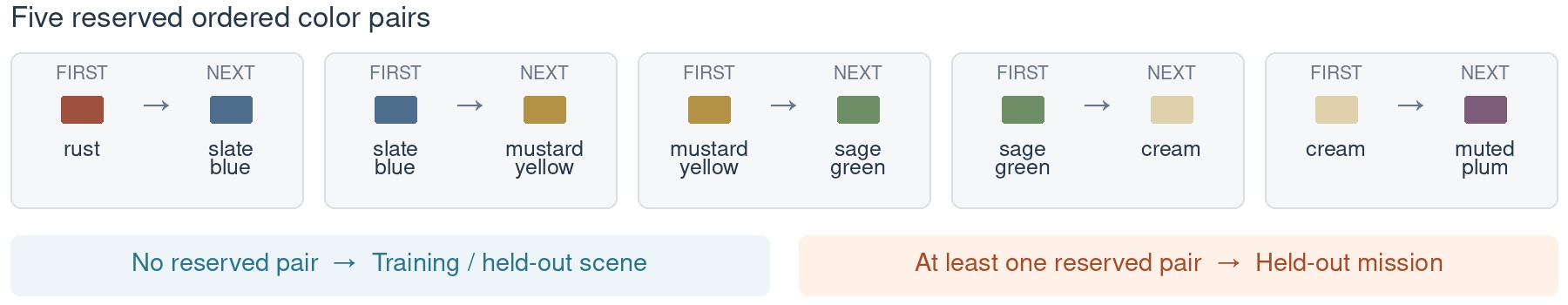}
\captionof{figure}{Reserved adjacent beam pairs, read away from the house. In this view the house is on the right.}\label{fig:bridge-sampling}\end{center}

\clearpage
\subsection{Block Build Castle}\label{app:castle}
\subsubsection{Task and Instructions}
Two gate towers support a lintel, with a separate watchtower beside them. The mission specifies both tower heights and three battlement colors; the entrance must remain open.

\noindent\textbf{Success condition.}
The gate towers and watchtower must have the requested heights and battlement colors in the outside-view order. The lintel must be supported and the entrance open, with all pieces released and settled; unused pieces must remain upright and separate outside the build area.

\begin{center}\begin{minipage}{\linewidth}\includegraphics[width=\linewidth]{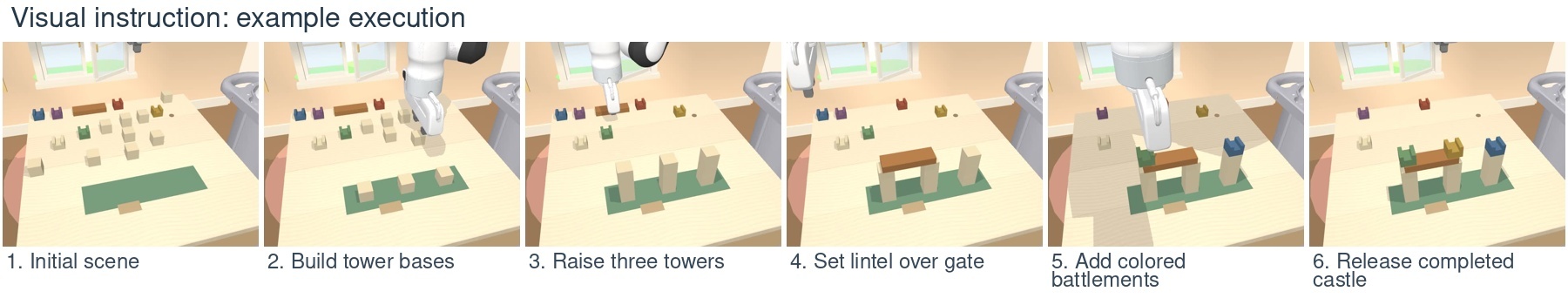}
\TaskGuideLanguageBox{%
  \TaskGuidePrompt{Ordinary-language instruction.}{
    Build a gatehouse 3 layers high and a separate watchtower 3 layers high, with sage green, mustard yellow, slate blue battlements from left to right as seen from outside the gate.
  }%
}
\captionof{figure}{Building three-layer gate towers and a three-layer watchtower, with sage-green, mustard-yellow and slate-blue battlements viewed from outside.}\label{fig:guide-castle}\end{minipage}\end{center}

\subsubsection{Environment Transfer}
The approach path marks the outside view and fixes the left-to-right battlement order. The building site and loose pieces move between environments.

\begin{center}\includegraphics[width=0.92\textwidth]{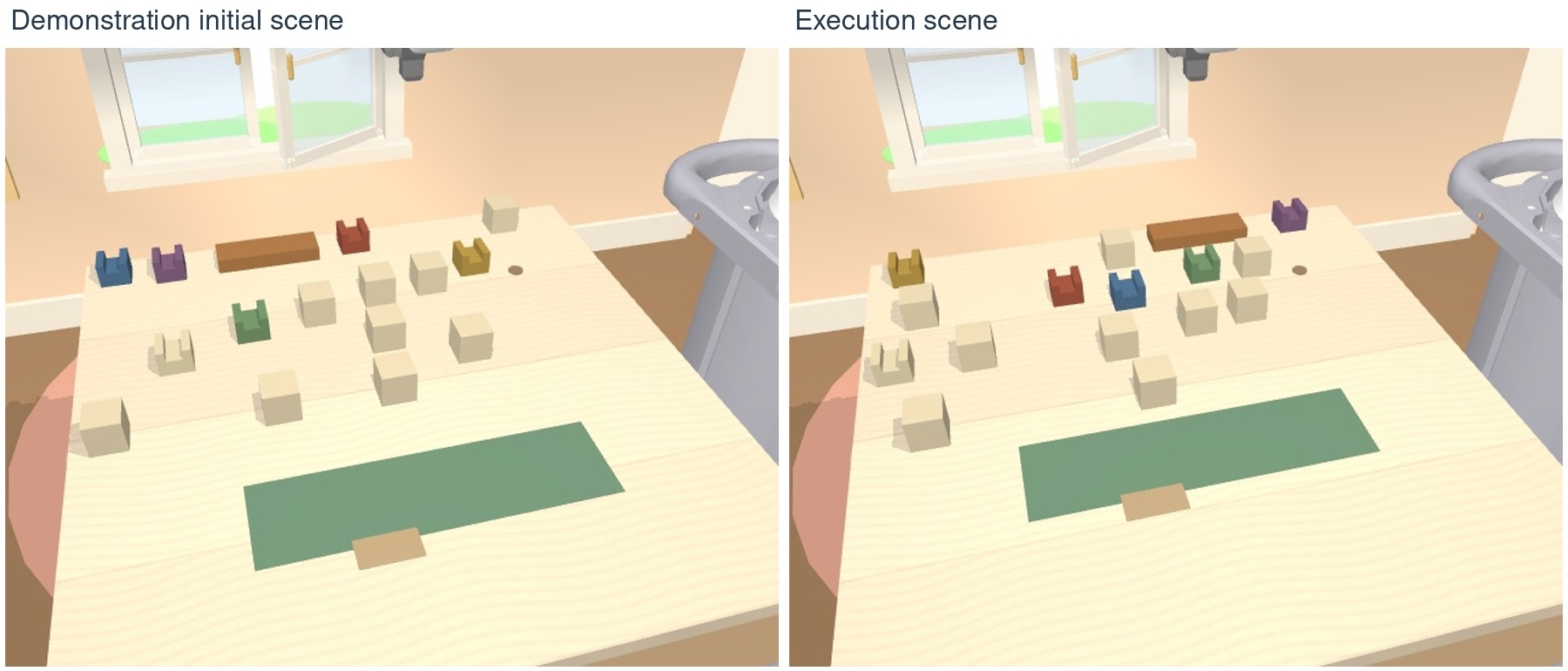}
\captionof{figure}{Instruction environment (left) and test environment (right). The approach path fixes the outside view.}\label{fig:transfer-castle}\end{center}

\clearpage
\subsubsection{Generalization}
Held-out environments preserve the heights and colors. Held-out missions contain a reserved left-to-middle battlement color pair. In the example, changing the middle battlement from mustard yellow to slate blue creates the reserved rust-to-slate-blue pair. The five pairs below apply only to the gatehouse's left and middle battlements, not the watchtower.

\begin{center}\includegraphics[width=\textwidth]{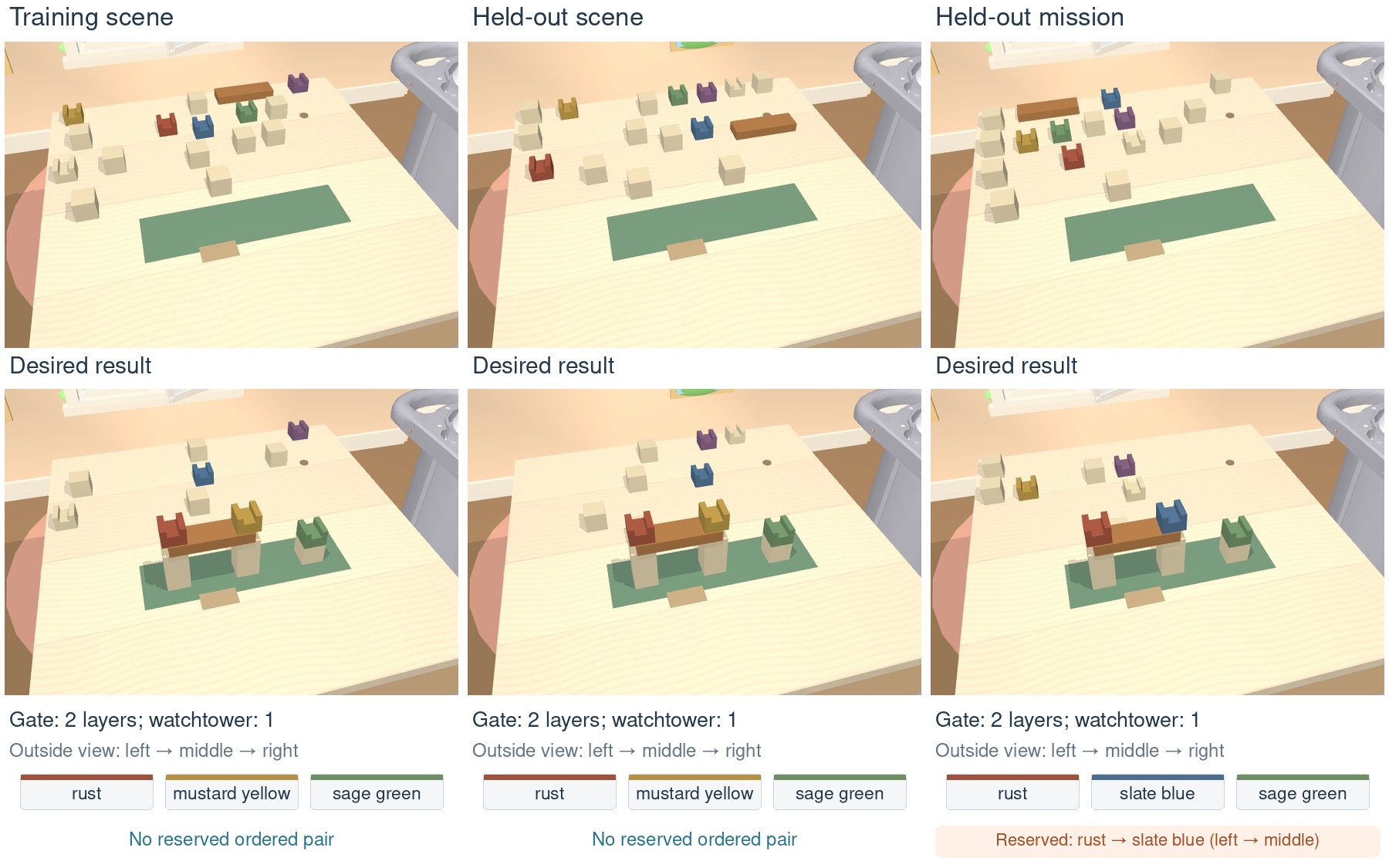}
\captionof{figure}{Initial states and desired castles. Color chips follow the outside-view battlement order; orange marks the reserved pair.}\label{fig:splits-castle}\end{center}

\begin{center}\includegraphics[width=\textwidth]{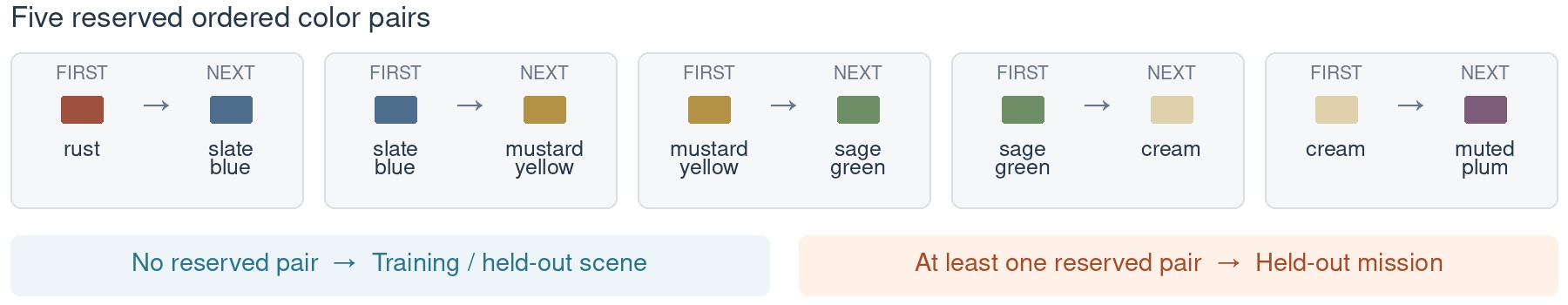}
\captionof{figure}{Reserved left-to-middle gatehouse battlement pairs, read from outside. The watchtower color is not part of this holdout rule.}\label{fig:castle-sampling}\end{center}

\clearpage
\subsection{Jump Start}\label{app:jump-hard}
\subsubsection{Task and Instructions}
The robot connects jumper leads between a flat car and a donor. A third car is present but must remain unused. The instruction identifies the flat car and donor; the connection order is fixed.

\noindent\textbf{Success condition.}
The contacts must occur in order: flat positive, donor positive, donor negative, then flat negative. All four clamps must remain seated, released and settled, with no wrong-terminal contact, disconnection or short circuit; the third car must remain unused.

\begin{center}\begin{minipage}{\linewidth}\includegraphics[width=\linewidth]{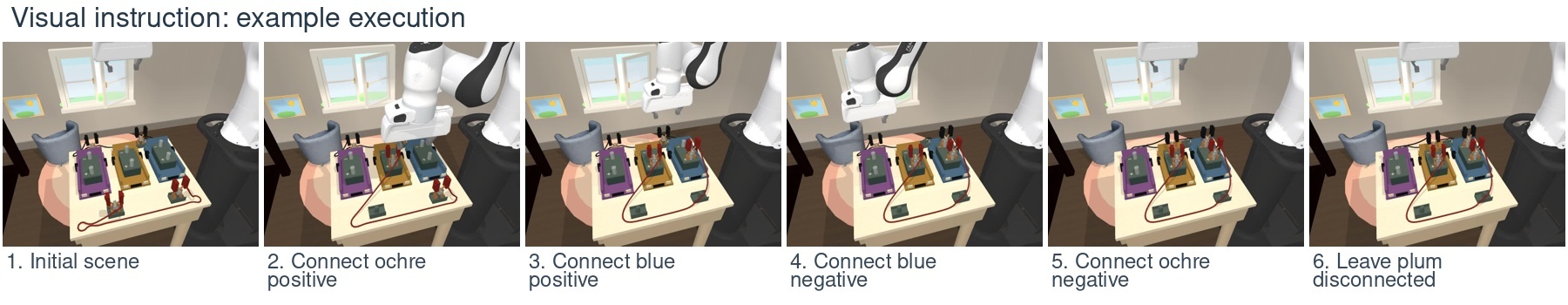}
\TaskGuideLanguageBox{%
  \TaskGuidePrompt{Ordinary-language instruction.}{
    Jump-start the ochre car using the blue car as donor.
  }%
}
\captionof{figure}{Connect flat positive, donor positive, donor negative, then flat negative. Here ochre is flat, blue is donor and plum is unused.}\label{fig:guide-jump-hard}\end{minipage}\end{center}

\subsubsection{Environment Transfer}
Car colors identify the flat and donor roles as parking positions and clamp poses change. The robot must find the corresponding terminals and preserve their contact order.

\begin{center}\includegraphics[width=0.92\textwidth]{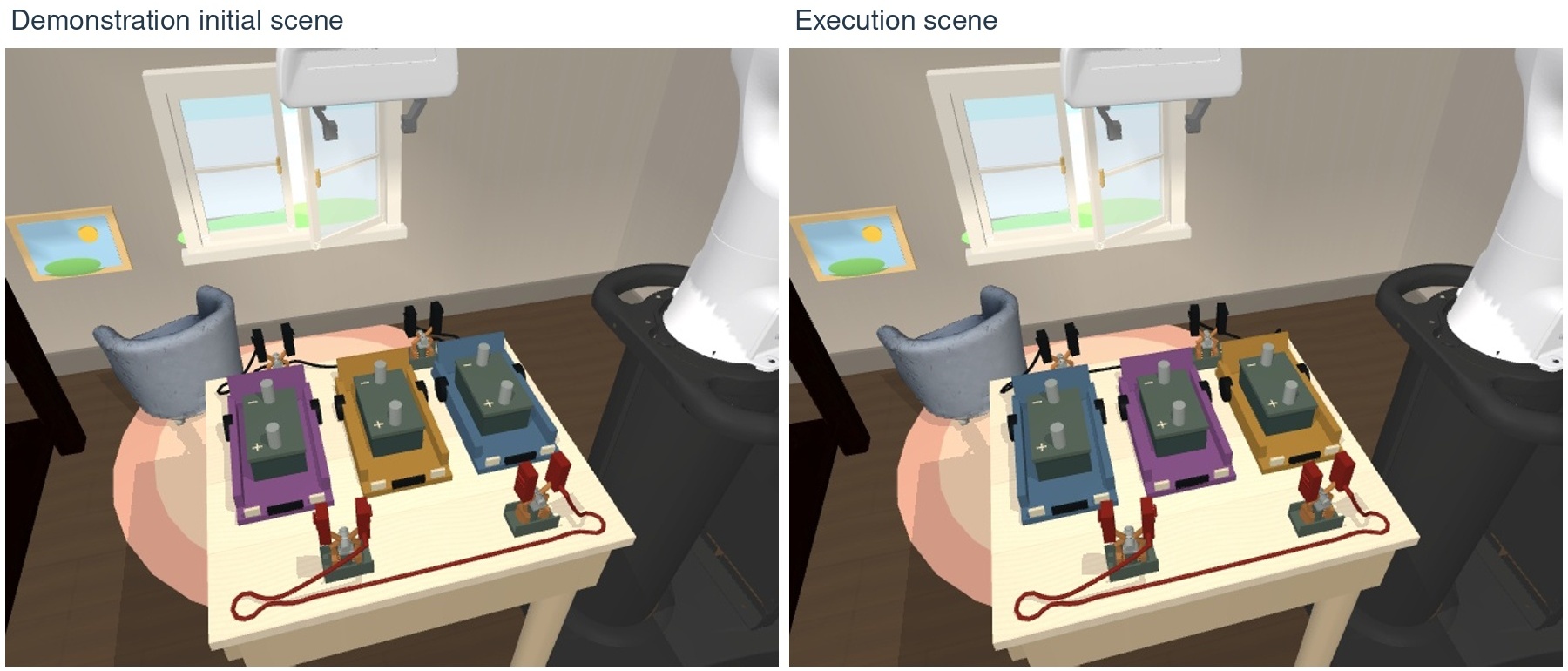}
\captionof{figure}{Instruction environment (left) and test environment (right). Car roles stay fixed as their positions change.}\label{fig:transfer-jump-hard}\end{center}

\clearpage
\subsubsection{Generalization}
Held-out environments preserve the car roles while changing their poses. Mission holdouts reserve the three unordered color pairs among blue, rust and sage, regardless of which car is flat or donor. Training palettes contain none of these pairs. The held-out example uses rust as donor for blue, with sage unused.

\begin{center}\includegraphics[width=\textwidth]{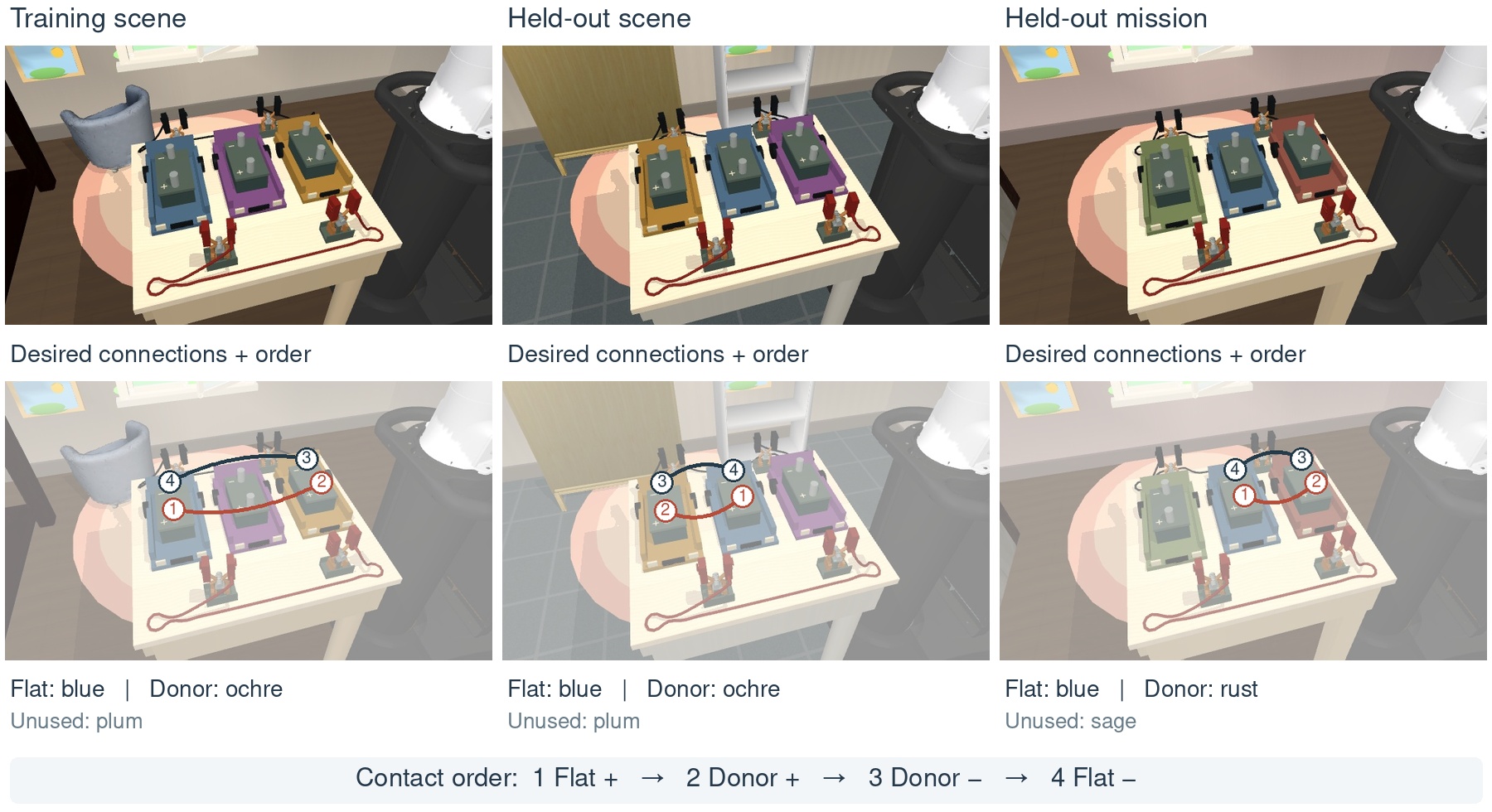}
\captionof{figure}{Initial states (top) and connection schematics (bottom). Red links join positive terminals; dark links join negative terminals. Numbers show contact order, not cable routing.}\label{fig:splits-jump-hard}\end{center}

\begin{center}\includegraphics[width=\textwidth]{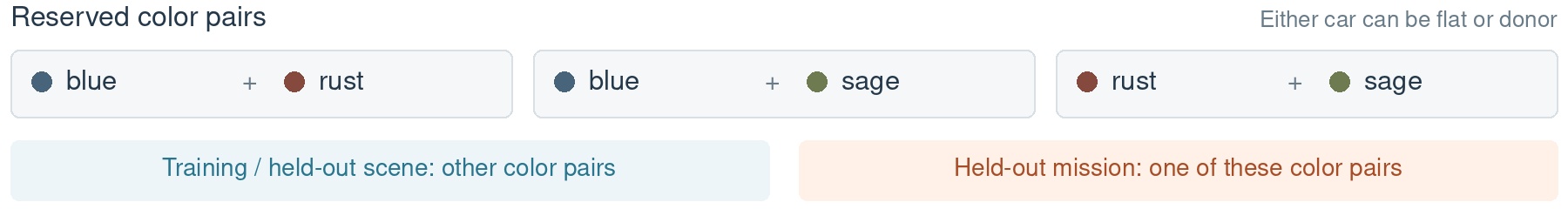}
\captionof{figure}{Held-out mission membership depends on the participating color pair, irrespective of which car is flat or donor.}\label{fig:jump-hard-allocation}\end{center}

\clearpage
\subsection{Wandwork Circling}\label{app:wand}
\subsubsection{Task and Instructions}
The robot moves a wand around three or four rune stones in order. Each step specifies a stone, a turn direction, and one or two full turns counted within the stone's local disk. Technical language locates the stones by board coordinates and makes the turn-counting, clearance and return requirements explicit.

\noindent\textbf{Success condition.}
The wand must complete exactly the requested turn counts and directions around the named stones in order, without touching stones or circling an unnamed stone, then return to its holder and be released. The connecting path need not copy the demonstration.

\begin{center}\begin{minipage}{\linewidth}\includegraphics[width=\linewidth]{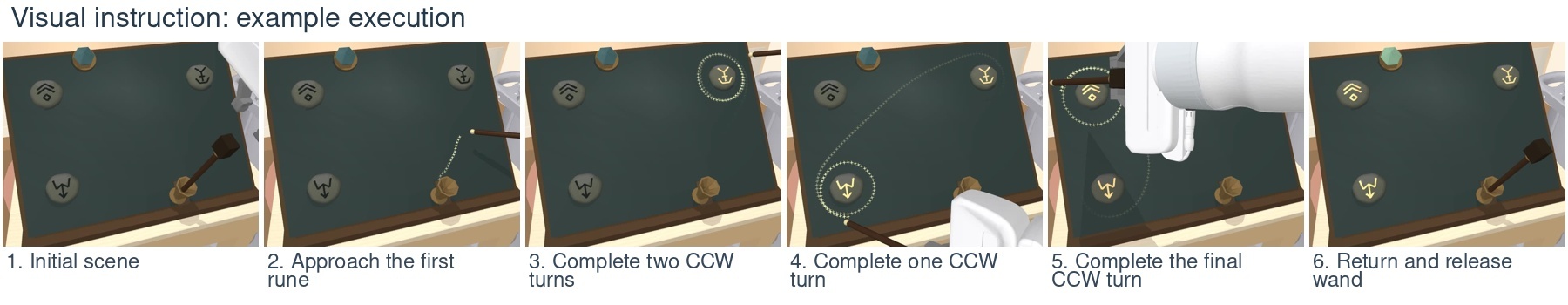}
\TaskGuideLanguageBox{%
  \TaskGuidePrompt{Ordinary-language instruction.}{
    Pick up the wand. In this order, loop around the stone whose rune has a forked staff above a wide angular bowl twice counterclockwise, then loop around the stone whose rune has an open crown with a central downward spear once counterclockwise, then loop around the stone whose rune has two stacked upward chevrons above a small diamond once counterclockwise. Finish each named stone before the next. Leave every other stone outside its loops, avoid touching any stone, and return and release the wand in its holder. The path shape and distance from the stones may vary.
  }\par\vspace{3pt}
  \TaskGuidePrompt{Technical-language instruction.}{
    Board coordinates: (u,v)=(0,0) is the board centre; +u right and +v up. loop around the stone at (u=-0.1645 m, v=-0.0931 m) twice counterclockwise, then loop around the stone at (u=-0.1669 m, v=0.0946 m) once counterclockwise, then loop around the stone at (u=0.1657 m, v=0.0919 m) once counterclockwise. The required turns, in time order, are (\textquotesingle{}r4\textquotesingle{}, \textquotesingle{}r4\textquotesingle{}, \textquotesingle{}r2\textquotesingle{}, \textquotesingle{}r1\textquotesingle{}). A turn is one full revolution, counterclockwise being positive, of the path around a stone while within 75 mm of it; a loop drawn further out does not count. A full turn around an unnamed stone fails. Connectors may cross anything and may pass a stone on either side. The closed 34 mm stone collars cannot be touched. Dock, release, and rest for half a second.
  }%
}
\captionof{figure}{Both prompts require two counterclockwise (CCW) turns around the first rune and one each around the later runes. Rune lights mark completed targets. The technical coordinates locate the stones on the test board.}\label{fig:guide-wand-circling}\end{minipage}\end{center}

\subsubsection{Environment Transfer}
Rune identities stay fixed while stone positions change. The robot must find the corresponding stones and adapt the connecting paths while preserving the requested turns.

\begin{center}\begin{minipage}{\linewidth}\centering
\includegraphics[width=0.72\linewidth]{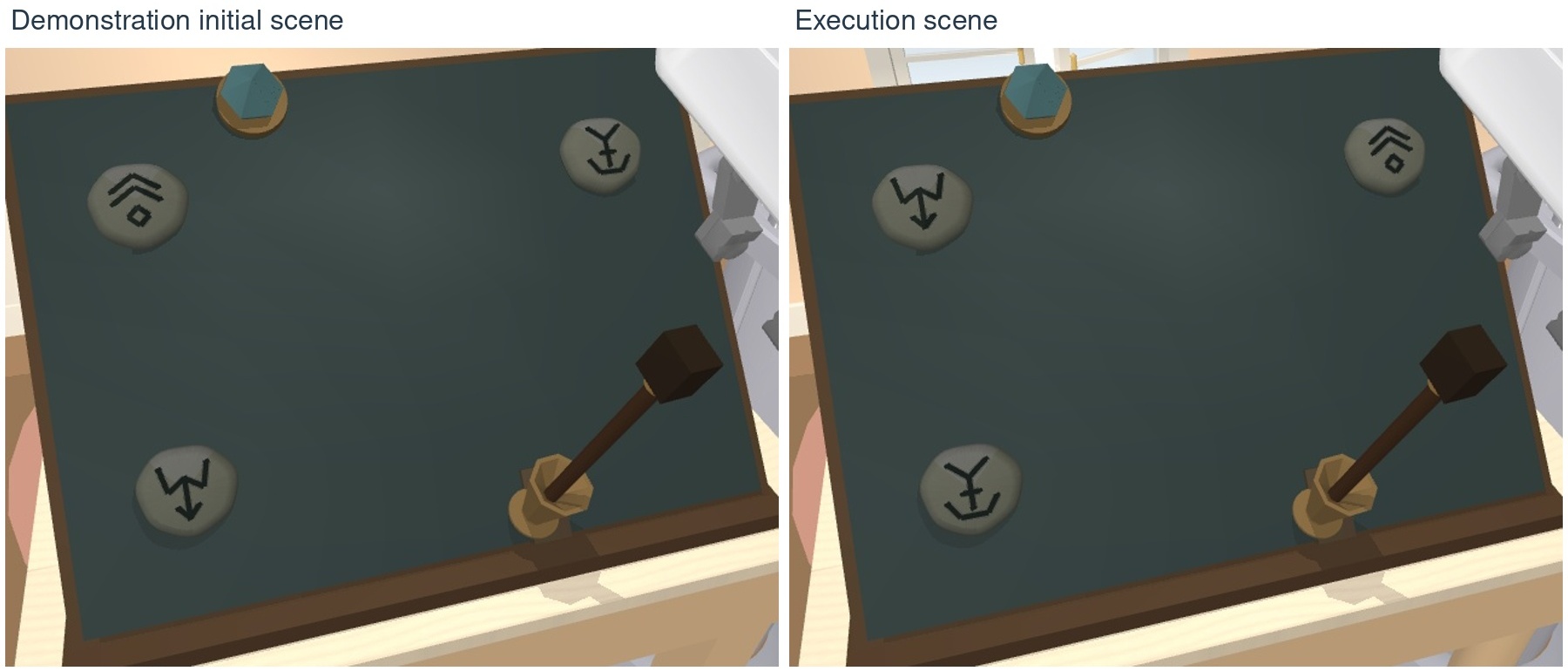}
\captionof{figure}{Initial state of the instruction environment (left) and test environment (right). Rune identity supplies the correspondence; stone positions change.}\label{fig:transfer-wand-circling}\end{minipage}\end{center}

\clearpage
\subsubsection{Generalization}
Held-out environments preserve the full stone/direction/count sequence. Held-out missions introduce either one of two unseen rune identities or one of six reserved consecutive action pairs shown below. Each reserved pair specifies both runes, directions and counts. The illustrated mission starts at the unseen double-lozenge rune; brown outlines mark unseen glyphs.

\begin{center}\includegraphics[width=\textwidth]{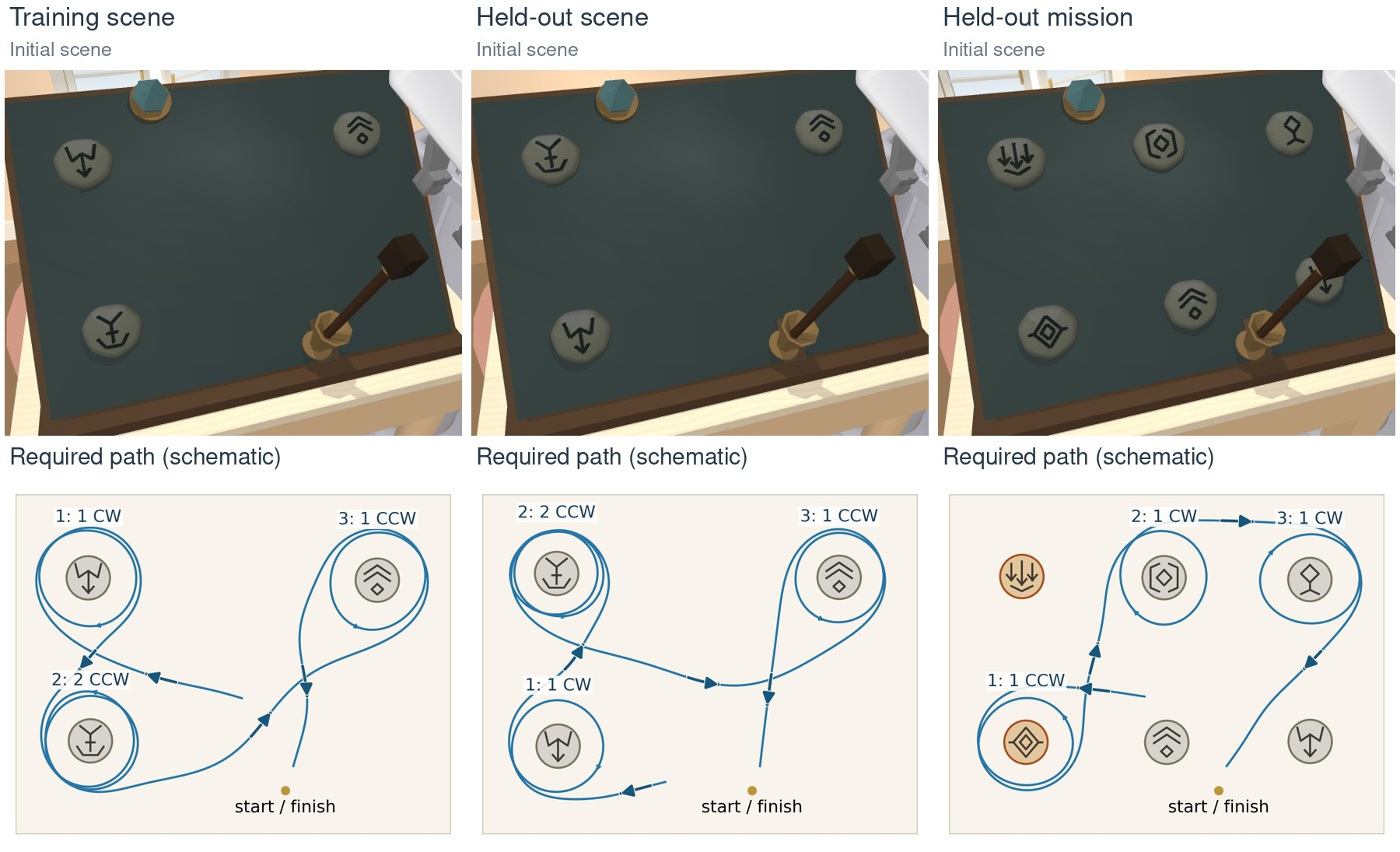}
\captionof{figure}{Initial states (top) and required paths (bottom). Numbers indicate order; labels give turn direction and count. Brown outlines mark unseen runes. Paths omit pickup and docking.}\label{fig:splits-wand-circling}\end{center}

\begin{center}\includegraphics[width=\textwidth]{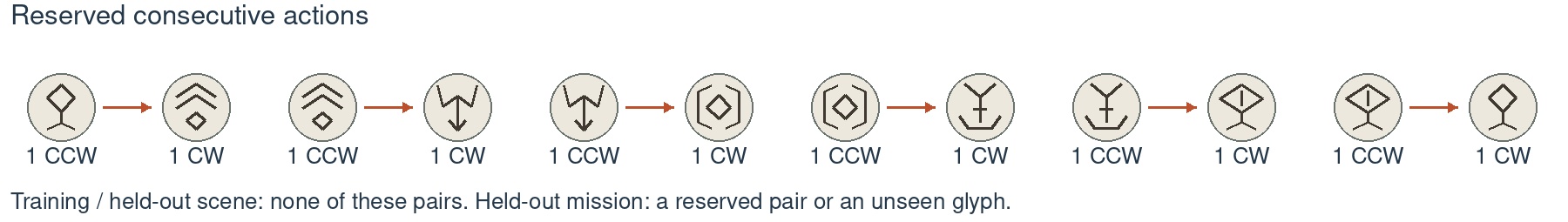}
\captionof{figure}{Six reserved consecutive action pairs. Arrows denote action succession, not spatial paths; two rune identities are also held out.}\label{fig:wand-circling-holdouts}\end{center}

\clearpage
\subsection{Wandwork Route}\label{app:wand-route}
\subsubsection{Task and Instructions}
The robot carries a wand between opposite holders, passing above or below three or four rune stones as instructed. Stone positions determine the visiting order. Technical language adds the required crossings of upward reference lines from the stones, together with contact and docking constraints.

\noindent\textbf{Success condition.}
The complete path must satisfy the requested above/below relations without touching or moving stones or making a full loop, and end with the wand seated and released in the goal.

\begin{center}\begin{minipage}{\linewidth}\includegraphics[width=\linewidth]{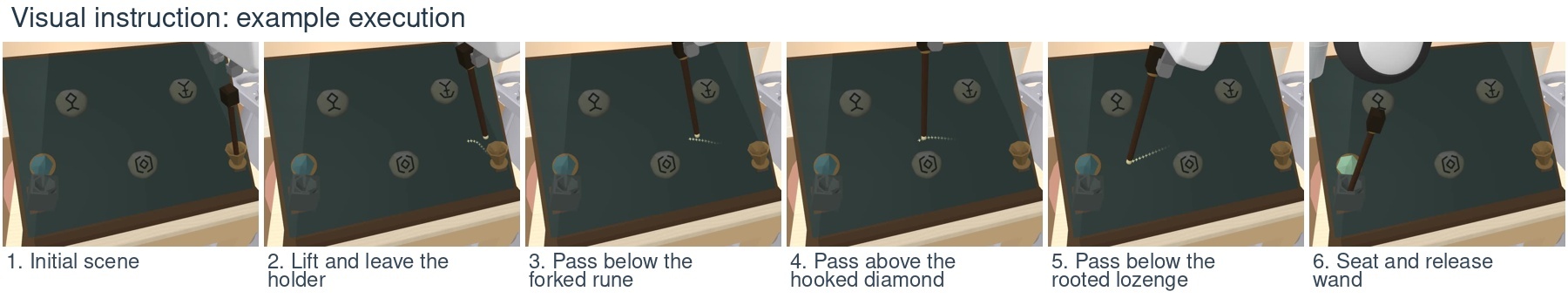}
\TaskGuideLanguageBox{%
  \TaskGuidePrompt{Ordinary-language instruction.}{
    Take the wand from the round brass holder at the right end to the square ceramic goal at the far left end. pass below the stone whose rune has a lozenge on a long stem with two spreading roots, pass above the stone whose rune has a central diamond between two outward facing hooks, pass below the stone whose rune has a forked staff above a wide angular bowl. Follow those sides through the stones without touching or looping around any stone. The exact path shape does not matter. Seat and release the wand in the goal.
  }\par\vspace{3pt}
  \TaskGuidePrompt{Technical-language instruction.}{
    Take the wand from the round brass holder at the right end to the square ceramic goal at the far left end. pass below the stone whose rune has a lozenge on a long stem with two spreading roots, pass above the stone whose rune has a central diamond between two outward facing hooks, pass below the stone whose rune has a forked staff above a wide angular bowl. Follow those sides through the stones without touching or looping around any stone. The exact path shape does not matter. Seat and release the wand in the goal. Board +v is up, +u is right. Cuts are vertical rays from every stone toward +v. Reduce adjacent inverse crossings. The required ordered cut word is ((\textquotesingle{}r3\textquotesingle{}, -1),). The whole source-to-goal path counts; a full turn around any stone fails even if later reversed. Hover height and path shape do not change the planar topology. The closed 34 mm stone collars cannot be touched. Release and rest for half a second.
  }%
}
\captionof{figure}{The video passes below the forked rune, above the hooked diamond and below the rooted lozenge before docking. The technical instruction also specifies the ordered crossings on the test board.}\label{fig:guide-wand-route}\end{minipage}\end{center}

\subsubsection{Environment Transfer}
Stones are rearranged, so the path changes while the rune-to-side assignment stays fixed. Above and below are defined in board coordinates.

\begin{center}\begin{minipage}{\linewidth}\centering
\includegraphics[width=0.72\linewidth]{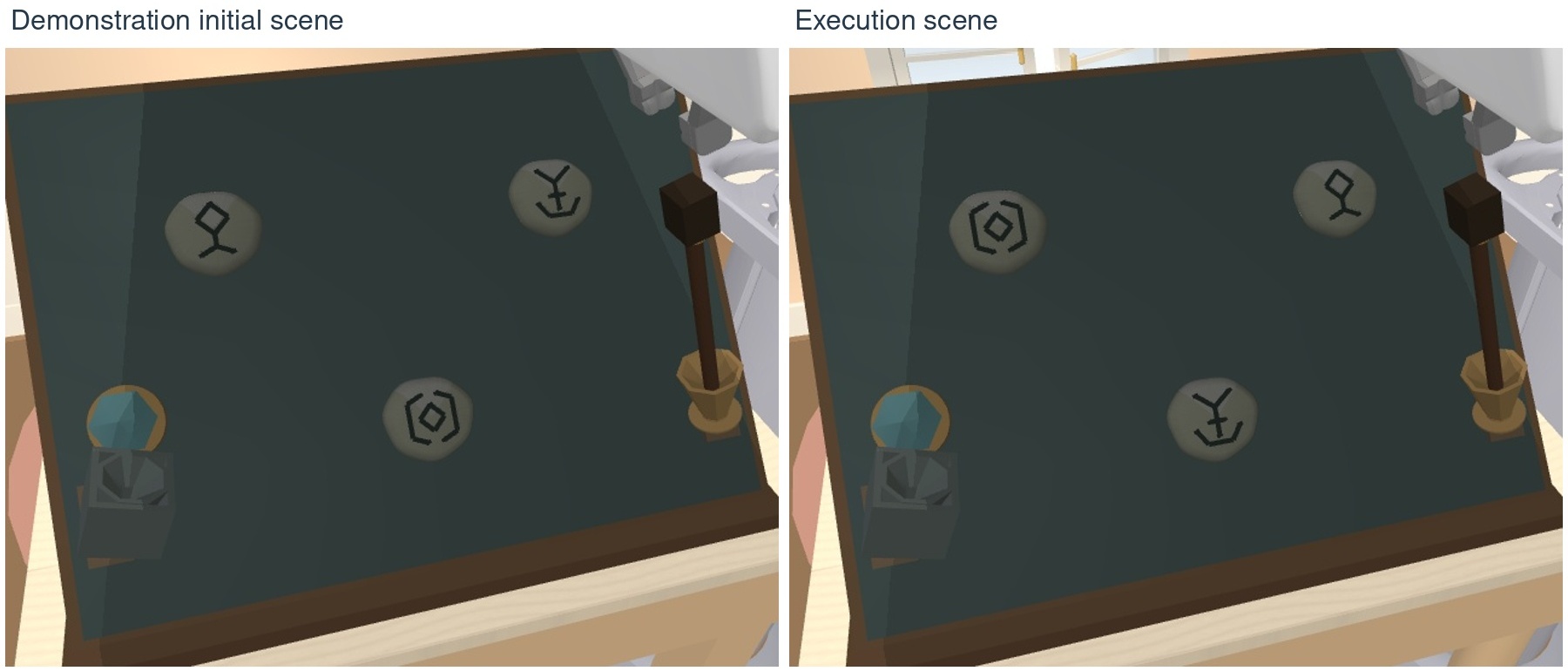}
\captionof{figure}{Initial state of the instruction environment (left) and test environment (right). Rune identity supplies the correspondence; stone positions change.}\label{fig:transfer-wand-route}\end{minipage}\end{center}

\clearpage
\subsubsection{Generalization}
Held-out environments preserve the side assignments. Held-out missions introduce one of two rune identities absent from training. The example requires passing above an unseen double lozenge, outlined in brown. Each diagram shows a valid path satisfying the side constraints; its exact curve is not required.

\begin{center}\includegraphics[width=\textwidth]{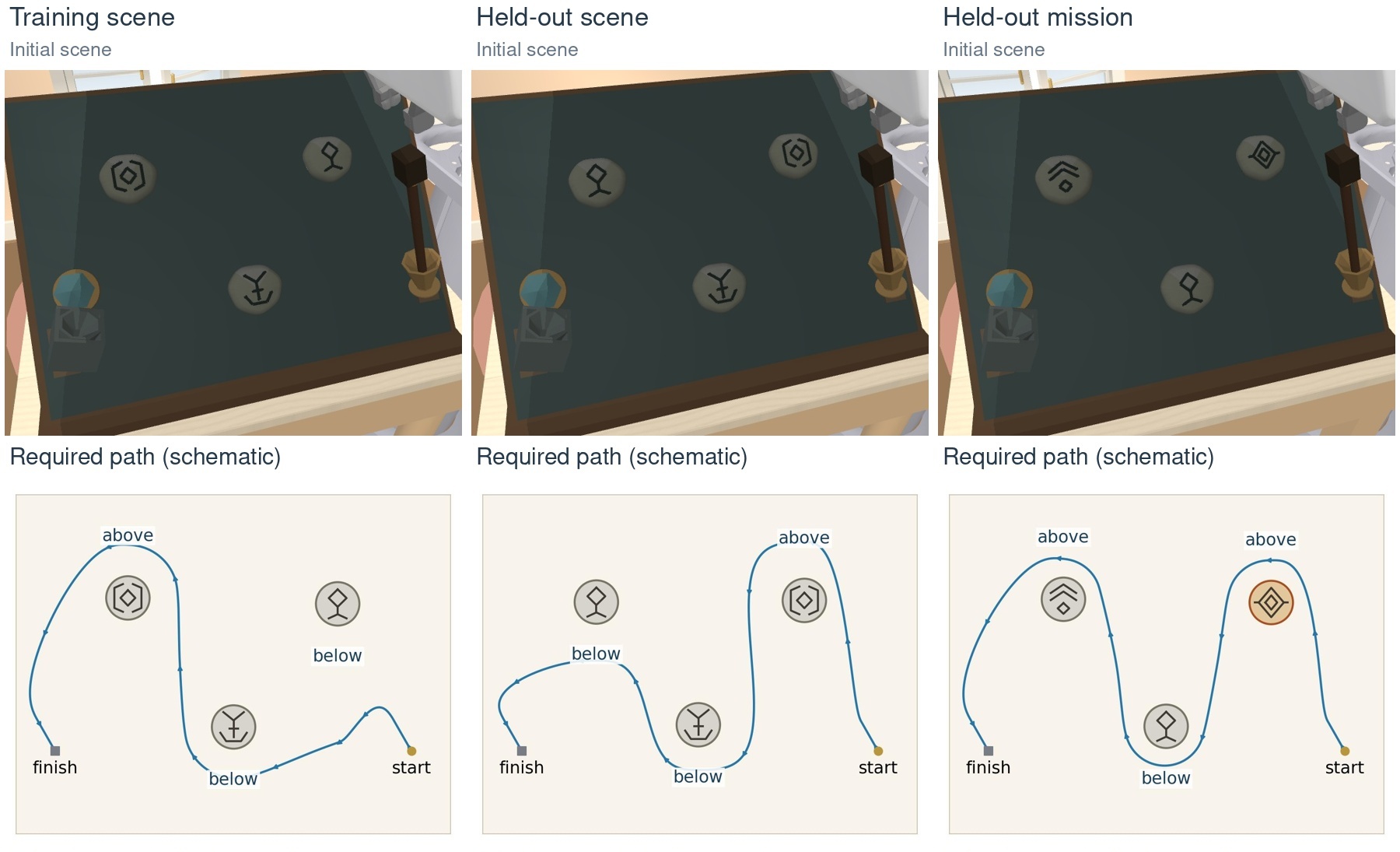}
\captionof{figure}{Initial states (top) and valid paths (bottom). Side constraints attach to rune identities; brown outlines mark unseen runes.}\label{fig:splits-wand-route}\end{center}

\clearpage
\subsection{Pour Manner}\label{app:pour}
\subsubsection{Task and Instructions}
The robot serves selected cups in a specified order and from specified sides, holding the teapot throughout. It returns the pot to its mat after the last pour. The final filled cups alone do not specify the required order or sides. Technical language adds numerical approach directions, pouring amounts and tolerances, and settling requirements to the same cup-and-side sequence.

\noindent\textbf{Success condition.}
Each cup must be served once, in the requested order and from the requested side, while keeping hold of the pot between pours. During delivery, the horizontal direction from the cup center to the spout must be closest to the requested side and within $25^\circ$ of its reference bearing. The task evaluator requires 11--13 units of tea per cup, at most two spilled units of tea, no pot--cup contact, and the pot returned upright, released and at rest on its starting mat.

\begin{center}\begin{minipage}{\linewidth}\includegraphics[width=\linewidth]{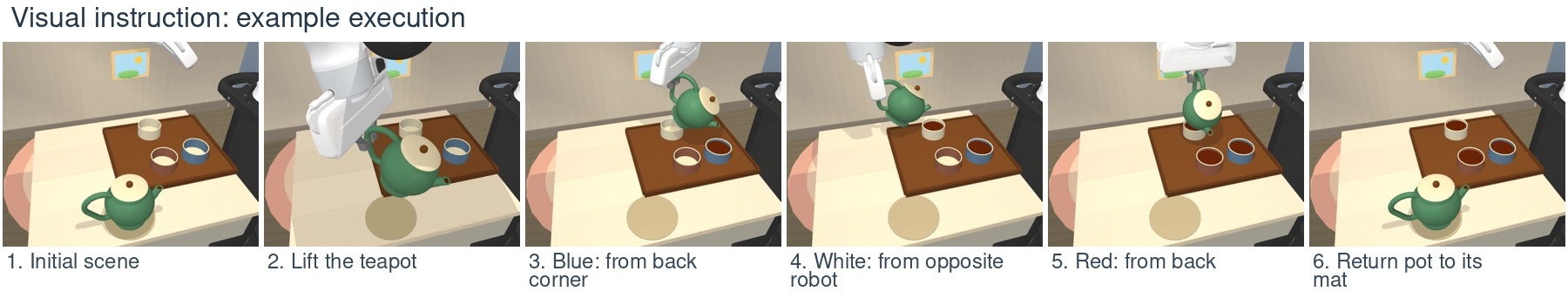}
\TaskGuideLanguageBox{%
  \TaskGuidePrompt{Ordinary-language instruction.}{
    Pick up the teapot by its handle, pour into the blue cup from the back corner opposite the robot, then the white cup from the side opposite the robot, then the red cup from the back, keeping hold of the pot between cups, and set it on its mat at the end.
  }\par\vspace{3pt}
  \TaskGuidePrompt{Technical-language instruction.}{
    Pick up the teapot by its handle, pour into the blue cup from the back corner opposite the robot, then the white cup from the side opposite the robot, then the red cup from the back, keeping hold of the pot between cups, and set it on its mat at the end. Bearings in world axes: far = +x, back = -y, corner = (+x - y)/sqrt(2); classify by nearest bearing within 25 degrees. Tilt at least 20 degrees; the horizontal nozzle axis must have inward dot product at least 0.65. Serve each cup once in one arrival group (maximum gap 0.45 s); release the upright pot on its mat and finish with 0.5 s at rest.
  }%
}
\captionof{figure}{Both sentences specify the same cup order and sides. The technical wording adds approach, delivery and settling criteria.}\label{fig:guide-pour}\end{minipage}\end{center}

\subsubsection{Environment Transfer}
Cup colors identify targets as their positions change. Pouring sides use the fixed robot/table reference: opposite the robot, back, and the back corner opposite the robot.

\begin{center}\includegraphics[width=0.84\textwidth]{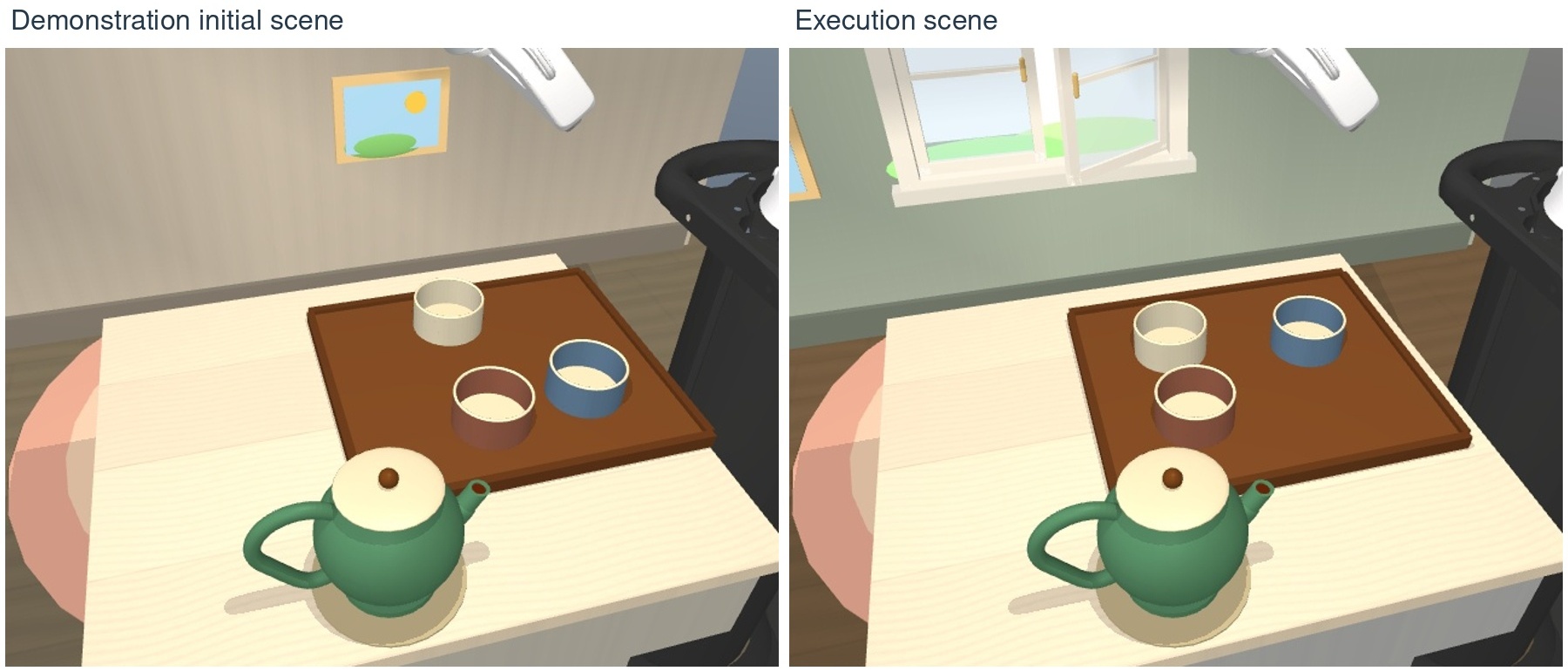}
\captionof{figure}{Initial state of the instruction environment (left) and test environment (right). The same mission applies to a rearranged physical environment.}\label{fig:transfer-pour}\end{center}

\clearpage
\subsubsection{Generalization}
Held-out environments preserve the ordered cup/side sequence. Held-out missions contain at least one of five reserved directed pairs of consecutive cup--side actions; training sequences contain none. In the example, red from opposite the robot is immediately followed by blue from the back corner. Orange highlights this reserved pair.

\begin{center}\includegraphics[width=\textwidth]{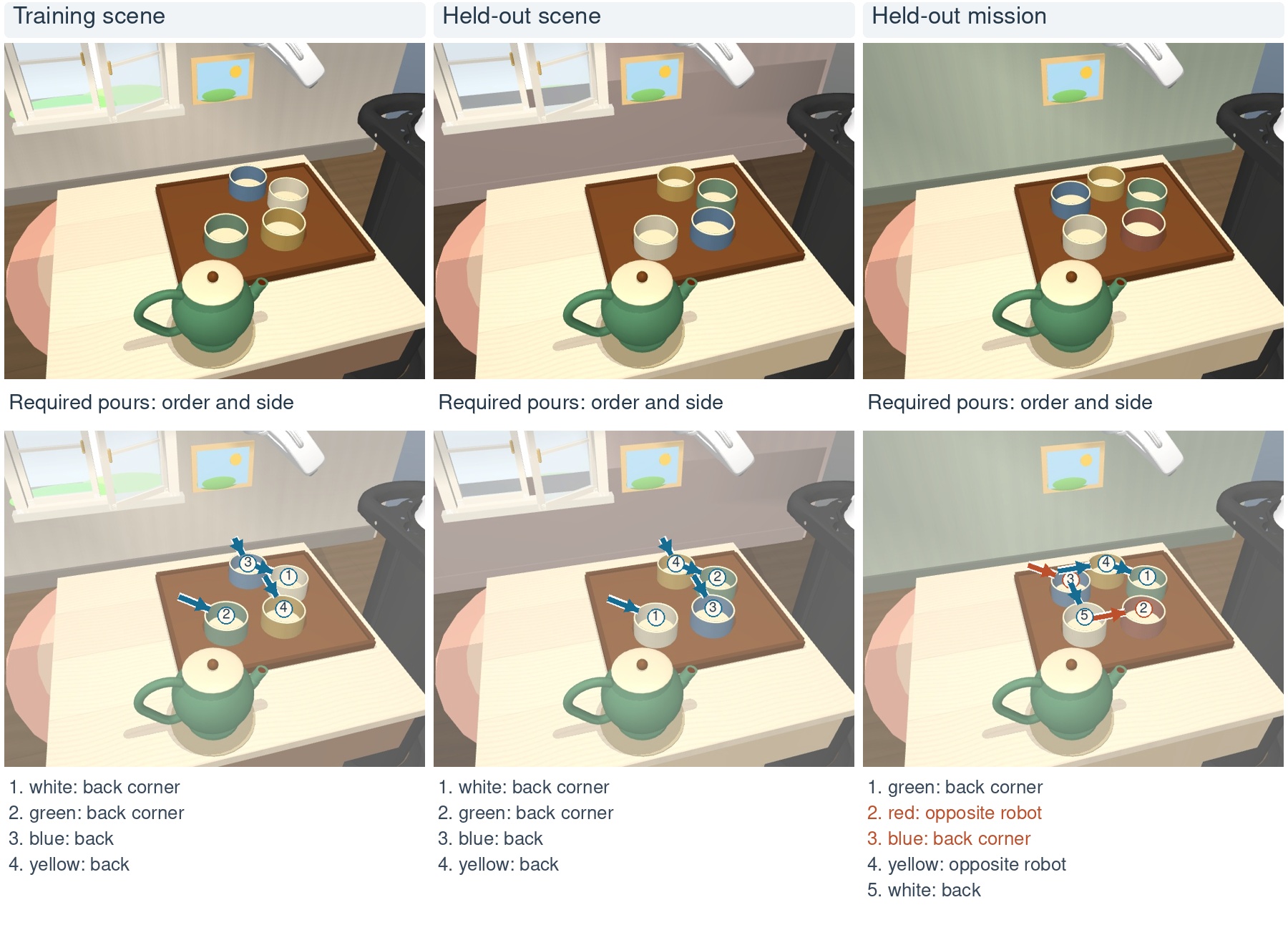}
\captionof{figure}{Initial states (top) and pouring requirements (bottom). Numbers show order; arrows show approach sides. Orange marks a reserved consecutive action pair.}\label{fig:splits-pour}\end{center}

\begin{center}\includegraphics[width=\textwidth]{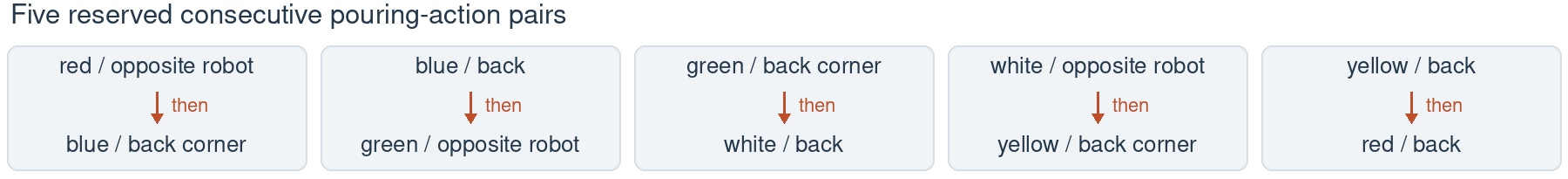}
\captionof{figure}{Reserved directed pairs of consecutive pours. Both cup identity and approach side define each action.}\label{fig:pour-holdouts}\end{center}

\clearpage
\subsection{Coloring}\label{app:coloring}
\subsubsection{Task and Instructions}
The robot selects markers to give each target region its requested shade. One valid nib contact fills a region, and later contacts can overwrite it. The illustrated mission colors four regions. Technical language specifies each shade by its sRGB value and gives a contact point in the corresponding region of the test page.

\noindent\textbf{Success condition.}
Every target region must have its requested final shade, every other region must remain blank, and all markers must be released off the page. Coloring order and corrected intermediate shades do not affect the final result.

\begin{center}\begin{minipage}{\linewidth}\includegraphics[width=\linewidth]{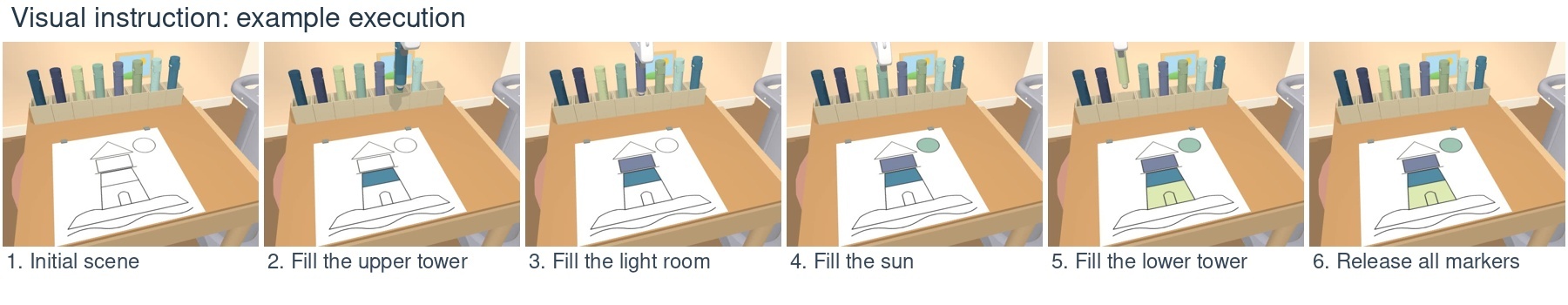}
\TaskGuideLanguageBox{%
  \TaskGuidePrompt{Ordinary-language instruction.}{
    Colour the lighthouse light room teal blue, the sun light muted green, the lower tower pale green, the upper tower blue. Leave the other regions blank and put down all the markers off the page.
  }\par\vspace{3pt}
  \TaskGuidePrompt{Technical-language instruction.}{
    the lighthouse light room: teal blue (sRGB \#727b98; touch near world x=0.1193, y=0.0370 m); the sun: light muted green (sRGB \#91b6a5; touch near world x=-0.0053, y=-0.0158 m); the lower tower: pale green (sRGB \#cad6a5; touch near world x=0.1253, y=0.1338 m); the upper tower: blue (sRGB \#4b7f96; touch near world x=0.1176, y=0.0898 m). All other regions blank; all markers released off the page.
  }%
}
\captionof{figure}{The video and both sentences assign the same four final shades. The technical wording gives sRGB values and contact points on the test page. Coloring order is unrestricted.}\label{fig:guide-coloring}\end{minipage}\end{center}

\subsubsection{Environment Transfer}
Marker slots and page/holder positions change. Region and shade identities determine the assignment; coloring order is unrestricted.

\begin{center}\includegraphics[width=0.84\textwidth]{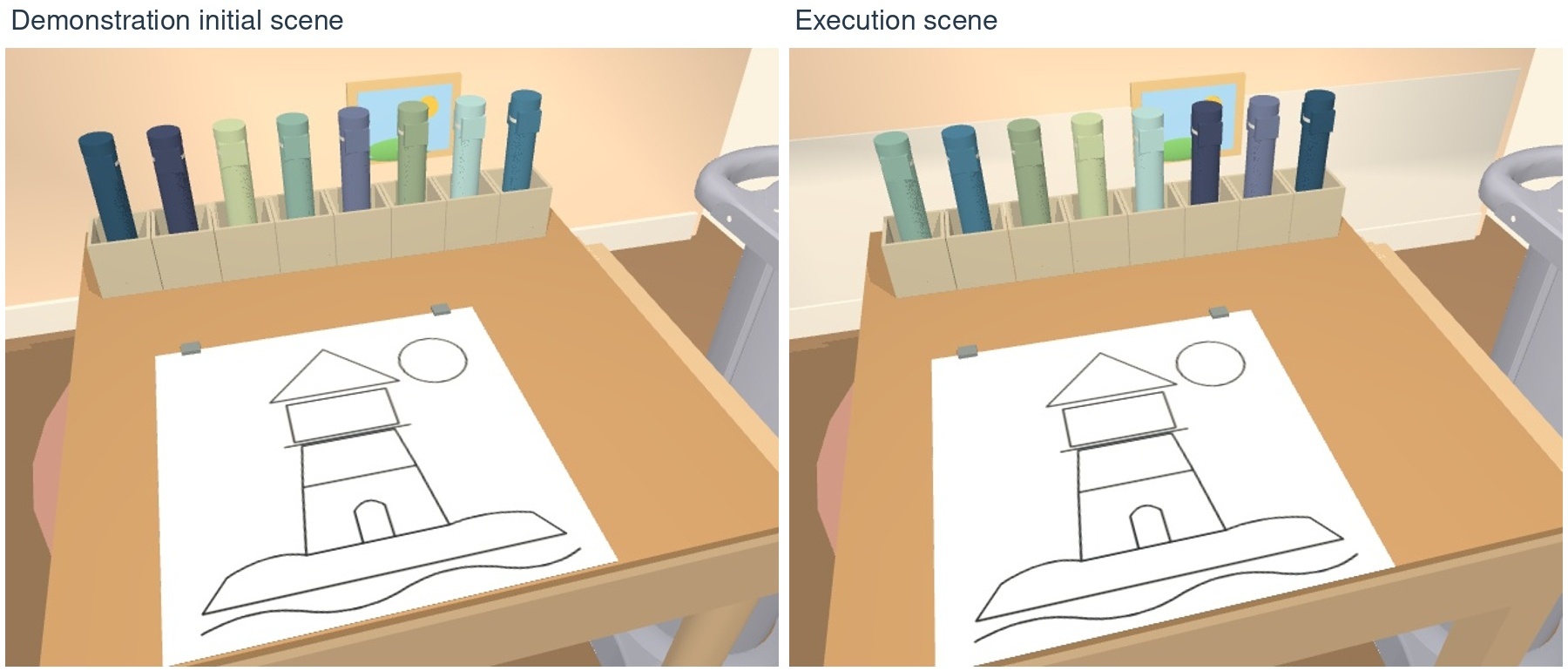}
\captionof{figure}{Initial state of the instruction environment (left) and test environment (right). The same mission applies to a rearranged physical environment.}\label{fig:transfer-coloring}\end{center}

\clearpage
\subsubsection{Generalization}
Held-out environments preserve the region-to-shade assignments. For each picture-region pair, one exact shade per color family is reserved. Training assignments contain none of these combinations; each held-out mission contains exactly one. The example assigns light blue to the cottage door, a new pairing of familiar elements.

\begin{center}\includegraphics[width=\textwidth]{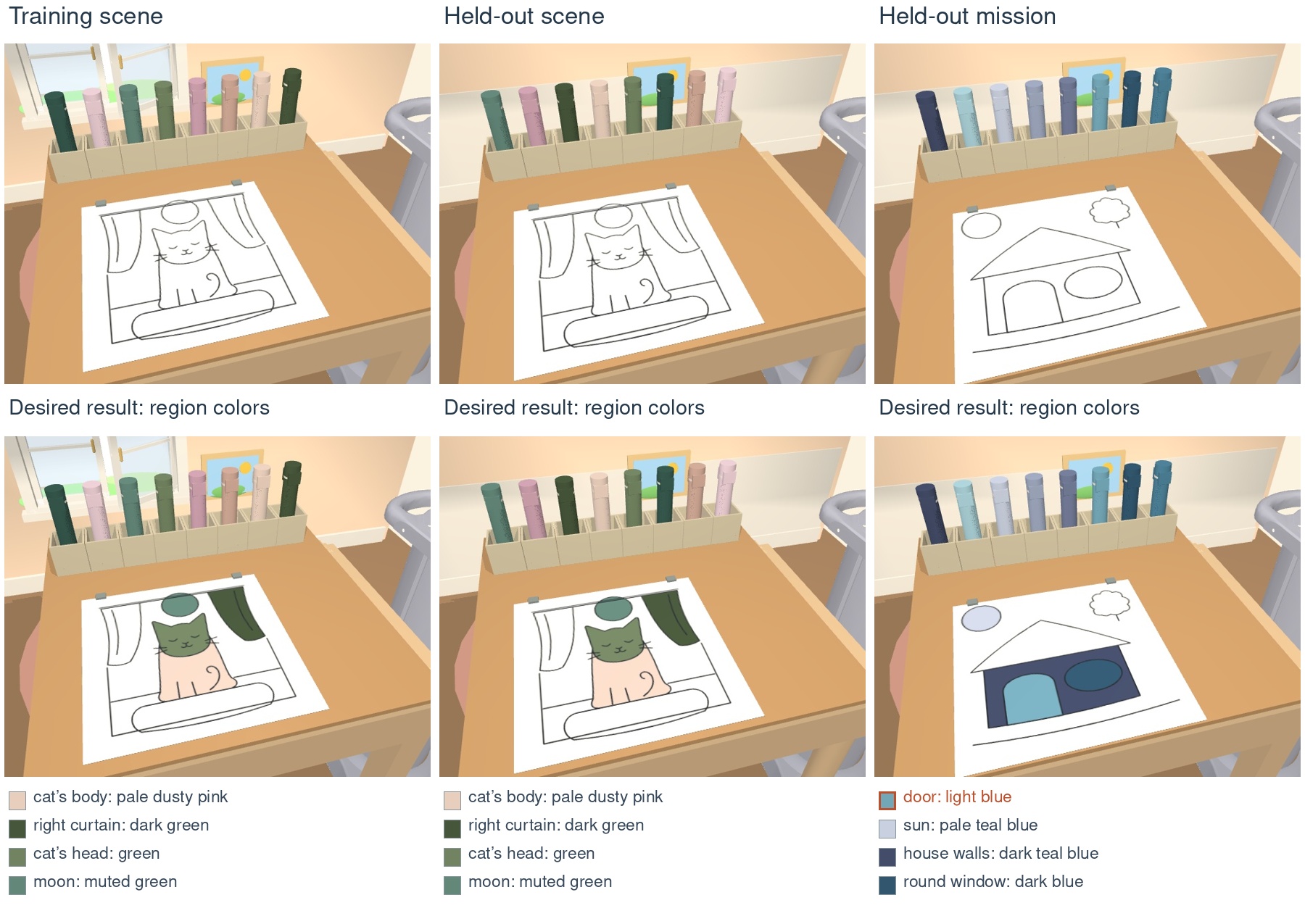}
\captionof{figure}{Initial states (top) and desired colors (bottom). Orange marks the reserved cottage-door/light-blue pairing. Swatches show the target shades.}\label{fig:splits-coloring}\end{center}

\clearpage
\subsection{Bookcase Shelves}\label{app:shelves-hard}
\subsubsection{Task and Instructions}
The robot installs four or five boards in three columns of ten pin holes, counted from the bottom. Boards in one column must be at least four hole indices apart.

\noindent\textbf{Success condition.}
The occupied column--hole locations must exactly match the target set, with no missing or extra boards and no board left held. Installation order is unrestricted.

\begin{center}\begin{minipage}{\linewidth}\includegraphics[width=\linewidth]{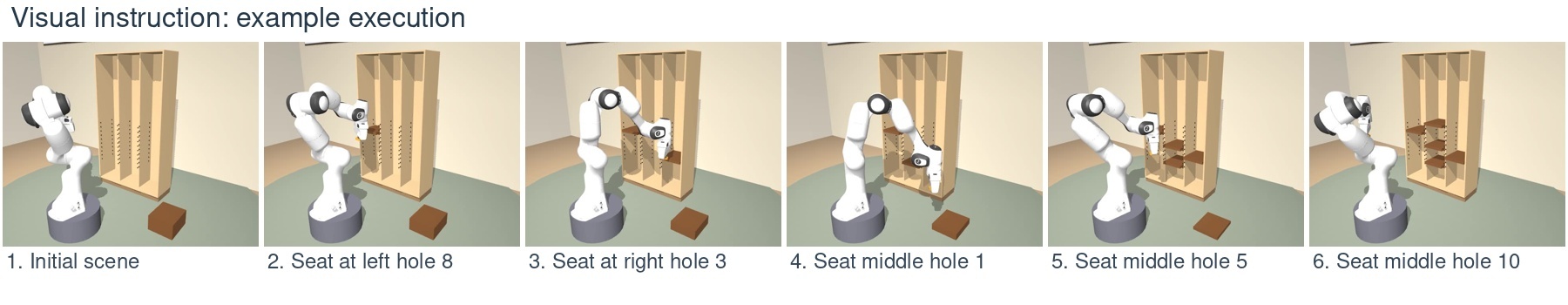}
\TaskGuideLanguageBox{%
  \TaskGuidePrompt{Ordinary-language instruction.}{
    Install 5 shelf boards on these pin holes: left column hole 8; middle column holes 1, 5 and 10; right column hole 3. Holes count from the bottom, 1 to 10 per column; the columns\textquotesingle{} holes are staggered.
  }%
}
\captionof{figure}{Example with boards at left hole 8, middle holes 1, 5 and 10, and right hole 3. The video shows one feasible installation order.}\label{fig:guide-shelves_hard}\end{minipage}\end{center}

\subsubsection{Environment Transfer}
Column and hole indices remain fixed while their physical heights change. The robot must count the holes and adjust its insertion heights.

\begin{center}\includegraphics[width=0.92\textwidth]{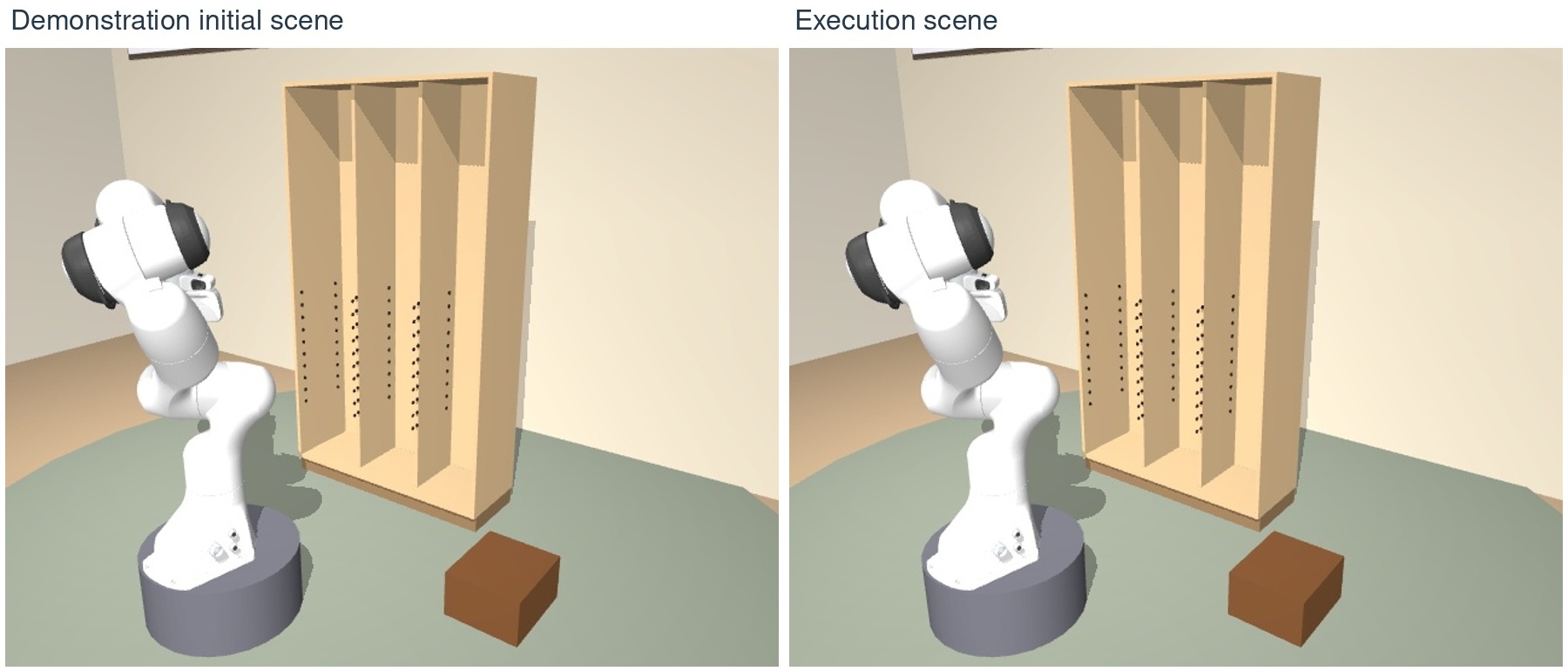}
\captionof{figure}{Instruction environment (left) and test environment (right). Hole indices stay fixed while insertion heights change.}\label{fig:transfer-shelves_hard}\end{center}

\clearpage
\subsubsection{Generalization}
Held-out environments reuse training targets with the hole grid shifted vertically by up to 8 mm. A fixed rule reserves roughly 15\% of eligible complete sets of shelf locations for held-out missions. A held-out mission can therefore ask for familiar locations in a new combination.

\begin{center}\includegraphics[width=\textwidth]{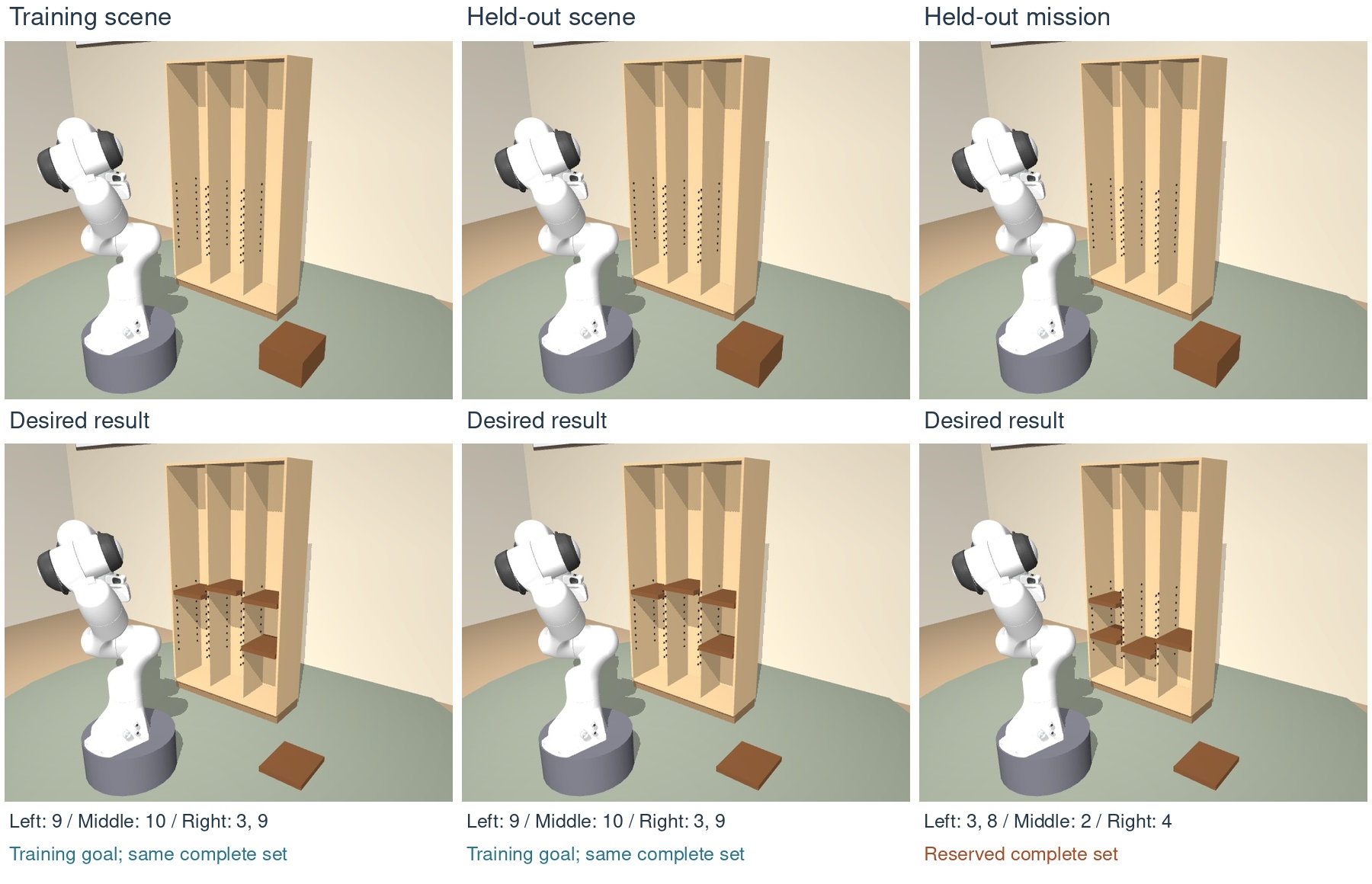}
\captionof{figure}{Initial states and desired occupied holes. Indices count from the bottom of each column.}\label{fig:splits-shelves_hard}\end{center}

\clearpage
\subsection{Box Modules}\label{app:boxes-hard}
\subsubsection{Task and Instructions}
The robot rearranges ten boxes across five columns. Each column holds at most three boxes. The mission specifies the final column heights, including zeros. Box identity is irrelevant.

\noindent\textbf{Success condition.}
All five columns must have exactly the requested heights, including empty columns, with no box left held. Any rearrangement order and any assignment of box identities are acceptable.

\begin{center}\begin{minipage}{\linewidth}\includegraphics[width=\linewidth]{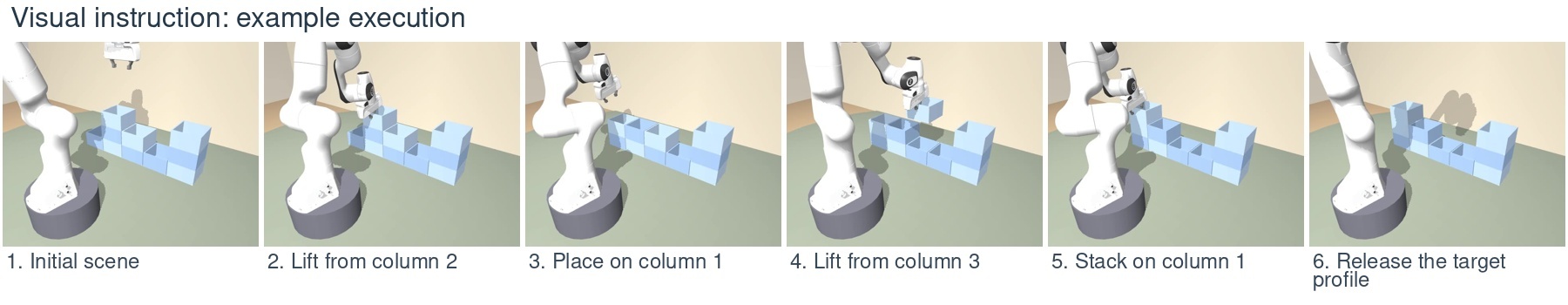}
\TaskGuideLanguageBox{%
  \TaskGuidePrompt{Ordinary-language instruction.}{
    Restack the boxes so the 5 columns are 3, 2, 1, 1, 3 boxes tall, from left to right (0 means that column ends up empty).
  }%
}
\captionof{figure}{Example with two transfers into column 1, from columns 2 and 3. The profile goes from 1 / 3 / 2 / 1 / 3 to 3 / 2 / 1 / 1 / 3.}\label{fig:guide-boxes-hard}\end{minipage}\end{center}

\subsubsection{Environment Transfer}
The instruction and test share a starting height profile, but the kit is independently scaled and translated. The robot must locate the columns and adjust its pickups and placements.

\begin{center}\includegraphics[width=0.92\textwidth]{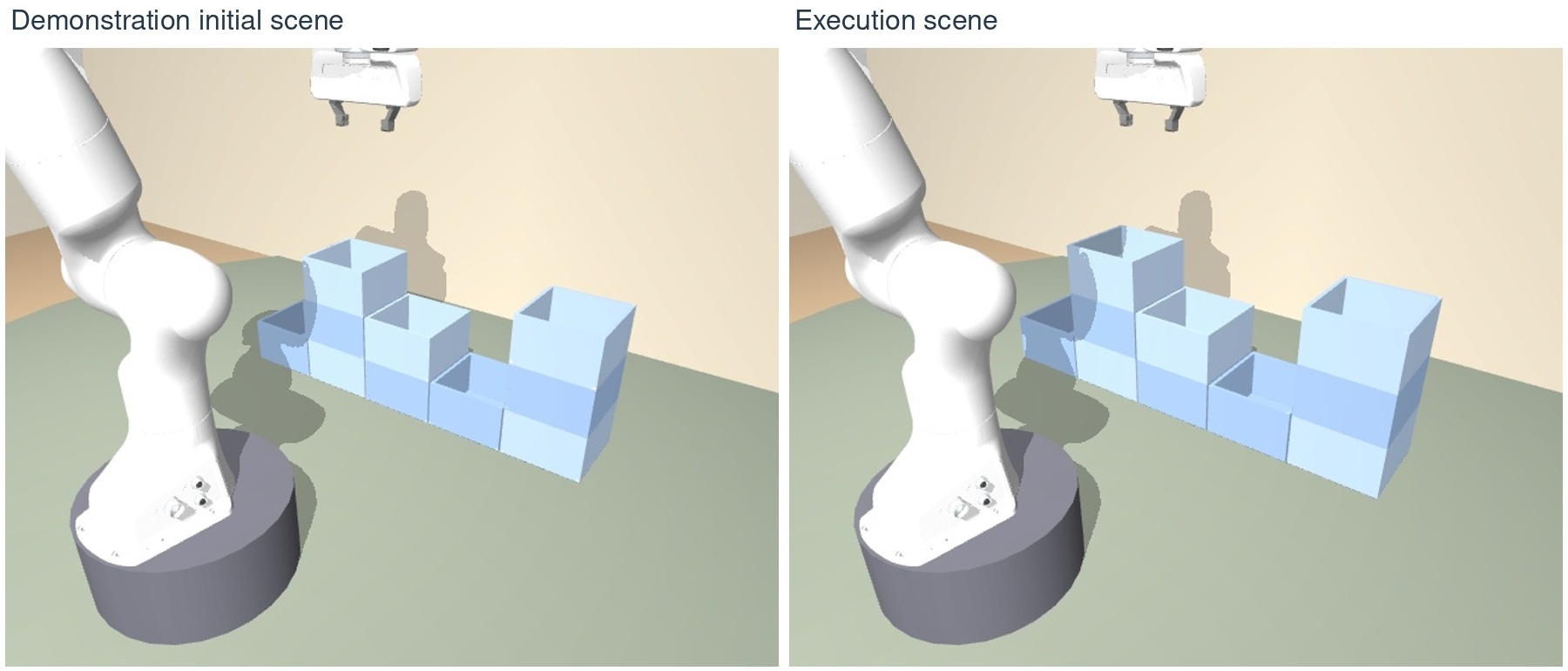}
\captionof{figure}{Instruction environment (left) and test environment (right). The starting profile is shared; kit scale and position change.}\label{fig:transfer-boxes-hard}\end{center}

\clearpage
\subsubsection{Generalization}
Held-out environments preserve the target profile while changing the start and kit geometry (scale 0.9--1.1; translation up to 20 mm per horizontal axis). The mission split reserves 20 of 101 target profiles, leaving 81 for training. A reserved target may still appear as a starting arrangement; holdout membership depends on the goal.

\begin{center}\includegraphics[width=\textwidth]{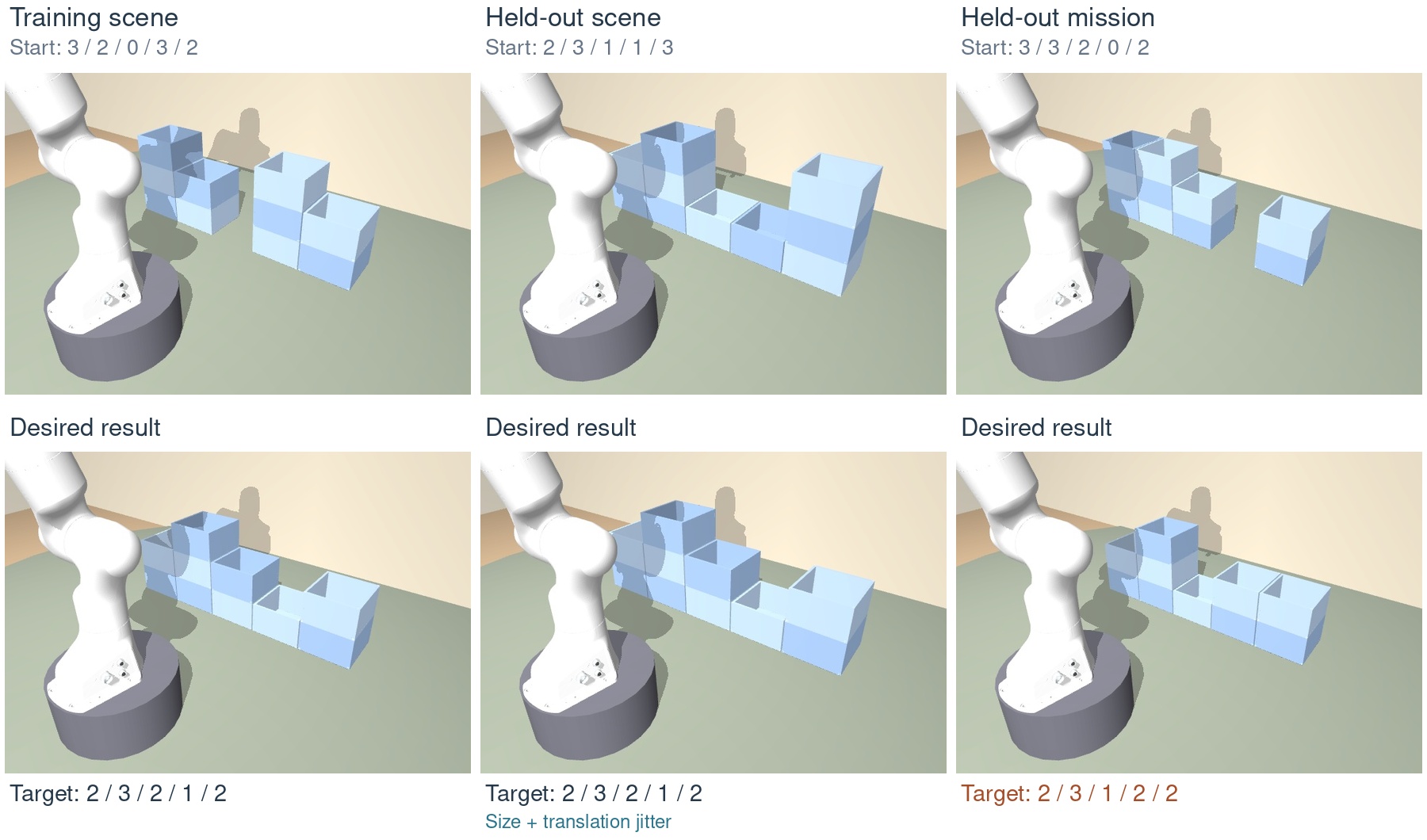}
\captionof{figure}{Starting profiles (top) and target profiles (bottom), read left to right. Zero denotes an empty column.}\label{fig:splits-boxes-hard}\end{center}

\begin{center}\includegraphics[width=\textwidth]{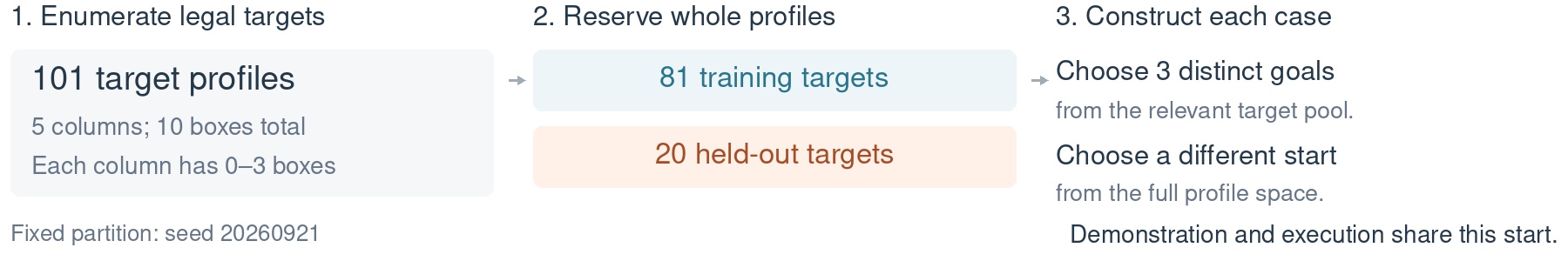}
\captionof{figure}{Complete target profiles determine mission membership. Starting profiles are sampled separately and shared by the instruction and test environments.}\label{fig:allocation-boxes-hard}\end{center}

\clearpage
\subsection{Desk Lamp}\label{app:lamp-hard}
\subsubsection{Task and Instructions}
A pointer ball adjusts the lamp to a target head height and beam direction. The lamp has five joints, including base yaw and lateral head motion. Different joint configurations can satisfy the same head goal. Ordinary language describes approximate height and direction; technical language gives the target height above the floor and the beam angles numerically.

\noindent\textbf{Success condition.}
The final lamp-head height must be within 30\,mm of the target and the angle between the actual and target beam axes within $15^\circ$. The joints need not match the demonstration if both head-goal conditions are met.

\begin{center}\begin{minipage}{\linewidth}\includegraphics[width=\linewidth]{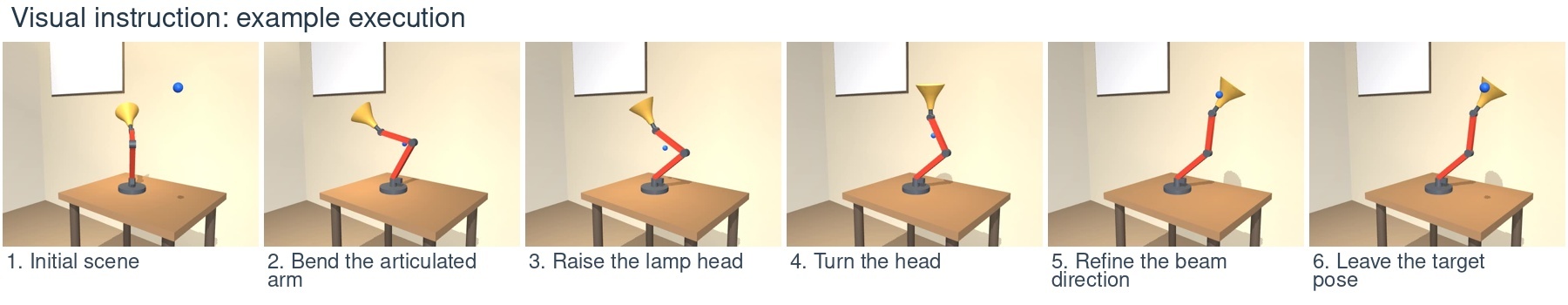}
\TaskGuideLanguageBox{%
  \TaskGuidePrompt{Ordinary-language instruction.}{
    Facing the desk from the front, raise the lamp head to about four fifths of its full height above the desk, then turn its beam right and slightly toward the back and tilt it diagonally up.
  }\par\vspace{3pt}
  \TaskGuidePrompt{Technical-language instruction.}{
    Nudge the desk lamp, joint by joint, until its head sits 108.029 cm above the floor and its beam aims at azimuth 19.3593 deg, elevation 53.5509 deg. Azimuth is measured in the table plane from the +x axis and elevation above the horizontal; which joints get you there is up to you, and the lamp only moves where it is pushed.
  }%
}
\captionof{figure}{The video and both sentences share a target head height and beam direction. The pointer adjusts the arm and then the head.}\label{fig:guide-lamp_hard}\end{minipage}\end{center}

\subsubsection{Environment Transfer}
The instruction and test environments share the mechanism and initial pose but use different finishes. The goal is expressed in the same desk reference frame.

\begin{center}\includegraphics[width=0.82\textwidth]{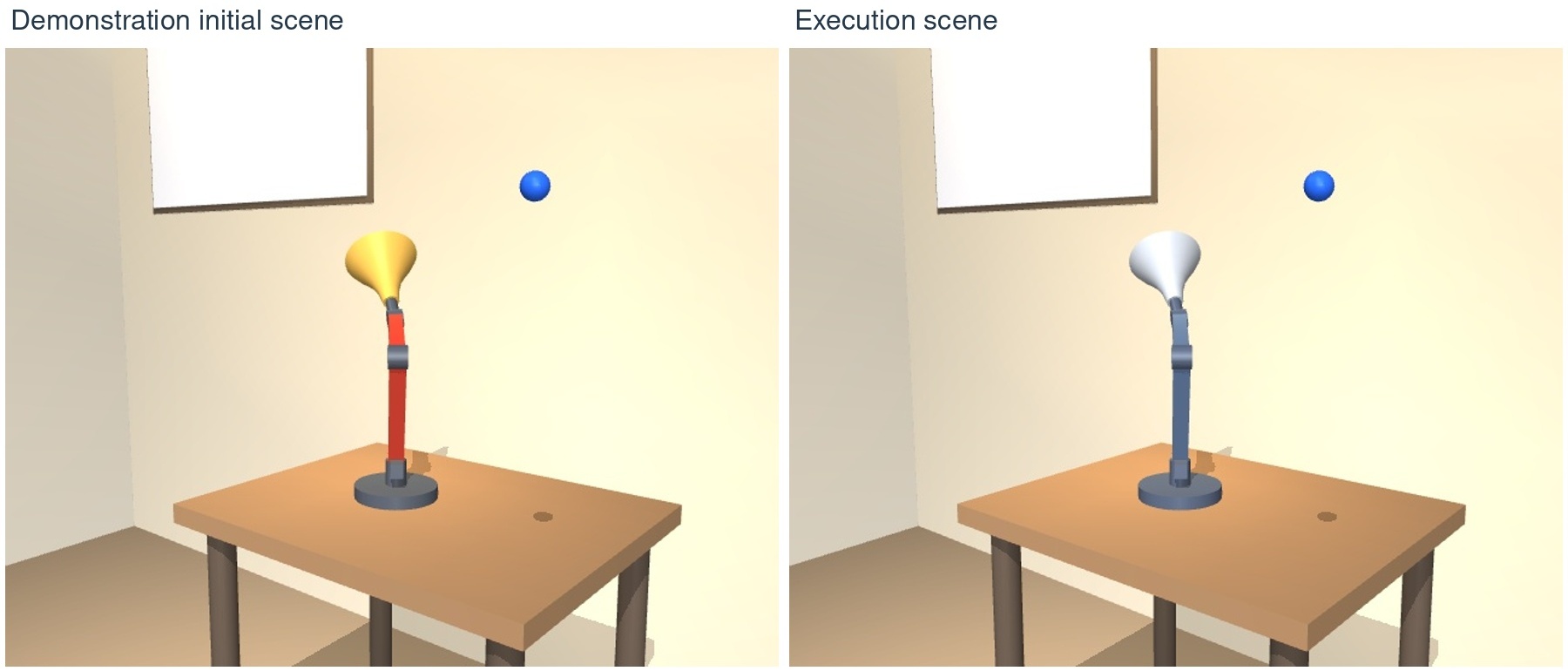}
\captionof{figure}{Initial state of the instruction environment (left) and test environment (right). The same mission is expressed in the corresponding test environment.}\label{fig:transfer-lamp_hard}\end{center}

\clearpage
\subsubsection{Generalization}
Held-out environments use reserved finishes with unchanged geometry, start pose and goal. Mission holdouts reserve head heights of 975--1025 mm at all beam directions and also use new initial poses. Training heights lie more than 35 mm outside this band; the intervening guard bands are unused.

\begin{center}\includegraphics[width=\textwidth]{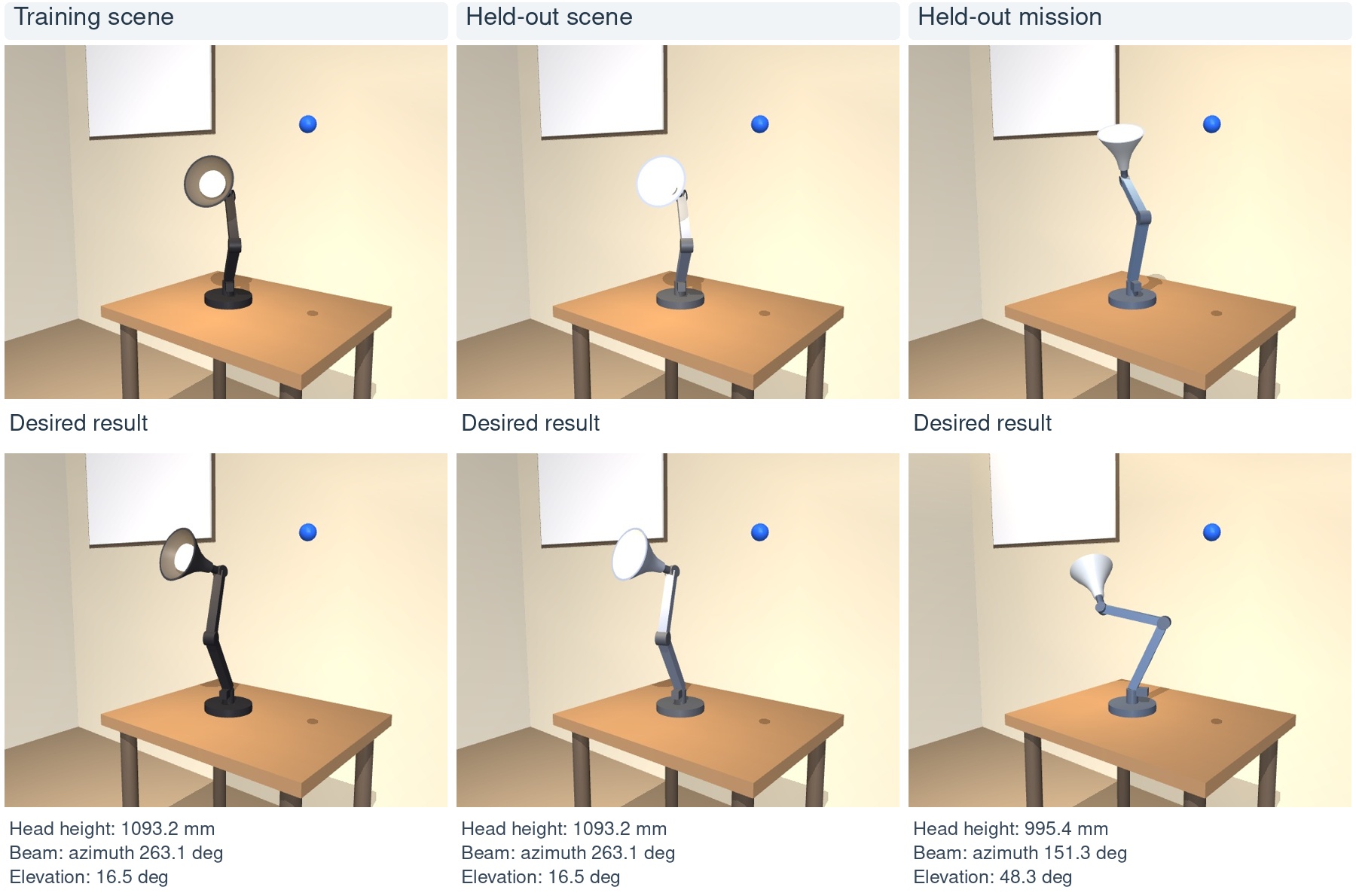}
\captionof{figure}{Initial states (top) and desired head goals (bottom). Training and held-out environment share the same goal.}\label{fig:splits-lamp_hard}\end{center}

\begin{center}\includegraphics[width=\textwidth]{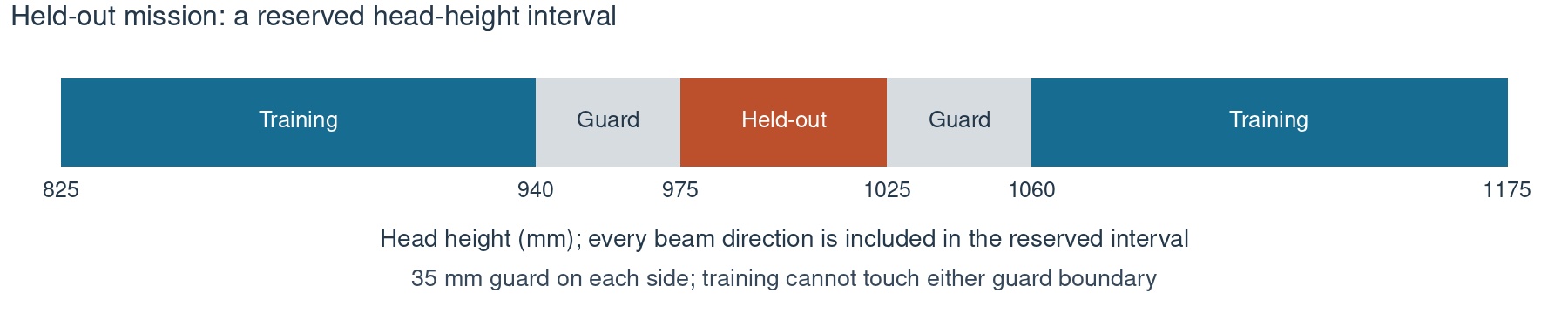}
\captionof{figure}{Lamp holdouts reserve a height band at all beam directions. Guard bands are excluded from both splits.}\label{fig:rule-lamp_hard}\end{center}

\clearpage
\subsection{Paper Cut}\label{app:paper-hard}
\subsubsection{Task and Instructions}
The robot uses suction to place paper motifs at target window positions, upright and released. The four motifs are two doilies, a fish and a fu character. Placement order is unrestricted. Ordinary language names window regions, while technical language gives each shape's horizontal and vertical offsets from the window center.

\noindent\textbf{Success condition.}
Each motif must finish within 20\,mm of its target position and within $15^\circ$ of upright, allowing equivalent rotations of the symmetric doilies. All four motifs must be released and stationary; placement order is unrestricted.

\begin{center}\begin{minipage}{\linewidth}\includegraphics[width=\linewidth]{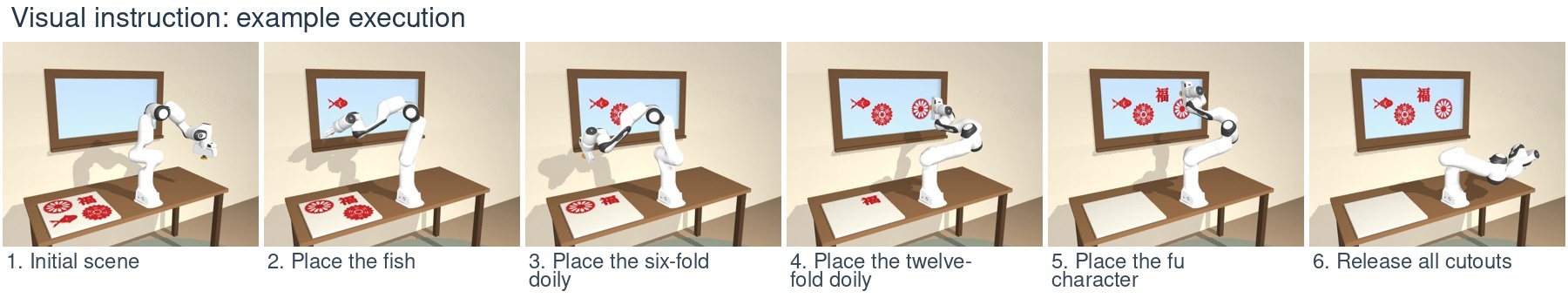}
\TaskGuideLanguageBox{%
  \TaskGuidePrompt{Ordinary-language instruction.}{
    On the window, stick the six-fold doily left of center, below midheight; the twelve-fold doily in the right third, below midheight; the fish near the left edge, above midheight; the fu character right of center, in the upper third, all upright and released.
  }\par\vspace{3pt}
  \TaskGuidePrompt{Technical-language instruction.}{
    Stick the six-fold doily cutout 13.1 cm left and 5.9 cm down from the window center; the twelve-fold doily cutout 25.7 cm right and 3.1 cm down from the window center; the fish cutout 30.7 cm left and 4.2 cm up from the window center; the fu character cutout 5.2 cm right and 10.3 cm up from the window center.
  }%
}
\captionof{figure}{Both prompts describe the same arrangement. The ordinary prompt names window regions and the technical prompt gives offsets. The video shows one placement order.}\label{fig:guide-paper_hard}\end{minipage}\end{center}

\subsubsection{Environment Transfer}
Motif identities and window targets remain fixed while the supply order, kit size and kit position change. The robot must adjust where it picks up each motif.

\begin{center}\includegraphics[width=0.82\textwidth]{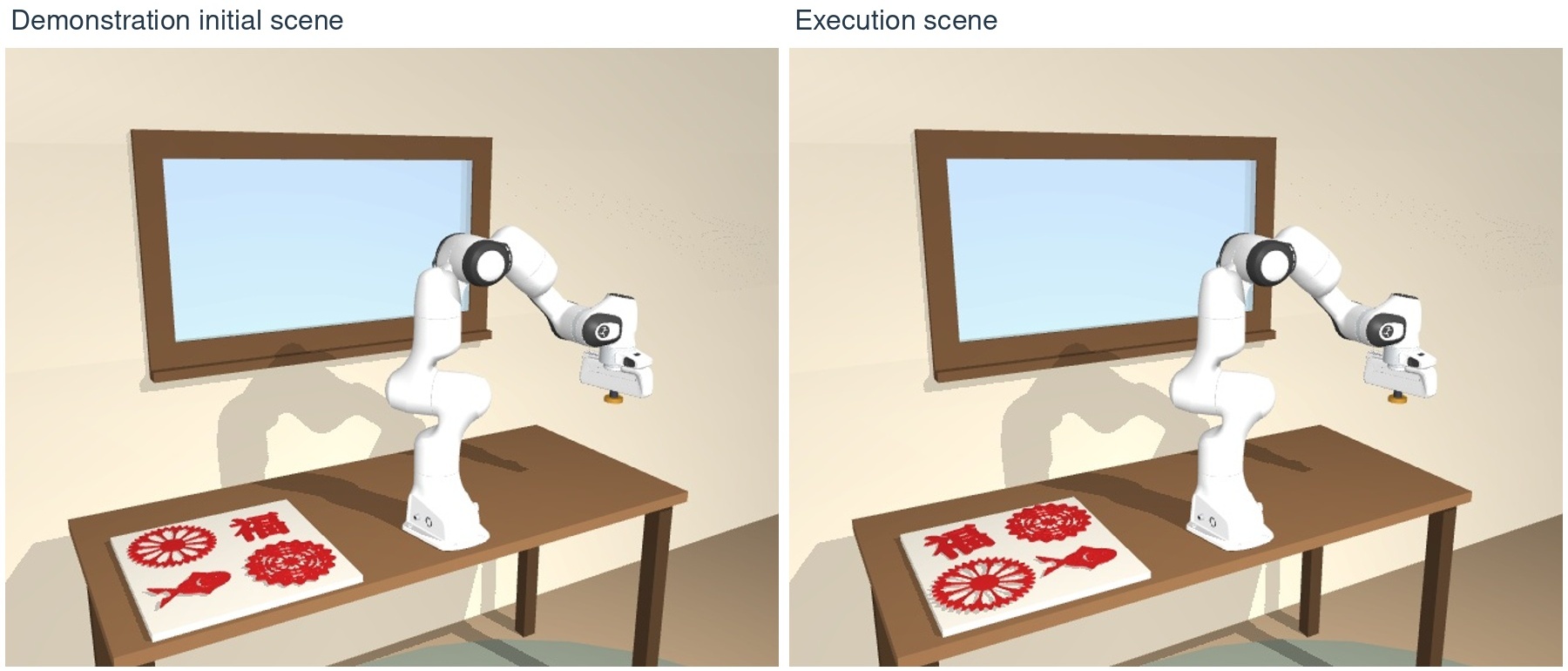}
\captionof{figure}{Initial state of the instruction environment (left) and test environment (right). The same mission is expressed in the corresponding test environment.}\label{fig:transfer-paper_hard}\end{center}

\clearpage
\subsubsection{Generalization}
Held-out environments reuse the target arrangement with kit scale 0.94--1.06 and translation up to 30 mm per axis. A held-out mission must differ from every training arrangement by more than 20 mm in at least one matching motif's center position. The motifs can remain familiar, and not every motif must move.

\begin{center}\includegraphics[width=\textwidth]{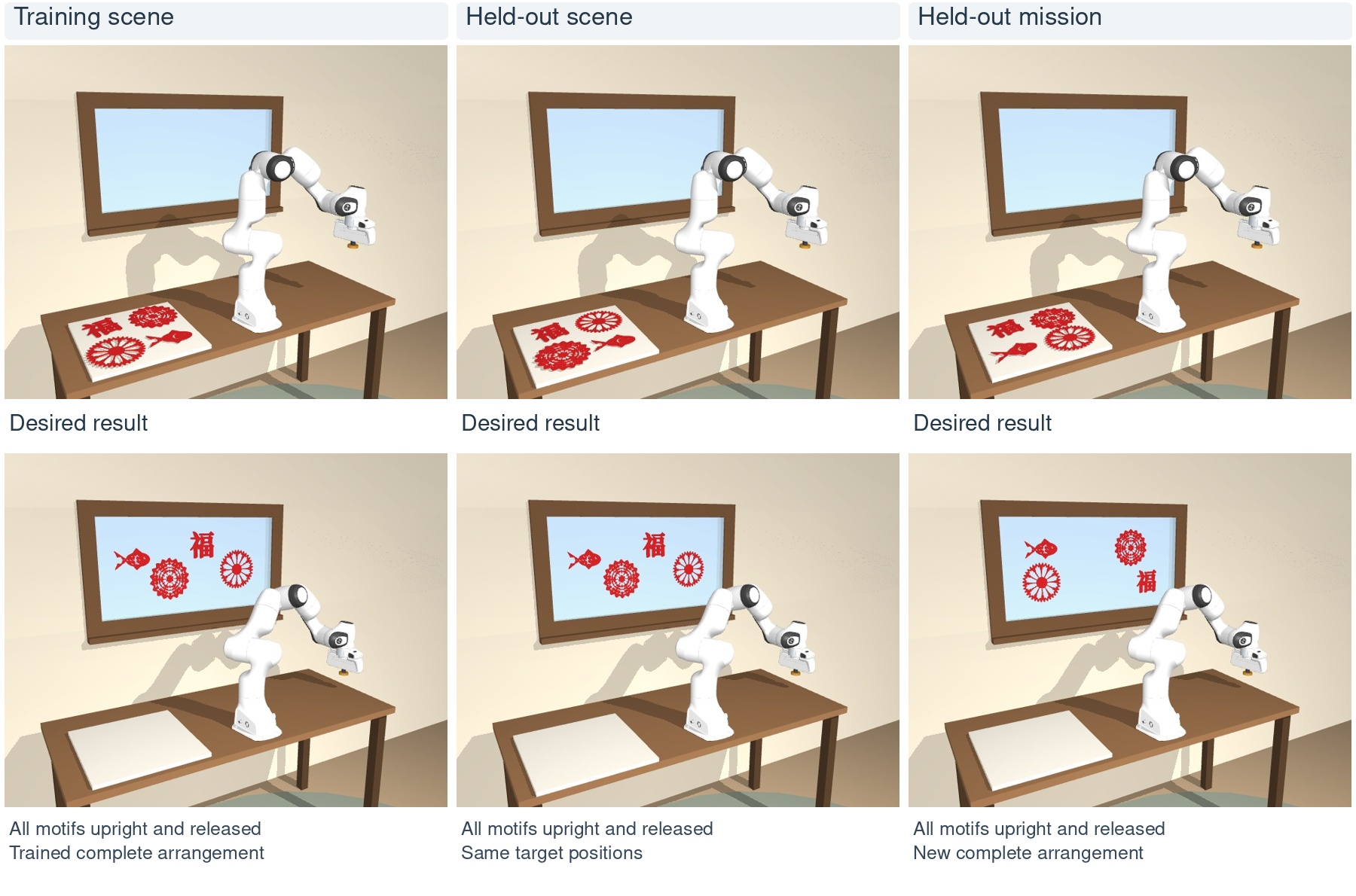}
\captionof{figure}{Initial states (top) and desired window arrangements (bottom). Training and held-out environment share the same targets.}\label{fig:splits-paper_hard}\end{center}

\begin{center}\includegraphics[width=\textwidth]{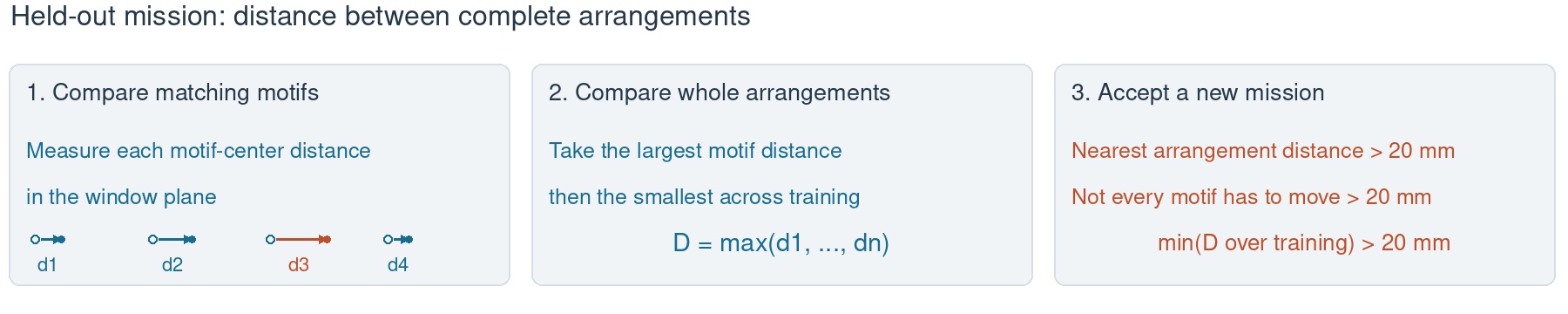}
\captionof{figure}{Held-out arrangements differ from every training arrangement by more than 20 mm in at least one matching motif. Arrows illustrate displacements; all targets remain upright.}\label{fig:rule-paper_hard}\end{center}

\clearpage
\section{Additional Experiments and Training Details}
\label{app:benchmarking-details}
The \robovif{} benchmark environments and evaluation harness are available at \url{https://github.com/robovif/robovif}, the datasets at \url{https://huggingface.co/robovif}, and the project page at \url{https://robovif.github.io}; we will also release our BC-Aux implementation as open source.

\subsection{BC-Aux: Additional Details}
\label{app:bcaux}
\paragraph{Per-task auxiliary losses.}
BC-Aux augments action imitation with five shared spatial event-grounding losses derived automatically from recorded demonstrations and initial scene layouts, without test-time labels. Each training episode is decomposed into an ordered sequence of task keyframes plus a terminal \emph{end} state, and auxiliary heads predict: (i)~the next keyframe's class (cross-entropy), (ii)~its 3D position offset from the class anchor ($L_1$), (iii)~its 2D end-effector projection on the patch grid of the episode's initial observation (soft cross-entropy), and (iv--v)~the initial-frame patch locations and classes of all ordered keyframes in the episode (with an extra ``no-event'' class for unused slots). Tasks differ in which physical keyframes define these targets, whether video-step matching is added, and whether auxiliary outputs also inform test-time execution (Table~\ref{tab:bcaux-aux-losses}).

\begin{center}
\begin{minipage}{\linewidth}
\centering\suppTableFont
\captionof{table}{Per-task BC-Aux auxiliary losses across all 12 task groups (22 tasks).}
\label{tab:bcaux-aux-losses}
\setlength{\tabcolsep}{2.5pt}
\begin{tabular}{@{}>{\raggedright\arraybackslash}p{0.255\linewidth}>{\raggedright\arraybackslash}p{0.72\linewidth}@{}}
\toprule
Task (variants) & Auxiliary targets and task-specific losses \\
\midrule
Bookcase Shelves (Basic, Adv.) & Suction picks (ordinal from pile) and placements (nearest slot or hole). \\
Box Modules (Basic, Adv.) & Gripper picks and placements, each labeled by the nearest grid cell. \\
Desk Lamp (Basic, Adv.) & None (action imitation only; global image/state policy, no event head). \\
Paper Cut (Basic, Adv.) & Suction picks (ordinal from tray) and placements (cutout in tray order). \\
\addlinespace[3pt]
Touch in Order (Object, Spatial) & Height-trough presses (nearest toy; no gripper events). \emph{Video}: adds step matching from glow-identified first-frame targets to initial scene. \\
Jump Start (Basic, Adv.) & Gripper closes (nearest clamp handle) and opens (nearest battery post). \\
Organize (Placement, Desk Zones) & Gripper closes (nearest object) and opens (nearest receptacle, zone/object). \\
Wandwork Circling & \emph{Video}: close/open, loop groups (stone, direction, turns), stone step matching, and training-only loop direction/turn head. \emph{Lang.}: close/open only. \\
Wandwork Route & Gripper close/open (wand) plus wand-tip passages (above/below each stone). \\
Train Cargo & Gripper closes (nearest crate) and opens (nearest train car or crate). \\
Pour Manner & Gripper close/open (teapot) and height-trough pouring dips (nearest cup). \\
Coloring (Basic, Adv.) & Gripper close/open (marker) and height-trough presses (marker or region). \\
Block Build (Bridge, Castle) & Gripper close/open keyframes, each labeled by the nearest initial block. \\
\bottomrule
\end{tabular}
\end{minipage}
\end{center}

\FloatBarrier
\subsection{Joint Training across All Tasks}
\label{app:rewrite-joint-training}
\label{app:cotrain-22}
While the main paper evaluates a separate BC-Aux specialist for each task and instruction modality, a natural question is whether a single shared policy per modality can cover all 22 families in \robovif{}. To test trainability for a generalist policy, we jointly train one multi-task video policy (18.0M trainable parameters) and one multi-task ordinary-language policy (13.0M trainable parameters) across the full benchmark. Within each modality, all tasks share the transformer and action head while retaining their task-specific execution interfaces. Each task receives 40,000 updates---for a total of 880k updates per joint policy---using one training seed per modality.

Table~\ref{tab:rewrite-joint-training} reports per-task success and progress for both joint models. On held-out missions, the joint video and language policies achieve 25.7\% and 11.5\% mean success, trailing the 37.1\% and 24.2\% reached by single-task specialists (main Table~\ref{tab:results-main}). The two largest held-out-mission modality gaps appear on Jump Start Advanced (95.0\% vs.\ 3.3\%) and Jump Start Basic (97.5\% vs.\ 10.0\%), where cable failures were more frequent under language instructions. 

\begin{center}
\begin{minipage}{\linewidth}
\centering\suppTableFont
\captionof{table}{Per-task success rate and mean progress (\%) for the 22-task joint BC-Aux policies.}
\label{tab:rewrite-joint-training}
\setlength{\tabcolsep}{3pt}
\begin{tabular*}{\linewidth}{@{\extracolsep{\fill}}lrrrrrrrr@{}}
\toprule
 & \multicolumn{4}{c}{Held-out environment} & \multicolumn{4}{c}{Held-out mission} \\
\cmidrule(lr){2-5}\cmidrule(lr){6-9}
 & \multicolumn{2}{c}{Video} & \multicolumn{2}{c}{Language} & \multicolumn{2}{c}{Video} & \multicolumn{2}{c}{Language} \\
\cmidrule(lr){2-3}\cmidrule(lr){4-5}\cmidrule(lr){6-7}\cmidrule(lr){8-9}
Task & Success & Progress & Success & Progress & Success & Progress & Success & Progress \\
\midrule
Bookcase Shelves Basic & 98.3 & 99.2 & 95.0 & 97.2 & 100.0 & 100.0 & 100.0 & 100.0 \\
Bookcase Shelves Advanced & 100.0 & 100.0 & 93.3 & 95.0 & 100.0 & 100.0 & 93.3 & 95.1 \\
Box Modules Basic & 30.0 & 39.4 & 25.0 & 38.1 & 16.7 & 23.1 & 18.3 & 30.0 \\
Box Modules Advanced & 6.7 & 30.3 & 6.7 & 34.0 & 6.7 & 25.9 & 5.0 & 24.6 \\
Desk Lamp Basic & 35.0 & 48.0 & 18.3 & 32.0 & 11.7 & 30.3 & 0.0 & 7.2 \\
Desk Lamp Advanced & 1.7 & 11.2 & 0.0 & 8.1 & 1.7 & 17.3 & 3.3 & 17.5 \\
Paper Cut Basic & 73.3 & 92.6 & 63.3 & 87.6 & 61.7 & 91.2 & 1.7 & 53.3 \\
Paper Cut Advanced & 51.7 & 86.3 & 35.0 & 86.8 & 18.3 & 89.6 & 1.7 & 58.7 \\
Touch in Order Object & 30.0 & 49.8 & 96.7 & 98.2 & 8.3 & 28.0 & 5.0 & 34.6 \\
Touch in Order Spatial & 51.7 & 66.1 & 8.3 & 21.2 & 40.0 & 61.3 & 3.3 & 20.5 \\
Jump Start Basic & 90.0 & 97.7 & 87.5 & 92.9 & 97.5 & 99.5 & 10.0 & 17.1 \\
Jump Start Advanced & 90.0 & 92.0 & 81.7 & 89.6 & 95.0 & 96.3 & 3.3 & 7.9 \\
Organize Placement & 0.0 & 0.0 & 0.0 & 1.3 & 0.0 & 0.0 & 0.0 & 0.4 \\
Organize Desk Zones & 0.0 & 1.7 & 1.7 & 2.9 & 0.0 & 1.8 & 0.0 & 0.8 \\
Wandwork Circling & 10.0 & 45.2 & 18.3 & 47.3 & 0.0 & 22.0 & 1.7 & 29.8 \\
Wandwork Route & 67.8 & 87.8 & 58.3 & 81.8 & 56.7 & 74.2 & 25.0 & 48.1 \\
Train Cargo & 0.0 & 7.3 & 1.7 & 4.7 & 0.0 & 2.8 & 0.0 & 2.0 \\
Pour Manner & 0.0 & 0.0 & 0.0 & 0.0 & 0.0 & 0.0 & 0.0 & 0.0 \\
Coloring Basic & 3.4 & 3.4 & 3.3 & 5.0 & 1.7 & 4.2 & 3.3 & 5.0 \\
Coloring Advanced & 0.0 & 0.0 & 0.0 & 0.0 & 0.0 & 0.0 & 0.0 & 0.4 \\
Block Build Bridge & 0.0 & 2.2 & 0.0 & 9.1 & 0.0 & 6.9 & 0.0 & 4.7 \\
Block Build Castle & 0.0 & 3.1 & 0.0 & 2.6 & 0.0 & 6.3 & 0.0 & 1.9 \\
\midrule
Mean & 30.8 & 40.4 & 29.0 & 39.2 & 25.7 & 36.8 & 11.5 & 23.4 \\
\bottomrule
\end{tabular*}
\end{minipage}
\end{center}

\FloatBarrier
\subsection{Training without the Auxiliary Losses}
\label{app:noaux-ablation}
\begin{center}
\begin{minipage}{\linewidth}
\centering\suppTableFont
\captionof{table}{BC-Aux policies trained without auxiliary losses (no-aux) and with them (BC-Aux), on the same test cases. Success and Progress (\%); BC-Aux values match main Table~\ref{tab:results-main} (single-task) and Table~\ref{tab:rewrite-joint-training} (22-task joint policy).}
\label{tab:noaux-ablation}
\setlength{\tabcolsep}{4pt}
\begin{tabular*}{\linewidth}{@{\extracolsep{\fill}}lllrrrr@{}}
\toprule
 & & & \multicolumn{2}{c}{No-aux} & \multicolumn{2}{c}{BC-Aux} \\
\cmidrule(lr){4-5}\cmidrule(lr){6-7}
Task & Instruction & Split & Success & Progress & Success & Progress \\
\midrule
Box Modules Basic & Video & Held-out env. & 7.3 & 20.1 & 87.8 & 91.9 \\
 & Video & Held-out mission & 14.0 & 21.3 & 30.7 & 49.9 \\
 & Language & Held-out env. & 10.0 & 24.8 & 82.2 & 87.7 \\
 & Language & Held-out mission & 4.0 & 9.4 & 20.9 & 39.4 \\
\addlinespace[3pt]
Bookcase Shelves Basic & Video & Held-out env. & 1.3 & 17.2 & 92.7 & 93.5 \\
 & Video & Held-out mission & 9.3 & 16.6 & 93.8 & 94.8 \\
 & Language & Held-out env. & 0.7 & 15.2 & 98.7 & 99.0 \\
 & Language & Held-out mission & 6.0 & 17.6 & 96.0 & 97.4 \\
\addlinespace[3pt]
Touch in Order Object & Video & Held-out env. & 0.0 & 5.5 & 65.3 & 82.4 \\
Wandwork Circling & Video & Held-out env. & 0.0 & 8.3 & 24.1 & 58.7 \\
\addlinespace[3pt]
22-task joint policy & Video & Held-out env. & 9.7 & 14.3 & 30.8 & 40.4 \\
 & Video & Held-out mission & 10.0 & 14.1 & 25.7 & 36.8 \\
\bottomrule
\end{tabular*}
\end{minipage}
\end{center}

\noindent To better understand what the auxiliary targets contribute, we retrained BC-Aux policies with both auxiliary loss weights set to zero (\emph{no-aux}), keeping the same data, configuration and training budget. Table~\ref{tab:noaux-ablation} compares them with BC-Aux from Table~\ref{tab:results-main} and Table~\ref{tab:rewrite-joint-training} on the same test cases, averaging three training seeds for no-aux on the video held-out-environment cells of Box Modules Basic, Bookcase Shelves Basic, Touch in Order Object, Wandwork Circling and averaging across the 12 task groups for the 22-task joint policy. In every single-task row, no-aux Success lies between 0.0 and 14.0, while BC-Aux reaches 20.9 to 98.7. The 22-task joint video policy shows the same direction on average (Success 9.7 against 30.8 on held-out environments and 10.0 against 25.7 on held-out missions), with mixed per-task changes: no-aux Success is lower, equal or higher on 13, 7 and 2 of the 22 tasks on held-out environments and on 11, 8 and 3 on held-out missions.

\FloatBarrier
\subsection{What 16 Frames Show for a Process Mission}
\label{app:instruction-frames}
\begin{figure}[!htbp]
\centering
\includegraphics[width=\linewidth]{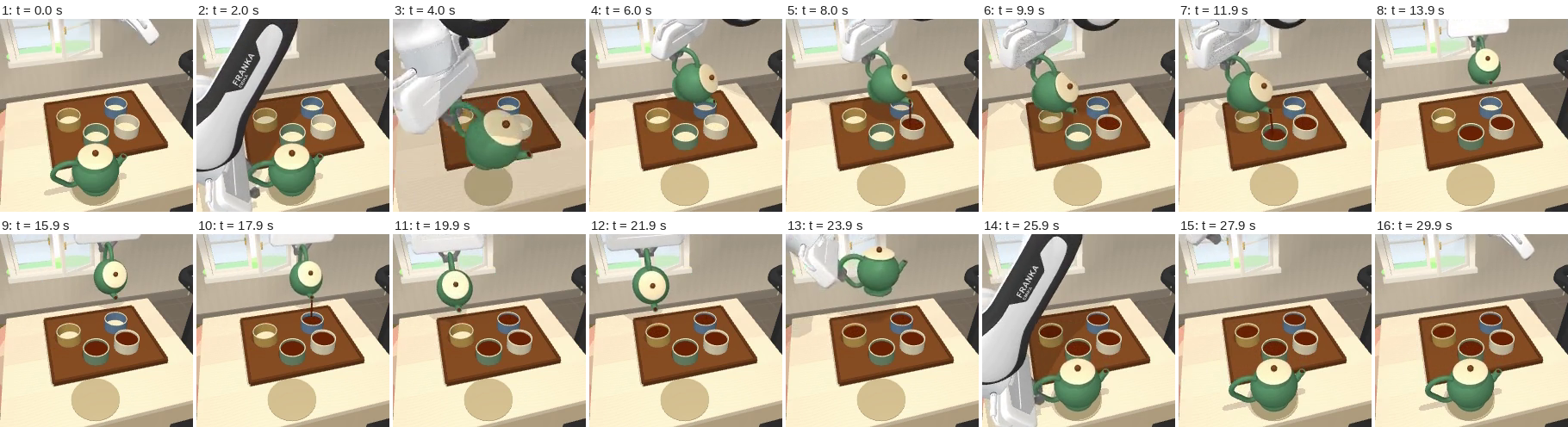}
\caption{Sixteen sampled frames from a 598-frame Pour Manner instruction recorded at 20\,fps, read left to right across the top row and then the bottom row. The sequence is \textbf{white} from the \textbf{back corner opposite the robot} (frame 5, 8.0\,s), \textbf{green} from the \textbf{same corner side} (frame 7, 11.9\,s), \textbf{blue} from the \textbf{back} (frame 10, 17.9\,s), and \textbf{yellow} from the \textbf{back} (frame 12, 21.9\,s). Directions use the fixed robot/table reference. The pot is then returned to its mat. Thus these frames show each target color, pouring side and step in the demonstrated order.}
\label{fig:rewrite-pour-16frames}\label{fig:supp-pour-16frames}
\end{figure}

For a process mission, the instruction must convey the actions along the way, including their order and manner. Figure~\ref{fig:rewrite-pour-16frames} shows the 16 frames supplied to BC-Aux for one Pour Manner demonstration. All four pours remain visible: the cup colors identify the targets, and the pot's position and orientation indicate the pouring side. The final arrangement alone would not reveal this sequence. This example illustrates visible event coverage for 16 frames used in RoboVIF tests.

\FloatBarrier

\FloatBarrier
\subsection{Training Details of Other Methods}
\label{app:other-methods}\label{app:other-baselines}\label{app:vlm-agent-protocol}
Each learned method is trained separately for each task, instruction modality and recipe, with one training seed per fit. All use AdamW. We summarize the fine-tuning choices below; the main paper describes their input interfaces.

\paragraph{$\pi_{0.5}$.}
For $\pi_{0.5}$~\cite{intelligence2025pi05}, the \texttt{openpi} recipe fine-tunes the full base policy for 6,875 updates for approximately 640k training examples. Video and language use a peak learning rate of $5\times10^{-5}$. 

\paragraph{ICRT.}
For ICRT~\cite{fu2024icrt}, we initialize from the DROID policy weights and CrossMAE-RTX image encoder and fine-tune all parameters for 6,000 updates at effective batch size 64 and peak learning rate $3\times10^{-4}$. The policy receives 16 instruction frames and a history of 16 observations. Its instruction contains no demonstrator robot states or actions.

\paragraph{X-VLA.}
We fine-tune the pretrained 0.9B-parameter X-VLA model~\cite{zheng2025xvla} for 20,000 updates with batch size 32. Only soft prompts and action heads update during the first 1,000 steps; the vision-language backbone is then unfrozen. Peak learning rates are $10^{-4}$ for the action transformer and heads and $10^{-5}$ for the vision-language backbone and soft prompts. Video and language use the same training schedule. 

\paragraph{VLM agent.}
Qwen3.8-Flash is used without training on \robovif{}. It acts through the uni-robot-agent framework~\cite{yuan2026democratizing} using movement, grasp and release tools, receiving either 16 instruction frames or ordinary language. The video condition has a three-hour episode limit.

\clearpage
\section{Frontier-Model Protocols}
\label{sec:astra-cross-task-overview}
We specify the prompts, data flow and controllers behind the \texttt{gpt-6-astra} experiments in the main paper.

\subsection{Inputs and Prompts}
For open-loop generation, the model receives the initial test image, 24 uniformly sampled demonstration frames in chronological contact sheets, public robot state and the action specification. The test scene can rearrange the demonstrated objects. Each call uses medium reasoning effort and a 240-second generation budget, without tools or simulator access. Generated policies also receive the original video arrays at reset.

The following excerpts show the central requests in the saved prompts; task-specific interface descriptions are appended separately.

\begin{center}
\setlength{\fboxsep}{6pt}
\fcolorbox{vifblue!50}{vifblue!3}{\begin{minipage}{\dimexpr\linewidth-2\fboxsep-2\fboxrule\relax}
\small\raggedright
\textbf{Direct policy generation (Touch).}
``Infer the demonstrated ordered touch sequence, then produce a COMPLETE executable Python policy class Policy with reset(self, policy\_input) and act(self, obs).''
``Implement perception/control using numpy/scipy/PIL/cv2 and raw OSC actions; no external shared controller or LLM calls.''

\medskip
\textbf{Shared planner: Touch.}
``Infer the intended ordered contacts and transfer them to the initial test scene. For object tasks follow identities across rearrangement; for spatial tasks distinguish identical toys by position.''
Output: ordered \texttt{targets}, each with a visual \texttt{name} and test-image pixel coordinates \texttt{xy}, plus uncertainty.

\medskip
\textbf{Shared planner: Coloring.}
``Infer the complete intended FINAL coloring pattern from the video, and identify which physical marker in the QUERY scene provides each desired shade.''
Output: region descriptions and \texttt{query\_region\_point}, paired with \texttt{query\_marker\_index} and \texttt{query\_marker\_point}; a separate \texttt{leave\_uncolored} list. Points refer to the original test image, not the contact sheet.

\medskip
\textbf{Shared planner: Desk Lamp.}
``Supply approximate projected landmark offsets in fractions of image width/height (x right,y down), not hidden world coordinates or joint angles.''
Output: neck relative to base, elbow relative to base, and shade opening relative to neck; visible intermediate operations and uncertainties are recorded separately.
\end{minipage}}
\end{center}

\textbf{Standalone} retains the complete-program request and adds training-derived guidance. For Touch this includes an empirical camera projection, conservative movement limits and, for Object, explicit world-coordinate units for contact feedback. Lamp guidance addresses pointer/link confusion, image-motion calibration and uncertain contact depth. Prompts and controllers are fixed before testing; model weights are unchanged.

\clearpage
\subsection{Data Flow and Shared Controllers}
\begin{center}
\small
\begin{tabular}{@{}lclcl@{}}
\textbf{Direct / Standalone:} & images + state & $\rightarrow$ \texttt{gpt-6-astra} & $\rightarrow$ & Python policy \\
\textbf{Shared:} & images + state & $\rightarrow$ \texttt{gpt-6-astra} & $\rightarrow$ & target JSON + fixed controller
\end{tabular}
\end{center}

In both paths, execution repeatedly maps the current image and public robot state to an action. ``Open-loop'' refers to the absence of further model calls: the generated program or fixed controller can still use live feedback. Touch and Coloring emit end-effector translation/rotation increments and a gripper command at 20\,Hz. Lamp actions move the contact pointer; they do not set lamp joints directly.

\noindent\textbf{Touch: align $\rightarrow$ descend $\rightarrow$ verify contact $\rightarrow$ lift.}
A projection fitted from training RGB and measured tool positions maps the current tool pose into image coordinates. Its local Jacobian converts target-pixel error into movement. Public contact events trigger withdrawal and progression to the next target; duplicate or unexpected contacts abort execution. The projection is fitted from visible training observations, not supplied by simulator camera metadata.

\medskip
\noindent\textbf{Coloring: grasp $\rightarrow$ verify lift $\rightarrow$ paint $\rightarrow$ return/release.}
RGB refines the predicted marker location, and a training-fitted projection converts image points to grasp/paint waypoints. Painting requires both a plausible gripper aperture and visible marker displacement after lifting. The controller lowers the nib until an RGB-derived region mask shows the requested color, then returns and releases the marker. Failed grasp checks trigger recovery or stopping, rather than progression on timeout. Both difficulty levels use this same frozen controller and the archived model targets; evaluator masks are never inputs.

\medskip
\noindent\textbf{Desk Lamp: localize $\rightarrow$ probe $\rightarrow$ approach/push/retreat.}
RGB segmentation locates the pointer and lamp landmarks. Small pointer motions estimate an image-motion Jacobian; its inverse maps landmark error to pointer movement, with a bounded search along the unresolved depth direction. The Advanced controller reobserves landmarks between attempts. Only the three predicted landmark offsets drive control; the model's intermediate-operation text is not an executable action sequence.

\subsection{Online Interfaces and Measurement}
In direct closed-loop interaction, \texttt{gpt-6-astra} instead returns JSON containing \texttt{actions}, \texttt{done} and \texttt{memory}. Each call supplies up to 15 native seven-dimensional actions, followed by new RGB/state feedback; simulation pauses during inference. The model retains its own task interpretation and execution estimates in memory. No target-to-action controller is inserted. This pilot uses one HE and one HM episode for each of four tasks. The separate VLM-agent experiment uses the uni-robot-agent movement, grasp and release tools, with 16 video frames or ordinary language, on five HE and five HM episodes per task and modality.

The open-loop comparison uses 30 instructions per task (five HE and five HM cases, three siblings each). Errors and timeouts remain in the success denominator; progress averages scorable runs. Reading is scored offline: exact ordered targets from Direct declarations for Touch, region--marker mappings from Shared plans for Coloring, and $100\max(0,1-e)$ for Lamp, where $e$ is mean landmark-vector error normalized by the image diagonal. Lamp's reading score measures projected geometry, not mission success. Reference labels and evaluator scores are not execution inputs.

\end{document}